\documentclass{article}
\usepackage[T1]{fontenc}
\usepackage{natbib}
\setcitestyle{authoryear,round,citesep={;},aysep={,},yysep={;}}

\renewcommand{\topfraction}{0.95}
\renewcommand{\textfraction}{0.05}

\makeatletter
\def\addcontentsline#1#2#3{}
\renewcommand{\maketitle}{%
  \vbox{\hsize\textwidth
    {\LARGE\sc \@title\par}
    \begin{tabular}[t]{l}\bf\rule{\z@}{24pt}\@author\end{tabular}%
    \vskip 0.3in minus 0.1in}}
\renewenvironment{abstract}{\vskip.075in\centerline{\large\sc
Abstract}\vspace{0.5ex}\begin{quote}}{\par\end{quote}\vskip 1ex}

\def\section{\@startsection {section}{1}{\z@}{-2.0ex plus
    -0.5ex minus -.2ex}{1.5ex plus 0.3ex
minus0.2ex}{\large\sc\raggedright}}

\def\subsection{\@startsection{subsection}{2}{\z@}{-1.8ex plus
-0.5ex minus -.2ex}{0.8ex plus .2ex}{\normalsize\sc\raggedright}}
\def\subsubsection{\@startsection{subsubsection}{3}{\z@}{-1.5ex
plus      -0.5ex minus -.2ex}{0.5ex plus
.2ex}{\normalsize\sc\raggedright}}
\def\paragraph{\@startsection{paragraph}{4}{\z@}{1.5ex plus
0.5ex minus .2ex}{-1em}{\normalsize\bf}}
\def\subparagraph{\@startsection{subparagraph}{5}{\z@}{1.5ex plus
  0.5ex minus .2ex}{-1em}{\normalsize\sc}}

\skip\footins 9pt plus 4pt minus 2pt
\def\footnoterule{\kern-3pt \hrule width 12pc \kern 2.6pt }
\leftmargini\leftmargin \leftmarginii 2em
\def\@listi{\leftmargin\leftmargini}
\def\@listii{\leftmargin\leftmarginii
   \labelwidth\leftmarginii\advance\labelwidth-\labelsep
   \topsep 2pt plus 1pt minus 0.5pt
   \parsep 1pt plus 0.5pt minus 0.5pt
   \itemsep \parsep}
\def\@listiii{\leftmargin\leftmarginiii
    \labelwidth\leftmarginiii\advance\labelwidth-\labelsep
    \topsep 1pt plus 0.5pt minus 0.5pt
    \parsep \z@ \partopsep 0.5pt plus 0pt minus 0.5pt
    \itemsep \topsep}
\def\@listiv{\leftmargin\leftmarginiv
     \labelwidth\leftmarginiv\advance\labelwidth-\labelsep}
\def\@listv{\leftmargin\leftmarginv
     \labelwidth\leftmarginv\advance\labelwidth-\labelsep}
\def\@listvi{\leftmargin\leftmarginvi
     \labelwidth\leftmarginvi\advance\labelwidth-\labelsep}

\belowdisplayskip \abovedisplayskip
\def\normalsize{\@setsize\normalsize{11pt}\xpt\@xpt}
\def\small{\@setsize\small{10pt}\ixpt\@ixpt}
\def\footnotesize{\@setsize\footnotesize{10pt}\ixpt\@ixpt}
\def\scriptsize{\@setsize\scriptsize{8pt}\viipt\@viipt}
\def\tiny{\@setsize\tiny{7pt}\vipt\@vipt}
\def\large{\@setsize\large{14pt}\xiipt\@xiipt}
\def\Large{\@setsize\Large{16pt}\xivpt\@xivpt}
\def\LARGE{\@setsize\LARGE{20pt}\xviipt\@xviipt}
\def\huge{\@setsize\huge{23pt}\xxpt\@xxpt}
\def\Huge{\@setsize\Huge{28pt}\xxvpt\@xxvpt}
\makeatother

\usepackage{times}
\usepackage{fancyhdr}
\renewcommand{\headrulewidth}{0.4pt}
\usepackage{booktabs}
\usepackage{multirow}
\usepackage{graphicx}
\usepackage{amsmath}
\usepackage{amssymb}
\usepackage{xcolor}
\usepackage{pifont}
\usepackage{hyperref}
\hypersetup{hidelinks}
\usepackage{url}
\usepackage{wrapfig}
\usepackage{float}
\usepackage{needspace}
\usepackage{placeins}
\usepackage{afterpage}
\usepackage{algorithm}
\usepackage{algpseudocode}
\usepackage{amsthm}
\newtheorem{proposition}{Proposition}
\newtheorem{corollary}{Corollary}
\theoremstyle{remark}
\newtheorem{remark}{Remark}
\definecolor{academicgreen}{HTML}{218739}
\definecolor{academicred}{HTML}{C63D3D}
\newcommand{\cmark}{\textcolor{academicgreen}{\ding{51}}}
\newcommand{\xmark}{\textcolor{academicred}{\ding{55}}}

\title{Rethinking Progress in Attribute-Missing Graph Clustering: A Benchmark and a Simple Scalable Framework}
\newcommand{\authoremail}[1]{\href{mailto:#1}{\textsf{#1}}}
\author{%
  \begin{minipage}[t]{\dimexpr\textwidth-2\tabcolsep\relax}
  \raggedright
  Hengjie Xie$^{1}$, Hui Liu$^{1,\dagger}$, Qiang Chen$^{2,\dagger}$, Zijian Zheng$^{3}$, SiYuan Ma$^{4}$,\\
  Zengyang Li$^{5}$, Zhigang Zeng$^{1}$, Yi Chen$^{2}$, Xiu Su$^{6}$\\[4pt]
  \normalfont\small
  $^{1}$Huazhong University of Science and Technology\\
  $^{2}$The Hong Kong University of Science and Technology\\
  $^{3}$Sun Yat-sen University \quad $^{4}$Nanyang Technological University\\
  $^{5}$Central China Normal University \quad $^{6}$Central South University
  \end{minipage}%
}

\begin{document}
\maketitle
\pagestyle{fancy}
\begingroup
\renewcommand{\thefootnote}{\fnsymbol{footnote}}
\footnotetext[2]{Corresponding authors: Hui Liu (\authoremail{hliu@hust.edu.cn}) and Qiang Chen (\authoremail{qchencw@connect.ust.hk}).}
\endgroup

\begin{abstract}
Graph clustering aims to uncover latent communities by jointly exploiting graph
structure and node attributes in an unsupervised manner.  In real-world
applications, however, some nodes may have completely missing attributes due to
privacy constraints, data acquisition failures, and cold-start nodes.
Missing semantic information makes learning discriminative representations for
clustering more challenging.  Despite substantial recent efforts
on attribute-missing graph clustering, it remains unclear how much genuine
progress has been made and how much model complexity is actually needed.
Current evaluations are often too narrow to establish generality,
while increasingly elaborate pipelines obscure which mechanisms are actually
necessary for effective clustering.  To systematically revisit these
questions, we establish a comprehensive and reproducible benchmark covering
22 graph datasets and 32 baselines from four method families across
diverse graph scales.  The benchmark reveals that specialized
attribute-missing methods can even underperform conventional graph clustering
methods.  Moreover, we propose VISTA, a lightweight and scalable
framework.  By performing bounded sparse topology propagation, VISTA recovers
missing semantics from locally observed attributes without a learnable
imputer.  By adopting topology-conditioned cross-view prototype learning, it
learns clustering-oriented representations without graph reconstruction or
dense node-pair modeling.  Extensive experiments demonstrate that VISTA
achieves competitive clustering performance, remains robust under high
attribute-missing rates, and scales efficiently to large graphs.
Code is available at \url{https://github.com/Nihe404/VISTA}.
\end{abstract}

\section{Introduction}
Graph clustering jointly exploits node attributes and graph structure to
discover latent groups of nodes without label supervision
~\citep{liu2022survey,wang2019daegc,tsitsulin2023}.  In real-world graphs,
however, node attributes are not always fully observed.  Privacy concerns
may make some nodes' attributes inaccessible~\citep{guo2023fairac}; data
acquisition failures may leave nodes with observed connections but missing
attributes~\citep{zhao2025ammgc}; and newly introduced nodes may not yet have
accumulated sufficient attribute information~\citep{taguchi2021gcnmf}.
Unlike selective masking for fairness~\citep{chen2025stable},
\emph{node-wise attribute missingness} leaves a node without any
features~\citep{tu2024amgc,zhao2025ammgc}.  This creates an asymmetry in the
information available for clustering.  Nodes with observed attributes can
draw on both their own semantic information and structural relationships.
In contrast, attribute-missing nodes must rely primarily on graph topology
and information from other nodes to infer their cluster assignments
~\citep{chen2020sat,rossi2022featureprop}.  Without label supervision, the
model cannot use ground-truth assignments to guide how this limited and
unevenly distributed information should be combined into a coherent
clustering partition.  The central challenge is therefore to learn
discriminative representations from the remaining attributes and graph
structure.

Existing research addresses this challenge by exploiting the relationship
between graph topology and node attributes to recover missing semantic
information and support representation learning
~\citep{chen2020sat,yoo2022svga,peng2024mate}.  Recovering plausible attributes,
however, does not necessarily yield representations that distinguish
different clusters.  Clustering-specific methods therefore bring attribute
recovery and clustering learning together, using the evolving clustering
information to guide recovery and the recovered information to refine node
representations~\citep{tu2024amgc,guan2025pmagc}.  This coupling is implemented
through recovery modules, complementary representation views, and joint
learning objectives that encourage consistent cluster assignments
~\citep{zhao2025ammgc,mvcg2025}.  Alongside these learned approaches,
propagation-based methods directly transfer observed attributes through graph
connections, providing recovered features or views for subsequent learning
without a separately trained imputer
~\citep{rossi2022featureprop,um2023pifi,hu2025cmvnd}.

\begin{figure}[t]
    \centering
    \setlength{\parskip}{0pt}
    \setlength{\abovecaptionskip}{4pt}
    \setlength{\belowcaptionskip}{0pt}
    \includegraphics[width=\textwidth]{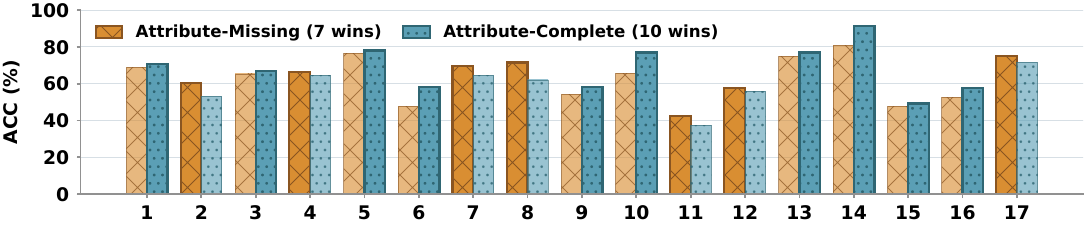}
    \caption{Motivation 1 --- Are specialized methods making real progress? Across 17 comparable datasets, specialized attribute-missing methods outperform conventional graph clustering methods on only 7 datasets, while the latter lead on 10..}
    \label{fig:benchmark-motivation}
\end{figure}
\begin{figure}[t]
    \centering
    \includegraphics[width=0.92\textwidth]{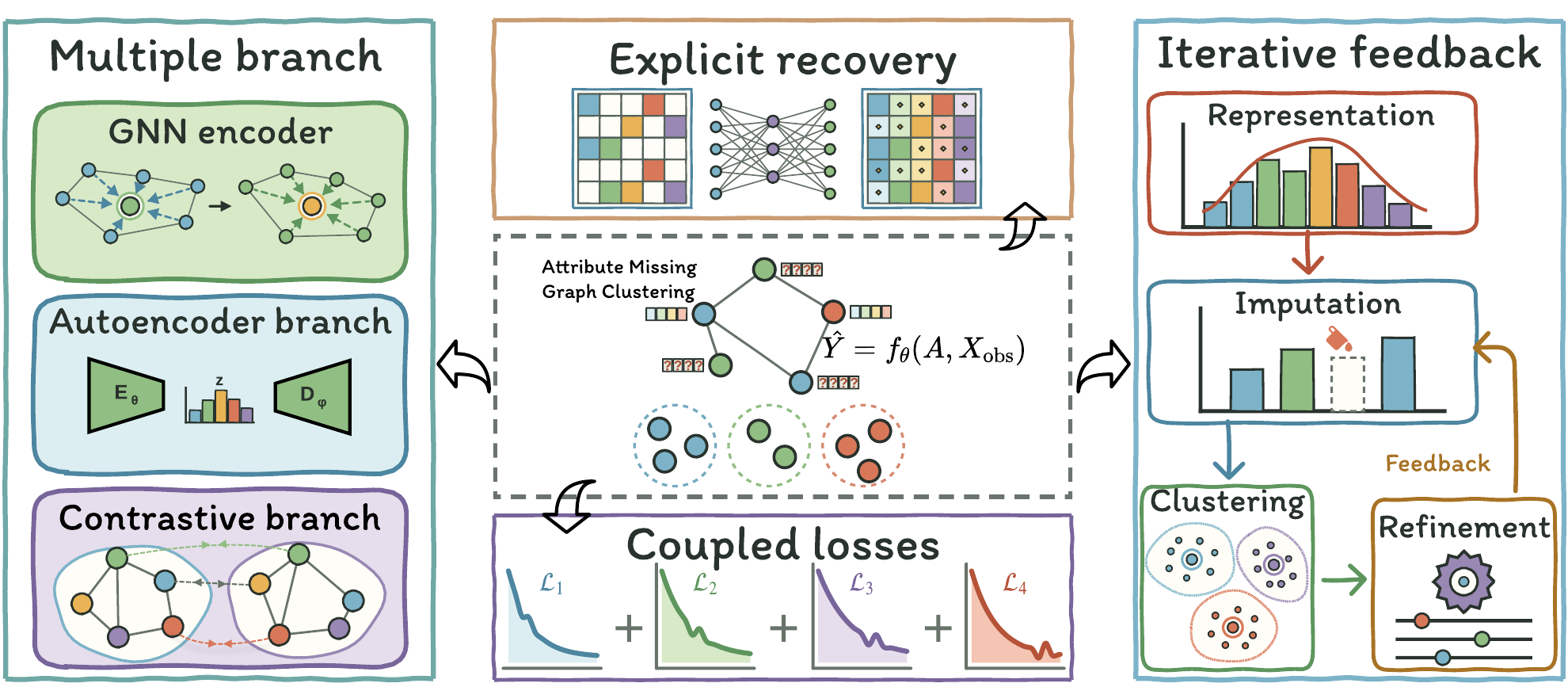}
    \caption{Motivation 2 --- Is all this complexity necessary? Around the attribute-missing graph clustering task (center), existing methods often rely on multiple branches, explicit recovery, coupled losses, and iterative feedback, resulting in increasingly complex pipelines whose essential components remain unclear. In the iterative feedback loop (right), representations guide the initial imputation, the imputed attributes are clustered, the clusters are refined, and the refined clusters are fed back to guide the next round of imputation.}
    \label{fig:method-motivation}
\end{figure}

Despite these advances, improvements within a limited set of methods and
datasets do not establish how broadly the benefits of specialization hold.
Graph clustering encompasses diverse representation objectives and structural
inductive biases~\citep{liu2022survey,tsitsulin2023}.  Conventional methods
already combine node attributes with graph aggregation, which provides a
basis for using the information that survives attribute missingness
~\citep{bo2020sdcn,tu2021dfcn}.  Assessing progress therefore calls for
comparisons across method families under the same missing inputs.  This
motivates examining whether specialized methods consistently improve over
conventional graph clustering methods when both have access to the same
observed information (Figure~\ref{fig:benchmark-motivation}).  This further
raises the question of whether effectively handling missing attributes
requires the elaborate modeling and optimization procedures adopted by
existing methods.
Coupling recovery with clustering can improve task alignment
~\citep{tu2024amgc,zhao2025ammgc}, yet effective feature propagation and
scalable neighborhood-based recovery show that useful missing-attribute
processing is also possible without a separately learned imputer
~\citep{rossi2022featureprop,hu2025cmvnd}.  These findings lead us to ask
whether a compact framework can retain the benefits of recovery and
clustering-oriented learning without elaborate reconstruction or repeated
imputation--clustering feedback (Figure~\ref{fig:method-motivation}).

To address these questions, we combine systematic benchmarking with the
design of \textbf{VISTA}, a streamlined framework that separates
topology-based recovery from clustering-oriented learning. Our main
contributions are summarized as follows:

\begin{list}{{\scriptsize\(\bullet\)}}{%
  \setlength{\leftmargin}{1.25em}%
  \setlength{\labelwidth}{0.75em}%
  \setlength{\labelsep}{0.5em}%
  \setlength{\itemsep}{0.25em}%
  \setlength{\topsep}{0.2em}%
  \setlength{\partopsep}{0pt}%
  \setlength{\parsep}{0pt}%
}
\item We establish a comprehensive and reproducible benchmark
for attribute-missing graph clustering, revealing scalability limitations of
specialized methods and showing that conventional attribute-complete methods
often outperform them under the same missing inputs.

\item We find that effective attribute-missing graph clustering hinges more on
how information is organized for clustering than on elaborate pipelines.
Building on this insight, we propose VISTA, a lightweight and scalable
framework that decouples topology-based recovery from clustering-oriented
representation learning.

\item We evaluate VISTA on 22 graph datasets against 32 baselines from four
method families, covering diverse missingness mechanisms and rates, and graph
scales from small benchmarks to million-node networks. Results demonstrate
VISTA's effectiveness, robustness, and scalability, with ablations validating
its components.
\end{list}

\section{Related Work}

\subsection{Graph Clustering with Complete Attributes}
Research on attributed graph clustering has expanded from reconstructing
graph structure to learning representations and assignments tailored to
clustering. VGAE learns latent representations through graph reconstruction,
while DAEGC combines attention-based reconstruction with a clustering
objective~\citep{kipf2016vgae,wang2019daegc}. SDCN and DFCN strengthen
attribute--structure integration through representation transfer and
fusion~\citep{bo2020sdcn,tu2021dfcn}. Beyond reconstruction, DGI and MVGRL
learn representations through local--global agreement and contrasting graph
views~\citep{velickovic2019dgi,hassani2020mvgrl}. DCRN, HSAN, THESAURUS,
and CoCo further improve discriminability through correlation reduction,
hard-sample weighting, transport-based alignment, and compactness-consistency
learning, respectively~\citep{liu2022dcrn,hsan2023,thesaurus2025,coco2026}.
At the assignment level, MinCutPool and DMoN incorporate normalized-cut and
modularity objectives~\citep{bianchi2020mincutpool,tsitsulin2023}. Unlike
these methods designed for complete-attribute settings, VISTA is specifically
designed for attribute-missing graph clustering.

\subsection{Attribute-Missing Graph Clustering}
Work relevant to attribute-missing graph clustering follows two main
directions. The first recovers usable attributes or representations for
downstream tasks. GCNMF, T2-GNN, SAT, SVGA, and MATE use probabilistic
modeling, distillation, or reconstruction-based learning
~\citep{taguchi2021gcnmf,huo2023t2gnn,chen2020sat,yoo2022svga,peng2024mate};
FP, PCFI, and Propagate and Inject instead exploit graph propagation,
confidence estimates, and feature injection
~\citep{rossi2022featureprop,um2023pifi,um2025propinject}. The second
incorporates clustering guidance into recovery: AMGC couples imputation and
clustering, while PMAGC and AMMGC exploit prototypes and cross-view
consistency~\citep{tu2024amgc,guan2025pmagc,zhao2025ammgc}. MVCG and CGIR
combine cluster refinement with generative imputation
~\citep{mvcg2025,cgir2025}, whereas HCN-PAI and DTRGC use hypergraph-based
partial imputation and cluster-driven hierarchical interpolation
~\citep{hcnpai2025,hu2025dtrgc}. In contrast, VISTA revisits the necessity of
complex recovery--clustering coupling through lightweight topology-based
recovery and clustering-oriented representation learning.

\subsection{Scalable Graph Clustering}
Scalable graph clustering builds on advances in efficient graph learning.
GraphSAGE, FastGCN, Cluster-GCN, and GraphSAINT reduce neighborhood
expansion and full-graph training costs through sampling
~\citep{hamilton2017graphsage,chen2018fastgcn,chiang2019clustergcn,zeng2020graphsaint}.
SIGN and SSGC reduce repeated propagation through precomputation, while GGD
simplifies self-supervised training through group discrimination
~\citep{frasca2020sign,ssgc2021,zheng2022ggd}. Beyond efficient encoding,
S3GC, Dink-Net, and MAGI adapt self-supervision and clustering objectives
to large graphs~\citep{devvrit2022s3gc,liu2023dinknet,magi2024}, while
SAGSC, M-S2CAG, and ANCKA develop efficient subspace and
neighbor-augmentation formulations~\citep{sagsc2023,ms2cag2025,ancka2024}.
Extending scalability to incomplete inputs, CMV-ND constructs complementary
neighborhood views for attribute-missing graph clustering
~\citep{hu2025cmvnd}. Building on scalable graph clustering and scalable
missing-attribute processing, VISTA combines efficient missing-attribute
handling with clustering-oriented learning in an integrated framework.

\section{Preliminary}
Let $\mathcal{G}=(\mathcal{V},\mathcal{E},\mathbf{X})$ be an attributed graph
with $N=|\mathcal{V}|$ nodes, adjacency matrix
$\mathbf{A}\in\{0,1\}^{N\times N}$, and attributes
$\mathbf{X}\in\mathbb{R}^{N\times d}$. Let $\mathcal{O}$ and $\mathcal{M}$
partition $\mathcal{V}$ into observed and missing nodes. We obtain
$\mathbf{X}^{\mathrm{obs}}$ by setting the rows indexed by $\mathcal{M}$ to
zero. The self-loop normalized adjacency is
$\hat{\mathbf{A}}=\mathbf{D}^{-1/2}(\mathbf{A}+\mathbf{I})\mathbf{D}^{-1/2}$,
where $\mathbf{D}$ is the degree matrix of $\mathbf{A}+\mathbf{I}$.
Given only $(\mathbf{A},\mathbf{X}^{\mathrm{obs}})$, our goal is to infer
cluster assignments $\hat{y}_i\in\{1,\ldots,K\}$ without label supervision,
where $K$ is predefined. Table 1 contrasts its key design choices with representative methods, while Figure 3 shows the framework.

\begin{figure}[t]
    \centering
    \includegraphics[width=0.99\textwidth]{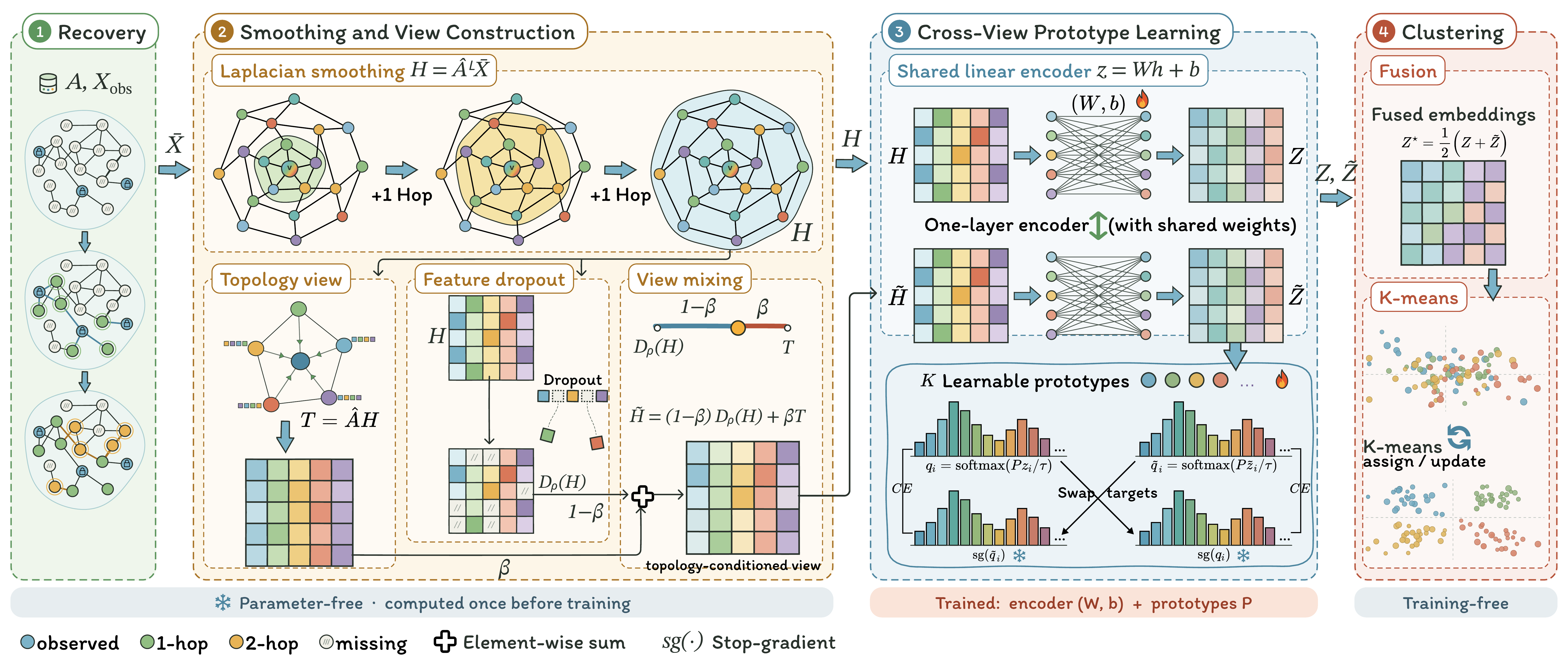}
    \caption{Overview of VISTA. VISTA recovers missing attributes via sparse
    topology propagation, learns clustering-oriented representations through
    cross-view prototype learning, and performs the final clustering with KMeans.}
    \label{fig:vista-framework}
\end{figure}

\section{Methodology}
\afterpage{%
\begin{table}[t]
\centering
\small
\setlength{\tabcolsep}{4.2pt}
\renewcommand{\arraystretch}{1.02}
\resizebox{\textwidth}{!}{%
\begin{tabular}{llcccc}
\toprule
Method & Venue & \shortstack{No learnable\\imputer$^{\dagger}$}
& \shortstack{Integrated clustering\\framework$^{\ddagger}$}
& \shortstack{Large-scale\\validated$^{\S}$}
& \shortstack{Broadly validated\\($\geq$10 datasets)}\\
\midrule
AMGC      & AAAI 2024          & \xmark & \cmark & \xmark & \xmark\\
MVCG      & ICASSP 2025        & \xmark & \cmark & \xmark & \xmark\\
AMMGC     & CVPR 2025          & \xmark & \cmark & \xmark & \xmark\\
PMAGC     & TMM 2025           & \xmark & \cmark & \xmark & \xmark\\
CGIR      & ACM MM 2025        & \xmark & \cmark & \xmark & \xmark\\
CSAGC     & Neurocomputing 2026& \xmark & \cmark & \xmark & \xmark\\
HyperAE   & ICASSP 2026        & \xmark & \cmark & \xmark & \xmark\\
HCN-PAI   & ICCV 2025          & \cmark & \cmark & \xmark & \xmark\\
CMV-ND    & ICML 2025          & \cmark & \xmark & \cmark & \xmark\\
DTRGC     & ACM MM 2025        & \cmark & \xmark & \xmark & \xmark\\
AMGC2     & TPAMI 2026         & \xmark & \cmark & \xmark & \xmark\\
\midrule
\textbf{VISTA} & Ours         & \cmark & \cmark & \cmark & \cmark\\
\bottomrule
\end{tabular}%
}
\par
\normalsize
\caption{Design coverage of attribute-missing graph clustering methods.
\cmark{} and \xmark{} indicate whether a capability is demonstrated.
$\dagger$ No learnable imputer: deterministic recovery is allowed without
trained or generative imputers. $\ddagger$ Integrated clustering framework:
includes representation learning and clustering objectives. $\S$ Large-scale
validation: experiments on graphs with $\geq$100K nodes.}
\label{tab:missing-method-capabilities}
\end{table}%
}

{VISTA has four stages, and each stage addresses what the previous
one leaves open. Recovery gives missing nodes attribute evidence without a
learnable imputer. Smoothing places observed and recovered nodes in a common
neighborhood-aggregated space and provides the topology source of the second
view. Cross-view prototype learning turns the two views into
clustering-oriented embeddings, and KMeans partitions their fusion.
Algorithm~\ref{alg:vista} in Appendix~\ref{app:algorithm} lists the full
procedure.}

\subsection{Recovery and Smoothing}
Starting from $\mathbf{X}^{(0)}=\mathbf{X}^{\mathrm{obs}}$, VISTA performs
bounded attribute recovery for at most $S$ steps. Let
$\mathbf{M}^{(s)}=\operatorname{Diag}(\mathbf{m}^{(s)})$, where
$m_i^{(s)}=\mathbb{I}[d_{\mathcal G}(i,\mathcal O)=s]$ indicates whether node
$i$ is first reached at step $s$. Here,
$d_{\mathcal G}(i,\mathcal O)=\min_{j\in\mathcal O}\operatorname{dist}_{\mathcal G}(i,j)$
denotes the shortest distance from node $i$ to the observed node set
$\mathcal O$. The recovery is updated as:
\begin{equation}
    \mathbf{X}^{(s)}=
    \bigl(\mathbf{I}-\mathbf{M}^{(s)}\bigr)\mathbf{X}^{(s-1)}
    +\mathbf{M}^{(s)}\hat{\mathbf{A}}\mathbf{X}^{(s-1)},
    \qquad s=1,\ldots,S.
    \label{eq:recovered-features}
\end{equation}
The first term preserves all existing rows, while the second writes propagated
information only to newly reached nodes. Hence, each missing row is recovered
once at its first reachable hop and remains fixed thereafter. After $S$ steps,
$\bar{\mathbf{X}}=\mathbf{X}^{(S)}$, with unreached rows remaining zero.
{Writing each row once anchors it to the nearest observed
evidence, and the bound $S$ limits how far recovered evidence travels from
the observed nodes. Proposition~\ref{prop:bar} in Appendix~\ref{app:theory}
shows that each recovered row is a positive combination of its nearest
observed rows.}

Recovery provides missing nodes with semantic evidence but leaves observed
nodes with raw attributes and recovered nodes with first-reach aggregates.
To incorporate neighborhood context into both observed and recovered features
before clustering-oriented learning, VISTA applies $L$ steps of fixed
Laplacian smoothing:
\begin{equation}
    \mathbf{H}^{(\ell+1)}=
    \hat{\mathbf{A}}\mathbf{H}^{(\ell)},
    \qquad
    \mathbf{H}^{(0)}=\bar{\mathbf{X}},
    \quad \ell=0,\ldots,L-1.
\end{equation}
We use $\mathbf{H}:=\mathbf{H}^{(L)}$ as the smoothed base representation and
compute its one-hop topology-enriched counterpart as
$\mathbf{T}:=\hat{\mathbf{A}}\mathbf{H}$.  The extra propagation thus provides
a structured source of view variation, allowing subsequent cross-view learning
to encourage consistent prototype predictions under changes in neighborhood
aggregation. {Since $\mathbf H$ and $\mathbf T$ contain no
learnable parameters, both are computed once before training, and training
involves no graph propagation.}

\subsection{Topology-Conditioned Cross-View Learning}
For cross-view learning under attribute missingness, we seek informative view
variation that does not rely solely on discarding available semantic evidence.
We therefore retain $\mathbf{H}$ as the base view and construct a second view
by combining feature perturbation with additional neighborhood context:
\begin{equation}
    \widetilde{\mathbf{H}}
    =(1-\beta)\,\mathcal{D}_{\rho}(\mathbf{H})
    +\beta\,\mathbf{T},
    \label{eq:topology-view}
\end{equation}
where \(D_{\rho}\) denotes feature dropout with rate \(\rho\), and \(\beta\in[0,1]\) controls topology injection. We compute \(T\) before dropout so that stable neighborhood information is preserved without propagating the sampled feature perturbation through the graph. As a result, the augmented view not only removes part of the available feature evidence but also increases the influence of neighborhood structure. The resulting variation therefore captures both reduced semantic evidence and stronger structural dependence, rather than merely producing a perturbed copy of \(H\). This design allows topology to actively shape the view variation instead of serving only as a smoothing operator, yielding a more structurally meaningful augmentation under attribute missingness.

Fixed graph propagation aggregates neighborhood evidence but does not learn
which feature combinations are useful for clustering. We therefore apply a
shared one-layer encoder to the base and augmented views, learning a common
feature transformation without further graph propagation:
\begin{equation}
    \mathbf{z}_i=\mathbf{W}\mathbf{h}_i+\mathbf{b},
    \qquad
    \widetilde{\mathbf{z}}_i
    =\mathbf{W}\widetilde{\mathbf{h}}_i+\mathbf{b}.
\end{equation}
The two views encode different feature and neighborhood evidence. To provide
a common reference for cross-view comparison, we introduce $K$ learnable
prototypes $\mathbf P=[\mathbf p_1,\ldots,\mathbf p_K]^{\top}$ as latent
anchors and express each node's relative affinities to them through the
prototype distributions:
\begin{equation}
    \mathbf q_i=\operatorname{softmax}(\mathbf P\mathbf z_i/\tau),
    \qquad
    \widetilde{\mathbf q}_i=
    \operatorname{softmax}(\mathbf P\widetilde{\mathbf z}_i/\tau),
\end{equation}
where \(\tau>0\) controls distribution sharpness. Each prototype distribution captures node affinity to shared prototypes, enabling comparison in a common clustering-oriented space.

Each node and its augmented view form a natural positive pair, enabling self-supervision without complete attributes. We encourage the two views to preserve consistent node–prototype relationships by predicting each other’s prototype distributions with a symmetric cross-entropy objective:
\begin{equation}
    \mathcal{L}_{\mathrm{VISTA}}
    =-\frac{1}{2N}\sum_{i=1}^{N}
    \left[
    \operatorname{sg}(\widetilde{\mathbf q}_i)^{\top}\log\mathbf q_i
    +
    \operatorname{sg}(\mathbf q_i)^{\top}\log\widetilde{\mathbf q}_i
    \right].
    \label{eq:vista-loss}
\end{equation}
where \(sg(\cdot)\) denotes the stop-gradient operator. Each view predicts the other view’s prototype distribution as a detached target, while both prediction terms update the shared encoder. This reciprocal constraint preserves node–prototype consistency under feature and neighborhood perturbations, enabling robust clustering representation learning.

After training, we fuse the embeddings of the base and augmented views to integrate their complementary information and perform KMeans clustering:
\begin{equation}
    \mathbf Z^{\star}=\tfrac{1}{2}
    \left(\mathbf Z+\widetilde{\mathbf Z}\right).
\end{equation}
{At inference, the second view is built without dropout, so
$\widetilde{\mathbf Z}$ carries the topology-enriched evidence of
$\mathbf T$ and $\mathbf Z$ keeps the base evidence of $\mathbf H$. The
prototypes serve as a shared reference during training, and the final
partition is obtained by KMeans on $\mathbf Z^{\star}$.}
\section{Experiments}
\subsection{Experimental Setup}
\noindent\textbf{Datasets.} We evaluate on 22 graph datasets spanning
diverse graph types and scales; detailed statistics are provided in
Appendix~\ref{app:dataset-statistics}.

\noindent\textbf{Baselines.} We compare VISTA with 32 baselines from four
categories: attribute-missing
graph clustering methods (AMGC~\citep{tu2024amgc}, MVCG~\citep{mvcg2025},
AMMGC~\citep{zhao2025ammgc},
PMAGC~\citep{guan2025pmagc}, CGIR~\citep{cgir2025}, CSAGC~\citep{csagc2026},
HyperAE~\citep{hyperae2026}, and HCN-PAI~\citep{hcnpai2025}), conventional
graph clustering methods (SDCN~\citep{bo2020sdcn}, DFCN~\citep{tu2021dfcn},
DCRN~\citep{liu2022dcrn},
HSAN~\citep{hsan2023}, THESAURUS~\citep{thesaurus2025}, DGAC~\citep{dgac2025},
RAGC~\citep{ragc2025}, and CoCo~\citep{coco2026}), scalable graph clustering
methods (MAGI~\citep{magi2024},
Dink-Net~\citep{liu2023dinknet}, S3GC~\citep{devvrit2022s3gc},
GGD~\citep{zheng2022ggd}, SSGC~\citep{ssgc2021}, SAGSC~\citep{sagsc2023},
M-S2CAG~\citep{ms2cag2025}, and ANCKA~\citep{ancka2024}), and attribute
completion methods (SVGA~\citep{yoo2022svga}, TDAR~\citep{li2025tdar},
MIGDiff~\citep{migdiff2026}, MATE~\citep{peng2024mate}, AMER~\citep{jin2023amer},
SAT~\citep{chen2020sat}, ITR~\citep{tu2022itr}, and PCFI~\citep{um2023pifi}).

\noindent\textbf{Implementation Details.} Experiments are conducted under
60\% node-wise attribute missingness.
We prioritize official implementations and use dataset-specific configurations
provided by the original papers or released code when available; otherwise,
default settings are adopted. {Iterative baselines follow the
checkpoint rule of their official code, all methods share the same missing
masks, and a baseline that collapses on a dataset not covered by its original
paper receives an extended tuning budget.} Results are reported over five random seeds
(41--45) using ACC, Macro-F1, NMI, and ARI.  Runs that exceed the available
memory or fail to produce valid results are reported as \textsc{OOM} or
\textsc{Fail}, respectively.

\subsection{Main Results}
\label{sec:benchmark-results}
Table~\ref{tab:best-family-main} compares VISTA with four families of methods
on 22 datasets under a 60\% attribute-missing rate. For each dataset, we
select the baseline with the highest mean ACC within each family and report
both its ACC and NMI. Full results are provided in
Appendix~\ref{app:benchmark-results}. Among the 17 datasets with complete results, conventional graph clustering methods achieve higher ACC than specialized attribute-missing methods on 10 datasets, while the latter lead on 7. Thus, tailoring a method to attribute-missing graphs does not inherently yield stronger clustering
performance. The remaining five datasets---Flickr, TwitchGamers, Arxiv,
Reddit, and Products---lack complete family-level comparisons because
existing specialized methods have limited scalability on larger graphs.
Overall, VISTA achieves the highest ACC on 16 of 22 datasets and the highest
NMI on 17 of 22, demonstrating consistently competitive performance across
diverse graph scales and datasets.

\begin{table}[!t]
\centering
\setlength{\tabcolsep}{0.5pt}
\setlength{\aboverulesep}{1.5pt}
\setlength{\belowrulesep}{1.5pt}
\renewcommand{\arraystretch}{1.15}
\begin{minipage}[t]{0.49\textwidth}
\centering
\scriptsize
\begin{tabular*}{\linewidth}{@{\extracolsep{\fill}}lccccc@{}}
\toprule
\textbf{Dataset} & \textbf{AM} & \textbf{CG} & \textbf{SC} & \textbf{AC} & \textbf{VISTA}\\
\midrule
\multirow{3}{*}{Cora} & HyperAE & DGAC & S3GC & MIGDiff & \\
 & 68.57 & 70.63 & 70.10 & 69.33 & \textbf{72.70}\\
 & 48.58 & 50.72 & 53.56 & 50.61 & \textbf{54.97}\\
\midrule
\multirow{3}{*}{CiteSeer} & HyperAE & DCRN & ANCKA & MATE & \\
 & 60.39 & 52.94 & 60.21 & 56.21 & \textbf{65.37}\\
 & 32.30 & 28.38 & 33.14 & 28.03 & \textbf{37.67}\\
\midrule
\multirow{3}{*}{DBLP} & PMAGC & THESAURUS & MAGI & MATE & \\
 & 65.28 & 67.00 & 67.95 & 66.44 & \textbf{78.26}\\
 & 32.67 & 31.97 & 28.39 & 33.28 & \textbf{47.03}\\
\midrule
\multirow{3}{*}{PubMed} & AMMGC & DCRN & M-S2CAG & TDAR & \\
 & 66.35 & 64.32 & 70.33 & 68.12 & \textbf{70.70}\\
 & 25.86 & 26.91 & 28.41 & 28.24 & \textbf{32.29}\\
\midrule
\multirow{3}{*}{Photo} & AMMGC & THESAURUS & ANCKA & AMER & \\
 & 76.65 & 78.09 & 76.42 & 74.67 & \textbf{78.61}\\
 & 67.60 & 68.42 & 66.86 & 63.25 & \textbf{71.40}\\
\midrule
\multirow{3}{*}{Flickr} & \multirow{3}{*}{---} & \multirow{3}{*}{---} & Dink-Net & \multirow{3}{*}{---} & \\
 &  &  & \textbf{39.09} &  & 33.12\\
 &  &  & 5.18 &  & \textbf{7.83}\\
\midrule
\multirow{3}{*}{BlogCatalog} & AMGC & DGAC & ANCKA & SVGA & \\
 & 47.65 & 58.19 & \textbf{65.64} & 45.68 & 62.49\\
 & 30.34 & 36.55 & \textbf{40.11} & 27.27 & 38.02\\
\midrule
\multirow{3}{*}{USPS} & HCN-PAI & RAGC & M-S2CAG & MATE & \\
 & 69.71 & 64.58 & 73.59 & 73.67 & \textbf{91.81}\\
 & 67.01 & 57.03 & 73.64 & 72.24 & \textbf{83.68}\\
\midrule
\multirow{3}{*}{HHAR} & AMMGC & DGAC & M-S2CAG & TDAR & \\
 & 71.50 & 62.02 & 78.93 & 71.51 & \textbf{79.70}\\
 & 67.17 & 62.95 & \textbf{75.86} & 72.66 & 74.91\\
\midrule
\multirow{3}{*}{EAT} & AMMGC & RAGC & SAGSC & SAT & \\
 & 54.24 & \textbf{58.30} & 45.26 & 49.32 & 58.25\\
 & 30.77 & 34.21 & 24.66 & 28.02 & \textbf{34.38}\\
\midrule
\multirow{3}{*}{BAT} & AMMGC & HSAN & SAGSC & SAT & \\
 & 65.65 & 76.95 & 50.84 & 59.85 & \textbf{80.61}\\
 & 46.93 & 52.53 & 24.95 & 41.08 & \textbf{56.77}\\
\bottomrule
\end{tabular*}
\end{minipage}
\hfill
\begin{minipage}[t]{0.49\textwidth}
\centering
\scriptsize
\begin{tabular*}{\linewidth}{@{\extracolsep{\fill}}lccccc@{}}
\toprule
\textbf{Dataset} & \textbf{AM} & \textbf{CG} & \textbf{SC} & \textbf{AC} & \textbf{VISTA}\\
\midrule
\multirow{3}{*}{CoraFull} & AMMGC & DGAC & SAGSC & MATE & \\
 & 42.29 & 37.07 & 38.36 & 40.12 & \textbf{42.42}\\
 & 54.30 & 48.30 & 52.74 & 53.81 & \textbf{54.48}\\
\midrule
\multirow{3}{*}{Computers} & PMAGC & DGAC & M-S2CAG & MATE & \\
 & 57.44 & 55.65 & 60.33 & 63.94 & \textbf{64.02}\\
 & 51.95 & \textbf{54.20} & 52.99 & 50.91 & 54.07\\
\midrule
\multirow{3}{*}{CS} & AMMGC & CoCo & ANCKA & MATE & \\
 & 74.98 & 77.00 & 70.74 & 70.22 & \textbf{81.54}\\
 & 71.51 & 71.90 & 72.77 & 72.36 & \textbf{75.34}\\
\midrule
\multirow{3}{*}{Physics} & HCN-PAI & CoCo & SSGC & SVGA & \\
 & 80.80 & 91.50 & 88.78 & 86.23 & \textbf{92.31}\\
 & 60.28 & 75.05 & 71.81 & 68.75 & \textbf{76.06}\\
\midrule
\multirow{3}{*}{Wiki} & AMMGC & DGAC & ANCKA & TDAR & \\
 & 47.52 & 49.19 & 45.44 & 45.82 & \textbf{52.68}\\
 & 40.64 & 46.11 & 41.67 & 44.92 & \textbf{47.22}\\
\midrule
\multirow{3}{*}{UAT} & AMMGC & RAGC & SAGSC & MATE & \\
 & 52.45 & \textbf{57.75} & 46.59 & 48.97 & 54.69\\
 & 23.87 & \textbf{27.05} & 17.75 & 19.28 & 25.92\\
\midrule
\multirow{3}{*}{ACM} & CSAGC & THESAURUS & M-S2CAG & MIGDiff & \\
 & 75.27 & 71.51 & 80.26 & 77.98 & \textbf{82.84}\\
 & 42.12 & 34.67 & 48.17 & 39.74 & \textbf{50.84}\\
\midrule
\multirow{3}{*}{\shortstack[l]{Twitch\\Gamers}} & \multirow{3}{*}{---} & \multirow{3}{*}{---} & SSGC & \multirow{3}{*}{---} & \\
 &  &  & 54.90 &  & \textbf{58.89}\\
 &  &  & 0.59 &  & \textbf{2.15}\\
\midrule
\multirow{3}{*}{Arxiv} & \multirow{3}{*}{---} & \multirow{3}{*}{---} & SAGSC & \multirow{3}{*}{---} & \\
 &  &  & 48.02 &  & \textbf{48.21}\\
 &  &  & \textbf{45.72} &  & 45.04\\
\midrule
\multirow{3}{*}{Reddit} & \multirow{3}{*}{---} & \multirow{3}{*}{---} & MAGI & \multirow{3}{*}{---} & \\
 &  &  & \textbf{88.90} &  & 87.18\\
 &  &  & 85.50 &  & \textbf{85.97}\\
\midrule
\multirow{3}{*}{Products} & \multirow{3}{*}{---} & \multirow{3}{*}{---} & ANCKA & \multirow{3}{*}{---} & \\
 &  &  & \textbf{50.06} &  & 45.45\\
 &  &  & 50.96 &  & \textbf{54.20}\\
\bottomrule
\end{tabular*}
\end{minipage}
\par
\caption{Best-per-family ACC and NMI compared with VISTA. AM: attribute-missing graph clustering; CG: conventional graph clustering; SC: scalable graph clustering; AC: attribute completion.}
\label{tab:best-family-main}
\end{table}

\subsection{Mechanism Analysis}
\label{sec:missing-robustness}
\begin{figure}[t]
    \centering
    \includegraphics[width=0.90\textwidth]{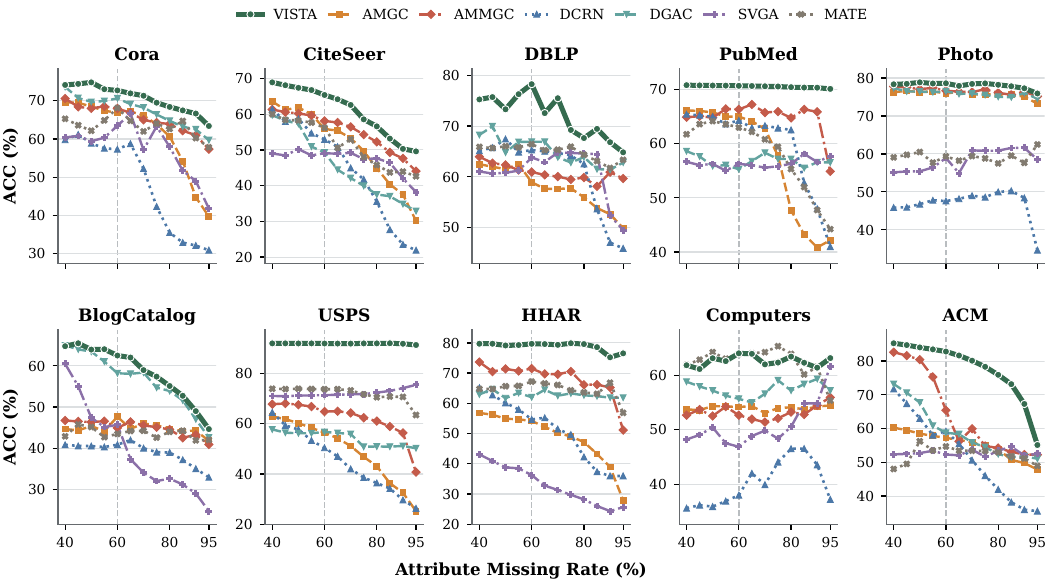}
    \vspace{-14pt}
    \caption{Performance across different missing rates.}
    \label{fig:missing-rate-curves}
\end{figure}

To examine sensitivity to the extent of missingness, we increase the
node-wise attribute-missing rate from 40\% to 95\%, evaluating at intervals
of five percentage points. As shown in Figure~\ref{fig:missing-rate-curves},
VISTA maintains a consistent advantage on most datasets as the missing rate
increases, with only a few exceptions concentrated primarily on Computers.
This suggests that the observed performance fluctuations are not widespread.
Overall, VISTA retains a stable relative advantage even at higher missing
rates, demonstrating robustness to changes in the extent of missingness.
The corresponding NMI, Macro-F1, and ARI results in Appendix~\ref{app:missing-rates}
show the same overall trend.

\refstepcounter{subsection}\noindent\textbf{Robustness to Non-Random Missingness.}
\label{sec:nonrandom-missingness}
Existing attribute-missing graph clustering methods are primarily evaluated
under random missingness, while their robustness to non-random missingness
mechanisms remains insufficiently explored. To address this gap, we further
consider high-degree and high-norm missingness at a fixed 60\% node-wise
attribute-missing rate, making missingness dependent on graph structure and
node attributes, respectively. Full results are provided in
Appendix~\ref{app:missing-mechanisms}.
Table~\ref{tab:missing-mechanisms-main} presents representative datasets
covering diverse graph structures, scales, and clustering characteristics.
VISTA maintains a consistent advantage under both non-random
missingness mechanisms. This indicates that VISTA's performance does not
rely on the assumption of uniformly random missingness.

\begin{table}[tbp]
\centering
\scriptsize
\setlength{\tabcolsep}{2pt}
\renewcommand{\arraystretch}{1.0}
\resizebox{\textwidth}{!}{%
\begin{tabular}{lllrrrrrrrr}
\toprule
Missingness & Dataset & Metric & SDCN & DGAC & THESAURUS & AMGC & AMMGC & HCN-PAI & SVGA & VISTA\\
\midrule
\multirow{12}{*}{High-degree} & \multirow{4}{*}{ACM} & ACC & $46.70\mathbin{\pm}1.40$ & $52.75\mathbin{\pm}1.90$ & $53.17\mathbin{\pm}1.66$ & $43.54\mathbin{\pm}8.30$ & $\underline{68.40\mathbin{\pm}10.28}$ & $57.26\mathbin{\pm}4.89$ & $53.32\mathbin{\pm}0.97$ & $\mathbf{85.45\mathbin{\pm}0.49}$\\
 &  & F1 & $46.73\mathbin{\pm}1.17$ & $52.96\mathbin{\pm}1.67$ & $54.18\mathbin{\pm}1.74$ & $38.57\mathbin{\pm}7.17$ & $\underline{68.38\mathbin{\pm}10.40}$ & $56.27\mathbin{\pm}4.48$ & $54.60\mathbin{\pm}0.96$ & $\mathbf{85.44\mathbin{\pm}0.48}$\\
 &  & NMI & $11.11\mathbin{\pm}0.81$ & $16.99\mathbin{\pm}2.04$ & $20.08\mathbin{\pm}2.20$ & $9.74\mathbin{\pm}15.69$ & $\underline{37.62\mathbin{\pm}6.96}$ & $29.24\mathbin{\pm}3.23$ & $26.49\mathbin{\pm}0.94$ & $\mathbf{55.06\mathbin{\pm}1.35}$\\
 &  & ARI & $6.42\mathbin{\pm}1.38$ & $14.70\mathbin{\pm}3.15$ & $15.33\mathbin{\pm}1.60$ & $9.62\mathbin{\pm}15.02$ & $\underline{38.22\mathbin{\pm}10.45}$ & $24.34\mathbin{\pm}6.20$ & $18.43\mathbin{\pm}1.95$ & $\mathbf{61.25\mathbin{\pm}1.24}$\\
\cmidrule(l){2-11}
 & \multirow{4}{*}{USPS} & ACC & $36.42\mathbin{\pm}2.59$ & $55.91\mathbin{\pm}2.12$ & $56.59\mathbin{\pm}1.77$ & $61.17\mathbin{\pm}2.58$ & $61.41\mathbin{\pm}1.61$ & $69.36\mathbin{\pm}0.37$ & $\underline{70.56\mathbin{\pm}0.60}$ & $\mathbf{91.96\mathbin{\pm}0.14}$\\
 &  & F1 & $39.22\mathbin{\pm}1.27$ & $53.45\mathbin{\pm}2.32$ & $54.77\mathbin{\pm}1.61$ & $59.99\mathbin{\pm}3.10$ & $60.64\mathbin{\pm}1.78$ & $67.50\mathbin{\pm}0.43$ & $\underline{68.74\mathbin{\pm}0.59}$ & $\mathbf{91.28\mathbin{\pm}0.15}$\\
 &  & NMI & $35.26\mathbin{\pm}0.99$ & $58.79\mathbin{\pm}2.45$ & $48.89\mathbin{\pm}1.19$ & $51.52\mathbin{\pm}1.06$ & $56.32\mathbin{\pm}1.39$ & $66.24\mathbin{\pm}0.56$ & $\underline{69.91\mathbin{\pm}0.48}$ & $\mathbf{83.98\mathbin{\pm}0.20}$\\
 &  & ARI & $6.59\mathbin{\pm}1.17$ & $42.88\mathbin{\pm}2.94$ & $40.27\mathbin{\pm}1.60$ & $43.16\mathbin{\pm}1.39$ & $46.32\mathbin{\pm}1.04$ & $58.63\mathbin{\pm}0.74$ & $\underline{60.59\mathbin{\pm}0.77}$ & $\mathbf{84.75\mathbin{\pm}0.27}$\\
\cmidrule(l){2-11}
 & \multirow{4}{*}{CS} & ACC & $42.35\mathbin{\pm}3.20$ & $68.55\mathbin{\pm}1.56$ & $68.16\mathbin{\pm}0.78$ & $75.42\mathbin{\pm}0.73$ & $\underline{76.27\mathbin{\pm}1.34}$ & $61.58\mathbin{\pm}1.07$ & $67.03\mathbin{\pm}1.74$ & $\mathbf{81.10\mathbin{\pm}1.27}$\\
 &  & F1 & $20.19\mathbin{\pm}3.08$ & $63.31\mathbin{\pm}1.85$ & $59.54\mathbin{\pm}1.66$ & $\underline{71.73\mathbin{\pm}1.24}$ & $70.14\mathbin{\pm}1.53$ & $50.93\mathbin{\pm}2.15$ & $66.71\mathbin{\pm}1.82$ & $\mathbf{76.30\mathbin{\pm}3.50}$\\
 &  & NMI & $37.21\mathbin{\pm}4.82$ & $72.41\mathbin{\pm}0.45$ & $72.70\mathbin{\pm}1.00$ & $\underline{76.40\mathbin{\pm}0.47}$ & $73.95\mathbin{\pm}0.88$ & $61.08\mathbin{\pm}1.56$ & $75.02\mathbin{\pm}1.00$ & $\mathbf{77.06\mathbin{\pm}0.57}$\\
 &  & ARI & $26.62\mathbin{\pm}3.69$ & $60.74\mathbin{\pm}2.12$ & $62.15\mathbin{\pm}1.27$ & $67.47\mathbin{\pm}0.46$ & $\underline{68.01\mathbin{\pm}1.09}$ & $51.91\mathbin{\pm}2.14$ & $59.99\mathbin{\pm}3.08$ & $\mathbf{75.90\mathbin{\pm}3.59}$\\
\midrule
\multirow{12}{*}{High-norm} & \multirow{4}{*}{ACM} & ACC & $48.20\mathbin{\pm}2.29$ & $57.85\mathbin{\pm}1.55$ & $\underline{77.57\mathbin{\pm}1.52}$ & $58.21\mathbin{\pm}1.32$ & $63.21\mathbin{\pm}8.51$ & $59.03\mathbin{\pm}6.33$ & $53.30\mathbin{\pm}0.76$ & $\mathbf{82.86\mathbin{\pm}0.26}$\\
 &  & F1 & $42.83\mathbin{\pm}2.07$ & $57.91\mathbin{\pm}2.52$ & $\underline{77.71\mathbin{\pm}1.45}$ & $55.72\mathbin{\pm}1.45$ & $62.19\mathbin{\pm}9.10$ & $58.08\mathbin{\pm}6.47$ & $54.68\mathbin{\pm}0.74$ & $\mathbf{82.97\mathbin{\pm}0.37}$\\
 &  & NMI & $9.81\mathbin{\pm}4.58$ & $19.52\mathbin{\pm}2.34$ & $\underline{42.94\mathbin{\pm}2.77}$ & $35.35\mathbin{\pm}1.03$ & $36.01\mathbin{\pm}5.28$ & $21.83\mathbin{\pm}3.66$ & $28.07\mathbin{\pm}1.08$ & $\mathbf{50.96\mathbin{\pm}0.70}$\\
 &  & ARI & $8.39\mathbin{\pm}6.22$ & $17.18\mathbin{\pm}4.04$ & $\underline{43.11\mathbin{\pm}2.84}$ & $34.85\mathbin{\pm}0.85$ & $35.17\mathbin{\pm}6.60$ & $21.56\mathbin{\pm}3.87$ & $20.33\mathbin{\pm}1.35$ & $\mathbf{54.75\mathbin{\pm}0.33}$\\
\cmidrule(l){2-11}
 & \multirow{4}{*}{USPS} & ACC & $45.62\mathbin{\pm}1.97$ & $54.01\mathbin{\pm}1.62$ & $41.80\mathbin{\pm}3.37$ & $51.14\mathbin{\pm}0.73$ & $64.88\mathbin{\pm}1.94$ & $63.96\mathbin{\pm}3.41$ & $\underline{72.96\mathbin{\pm}0.90}$ & $\mathbf{90.61\mathbin{\pm}0.21}$\\
 &  & F1 & $44.85\mathbin{\pm}2.89$ & $49.68\mathbin{\pm}2.28$ & $41.87\mathbin{\pm}3.57$ & $53.42\mathbin{\pm}0.86$ & $63.24\mathbin{\pm}2.57$ & $62.22\mathbin{\pm}3.88$ & $\underline{71.10\mathbin{\pm}0.74}$ & $\mathbf{89.70\mathbin{\pm}0.23}$\\
 &  & NMI & $44.24\mathbin{\pm}1.06$ & $59.18\mathbin{\pm}1.09$ & $36.77\mathbin{\pm}2.31$ & $44.84\mathbin{\pm}0.53$ & $59.69\mathbin{\pm}2.53$ & $58.92\mathbin{\pm}1.88$ & $\underline{73.23\mathbin{\pm}0.60}$ & $\mathbf{81.91\mathbin{\pm}0.26}$\\
 &  & ARI & $15.00\mathbin{\pm}0.83$ & $42.39\mathbin{\pm}1.86$ & $19.92\mathbin{\pm}2.19$ & $26.13\mathbin{\pm}0.36$ & $50.01\mathbin{\pm}2.47$ & $49.93\mathbin{\pm}2.65$ & $\underline{64.39\mathbin{\pm}0.92}$ & $\mathbf{82.52\mathbin{\pm}0.34}$\\
\cmidrule(l){2-11}
 & \multirow{4}{*}{CS} & ACC & $41.22\mathbin{\pm}5.33$ & $67.47\mathbin{\pm}1.79$ & $66.69\mathbin{\pm}1.43$ & $72.22\mathbin{\pm}0.89$ & $\underline{72.41\mathbin{\pm}1.76}$ & $62.24\mathbin{\pm}0.76$ & $69.27\mathbin{\pm}4.86$ & $\mathbf{80.23\mathbin{\pm}2.06}$\\
 &  & F1 & $17.39\mathbin{\pm}2.97$ & $61.62\mathbin{\pm}2.69$ & $56.20\mathbin{\pm}3.35$ & $66.21\mathbin{\pm}1.56$ & $65.41\mathbin{\pm}4.47$ & $50.52\mathbin{\pm}1.63$ & $\underline{67.61\mathbin{\pm}5.36}$ & $\mathbf{73.51\mathbin{\pm}2.43}$\\
 &  & NMI & $37.58\mathbin{\pm}7.50$ & $71.20\mathbin{\pm}0.94$ & $68.89\mathbin{\pm}1.05$ & $73.48\mathbin{\pm}0.19$ & $71.85\mathbin{\pm}1.35$ & $60.36\mathbin{\pm}2.05$ & $\underline{74.10\mathbin{\pm}1.04}$ & $\mathbf{74.97\mathbin{\pm}0.50}$\\
 &  & ARI & $28.10\mathbin{\pm}9.32$ & $60.08\mathbin{\pm}1.24$ & $59.02\mathbin{\pm}1.30$ & $64.80\mathbin{\pm}0.50$ & $\underline{65.42\mathbin{\pm}0.98}$ & $52.19\mathbin{\pm}1.37$ & $61.78\mathbin{\pm}4.61$ & $\mathbf{75.92\mathbin{\pm}0.72}$\\
\bottomrule
\end{tabular}%
}
\caption{Clustering results under high-degree and high-norm missingness.}
\label{tab:missing-mechanisms-main}
\end{table}

\refstepcounter{subsection}\noindent\textbf{Ablation Analysis.}
We analyze the contribution of each VISTA component, including bounded
attribute recovery (BAR), Laplacian smoothing (LS), and topology-conditioned
view construction (TV). The complete model consists of BAR+LS+TV. The
$\text{w/o}$ variants remove one component from the complete model, whereas
the component-only variants retain only the corresponding input construction
with the shared learner; LS+KMeans directly clusters the smoothed
representation without the learner.

\Needspace{12\baselineskip}
\begingroup
\setlength{\intextsep}{6pt}
\begin{wraptable}{r}{0.667\textwidth}
    \centering
    \setlength{\abovecaptionskip}{0pt}
    \setlength{\belowcaptionskip}{6pt}
    \small
    \setlength{\tabcolsep}{2pt}
    \renewcommand{\arraystretch}{1.05}
    \begin{tabular*}{\linewidth}{@{\extracolsep{\fill}}lrrrrrrrr@{}}
    \toprule
    Metric & VISTA & \shortstack{w/o\\TV} & \shortstack{w/o\\BAR} & \shortstack{w/o\\LS} & \shortstack{LS-\\only} & \shortstack{BAR-\\only} & \shortstack{Raw-\\only} & \shortstack{LS+\\KMeans}\\
    \midrule
    ACC & \textbf{71.12} & 70.61 & 70.58 & 52.97 & 69.58 & 51.08 & 33.40 & 57.93\\
    F1 & \textbf{67.42} & 66.86 & 66.75 & 48.88 & 65.93 & 46.78 & 26.66 & 51.61\\
    NMI & \textbf{53.83} & 53.22 & 53.11 & 34.17 & 52.27 & 31.72 & 14.54 & 43.69\\
    ARI & \textbf{50.10} & 49.54 & 49.71 & 26.70 & 48.45 & 24.31 & 2.73 & 36.60\\
    \bottomrule
    \end{tabular*}
    \caption{Macro-average results for the VISTA ablation study.}
    \label{tab:vista-ablation-summary}
\end{wraptable}
As shown in Table~\ref{tab:vista-ablation-summary},
the complete VISTA achieves the best overall performance. Within this
ablation study, LS provides the largest performance contribution, while BAR
and TV introduce complementary improvements. In addition, the gap between
LS-only and LS+KMeans demonstrates the effectiveness of the VISTA learner
beyond topology smoothing. Complete dataset-level results are deferred to
Appendix~\ref{app:ablations}.

\endgroup

\begin{table}[!htbp]
    \centering
    \setlength{\parskip}{0pt}
    \setlength{\abovecaptionskip}{4pt}
    \scriptsize
    \setlength{\tabcolsep}{3.5pt}
    \renewcommand{\arraystretch}{1.05}
    \resizebox{\textwidth}{!}{%
    \begin{tabular}{lrrrrrrrr}
    \toprule
    & \multicolumn{3}{c}{Fixed representations + KMeans} & \multicolumn{4}{c}{Shared VISTA learner} & Reference\\
    \cmidrule(lr){2-4}\cmidrule(lr){5-8}\cmidrule(l){9-9}
    Metric & \shortstack[c]{FP-\\KMeans} & \shortstack[c]{FP-CMV-\\KMeans} & \shortstack[c]{DTRGC-\\KMeans} & \shortstack[c]{FP-\\VISTA} & \shortstack[c]{FP-CMV-\\VISTA} & \shortstack[c]{DTRGC-\\VISTA} & \shortstack[c]{BAR-CMV-\\VISTA} & \shortstack[c]{VISTA\\(Ours)}\\
    \midrule
    ACC & 41.81 & 45.36 & 32.04 & 58.84 & 50.74 & 40.94 & 49.57 & \textbf{71.12}\\
    F1 & 34.29 & 37.01 & 17.80 & 53.88 & 46.11 & 31.88 & 45.29 & \textbf{67.42}\\
    NMI & 27.40 & 32.42 & 8.47 & 46.00 & 35.63 & 20.08 & 33.90 & \textbf{53.83}\\
    ARI & 15.33 & 22.39 & 5.12 & 37.49 & 26.86 & 13.47 & 25.48 & \textbf{50.10}\\
    \bottomrule
    \end{tabular}%
    }
    \caption{Macro-average results for attribute recovery strategies.}
    \label{tab:recovery-strategy-summary}
\end{table}

\refstepcounter{subsection}\noindent\textbf{Comparison of Attribute Recovery Strategies.}
To examine attribute recovery strategies and how their outputs are used,
we compare three representative approaches: FP recovers missing attributes
through feature propagation, DTRGC uses clustering-driven hierarchical
interpolation, and BAR is VISTA's bounded attribute recovery. We also use
CMV-ND to construct multi-hop neighborhood representations and examine how
recovered information is organized.
Table~\ref{tab:recovery-strategy-summary} reports the macro-average results,
with full dataset-level results provided in Appendix~\ref{app:controlled-frontends}.
When the recovery outputs are held fixed, the shared learner generally
outperforms direct clustering. Under the same FP recovery and encoder
capacity, FP-VISTA performs better overall than FP-CMV-VISTA. When the CMV
representations and learner are kept unchanged, replacing FP with BAR does
not yield an overall improvement. These results suggest that recovering
usable attributes alone is not sufficient for effective clustering. More
complex recovery or additional views do not necessarily improve performance;
what matters is how the recovered information is organized and incorporated
into clustering-oriented representation learning.

\refstepcounter{subsection}\noindent\textbf{Transferability of the Recovery Module.}
To examine whether bounded attribute recovery provides transferable benefits beyond VISTA, we prepend one BAR step and one smoothing step (BAR+LS) to five existing clustering learners: CoCo, Dink-Net, SDCN, SAGSC, and GGD. Figure~\ref{fig:ax-gain-summary} summarizes the mean gains over their original results, with full dataset-level results provided in Appendix~\ref{app:ax-transfer}.
BAR+LS consistently improves all evaluated learners across all metrics, with the largest gains observed for SDCN and GGD. These results suggest that topology-guided recovery can provide useful semantic evidence independently of VISTA’s representation learning framework.

\begingroup
\setlength{\intextsep}{5pt}
\begin{figure}[H]
    \centering
    \includegraphics[width=\textwidth]{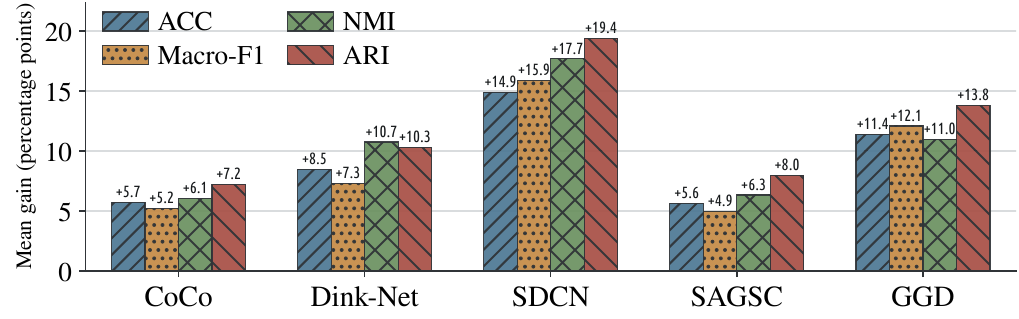}
    \setlength{\abovecaptionskip}{4pt}
    \caption{Mean gains from BAR+LS over the corresponding raw results.}
    \label{fig:ax-gain-summary}
\end{figure}
\endgroup

\Needspace{14\baselineskip}
\refstepcounter{subsection}\noindent\textbf{Computational Efficiency.}
Table~\ref{tab:efficiency-summary} summarizes the average runtime and peak GPU
memory of existing specialized attribute-missing graph clustering methods and
VISTA across benchmark datasets. VISTA maintains consistently low computational
costs in both runtime and memory usage, while several existing specialized
methods incur substantially higher overhead due to more complex recovery or
clustering procedures. These results demonstrate that VISTA achieves
competitive clustering performance without introducing additional computational
complexity. Detailed dataset-level efficiency comparisons and scaling analysis
are provided in Appendices J and K.

\begin{table}[!htbp]
\centering
\setlength{\parskip}{0pt}
\setlength{\abovecaptionskip}{4pt}
\scriptsize
\setlength{\tabcolsep}{3pt}
\renewcommand{\arraystretch}{1.12}
\resizebox{\textwidth}{!}{%
\begin{tabular}{lrrrrrrrrr}
\toprule
Metric & VISTA & AMGC & MVCG & AMMGC & PMAGC & CGIR & CSAGC & HyperAE & HCN-PAI\\
\midrule
Time (s) & \textbf{16.97} & 3748.51 & 701.28 & 273.54 & 165.49 & 1314.99 & 330.30 & 404.56 & 142.13\\
GPU (GiB) & \textbf{2.12} & 3.13 & 13.21 & 6.29 & 3.93 & 7.81 & 10.94 & 10.48 & 6.40\\
\bottomrule
\end{tabular}%
}
\caption{Average runtime and peak GPU memory across benchmark datasets.}
\label{tab:efficiency-summary}
\end{table}

\section{Conclusion}
This work revisits progress in attribute-missing graph clustering and establishes
a comprehensive, reproducible benchmark. Our results show that methods
specifically designed for attribute-missing graphs do not necessarily outperform
conventional graph clustering methods, and that greater model complexity is not
a prerequisite for strong performance. Motivated by these findings, we introduce
VISTA and demonstrate its competitive clustering performance, robustness, and
scalability across varying missing rates, missingness mechanisms, and graph scales.

\section*{Acknowledgments}
This work was supported in part by the Brain Science and Brain-like Intelligence
Technology-National Science and Technology Major Project under Grant
2021ZD0201300, in part by the National Natural Science Foundation of China
under Grants U24A20272 and 62573208, and in part by the Interdisciplinary
Research Program of HUST under Grant 5003170102.

\clearpage
\subsection*{AI use statement}
Generative AI tools were used for language editing and assistance with code
implementation and debugging. All AI-assisted text and code were reviewed and
verified by the authors. The authors take full responsibility for the final
content of this work.

\clearpage
\appendix
\raggedbottom
\setlength{\textfloatsep}{10pt plus 2pt minus 2pt}
\setcounter{topnumber}{4}
\setcounter{bottomnumber}{4}
\setcounter{totalnumber}{6}
\renewcommand{\topfraction}{0.95}
\renewcommand{\bottomfraction}{0.95}
\renewcommand{\textfraction}{0.05}
\renewcommand{\floatpagefraction}{0.95}
\makeatletter
\setlength{\@fptop}{0pt}
\setlength{\@fpsep}{12pt}
\makeatother

\section{Full Benchmark Results}
\label{app:benchmark}
\subsection{Dataset Statistics}
\label{app:dataset-statistics}
We use 22 datasets spanning diverse sources, graph structures, and scales,
including academic networks, social and content networks, product
co-purchase graphs, transportation networks, and graphs constructed from
non-graph data. The benchmark ranges from BAT with 131 nodes to Products with
2,449,029 nodes, and covers between 2 and 70 classes. This range combines
classic small benchmarks with medium- and large-scale graphs, allowing us to
evaluate both clustering quality and scalability. Table~\ref{tab:dataset-statistics}
reports the number of nodes, edges, attribute dimensions, and classes for all
datasets.
Edge counts follow the stored graph representation; undirected edges are
counted in both directions when represented by bidirectional edge indices.
{$h$ is the edge homophily, the fraction of edges whose endpoints
share a class, computed after symmetrizing the graph and removing self-loops.}

\noindent\textbf{Academic and bibliographic networks.} Cora, CiteSeer, and
PubMed are citation networks in which nodes represent papers, edges represent
citations, and attributes are derived primarily from paper text. DBLP and
CoraFull provide larger or more fine-grained bibliographic settings, with
CoraFull covering 70 classes. ACM is another paper network with three research
classes, while CS and Physics are co-authorship networks whose attributes
describe research topics. Arxiv further extends this group to a large paper
network with 40 research areas and text-derived attributes.

\noindent\textbf{Social and content networks.} BlogCatalog represents a social
network of blog users with keyword-based attributes. Flickr, TwitchGamers, and
Reddit provide larger online-network settings, while Wiki represents a network
of Wikipedia pages and their links. These datasets introduce social,
interaction, and text-content relations that differ from citation and
co-authorship graphs.

\noindent\textbf{Product co-purchase networks.} Photo and Computers are
Amazon product co-purchase graphs in which nodes represent products and edges
connect frequently co-purchased items; their attributes are derived from
product review text. Products extends this setting to more than 2.4 million
nodes and 47 product classes, providing the largest scalability test in the
benchmark.

\noindent\textbf{Non-graph data and transportation networks.} USPS contains
handwritten-digit samples represented by 256-dimensional pixel features, and
HHAR contains sensor records from human-activity recognition with 561
attributes. Their graph versions are constructed from sample relationships,
allowing evaluation beyond naturally occurring networks. EAT, BAT, and UAT
are transportation graphs from different regions, adding graph structures
that are distinct from academic, social, and product networks.

\begin{table}[!htbp]
\centering
\scriptsize
\setlength{\tabcolsep}{4.0pt}
\renewcommand{\arraystretch}{1.05}
\resizebox{0.66\textwidth}{!}{%
\begin{tabular}{@{}lrrrrr@{}}
\toprule
Dataset & Nodes & Edges & Dim. & Classes & $h$\\
\midrule
Cora & 2{,}708 & 10{,}556 & 1{,}433 & 7 & 0.81\\
CiteSeer & 3{,}327 & 9{,}104 & 3{,}703 & 6 & 0.74\\
DBLP & 17{,}716 & 105{,}734 & 1{,}639 & 4 & 0.83\\
PubMed & 19{,}717 & 88{,}648 & 500 & 3 & 0.80\\
Photo & 7{,}650 & 238{,}162 & 745 & 8 & 0.83\\
Flickr & 89{,}250 & 899{,}756 & 500 & 7 & 0.32\\
BlogCatalog & 5{,}196 & 343{,}486 & 8{,}189 & 6 & 0.40\\
USPS & 9{,}298 & 27{,}894 & 256 & 10 & 0.96\\
HHAR & 10{,}299 & 30{,}897 & 561 & 6 & 0.94\\
EAT & 399 & 11{,}988 & 203 & 4 & 0.41\\
BAT & 131 & 2{,}077 & 81 & 4 & 0.43\\
CoraFull & 19{,}793 & 126{,}842 & 8{,}710 & 70 & 0.57\\
Computers & 13{,}752 & 491{,}722 & 767 & 10 & 0.78\\
CS & 18{,}333 & 163{,}788 & 6{,}805 & 15 & 0.81\\
Physics & 34{,}493 & 495{,}924 & 8{,}415 & 5 & 0.93\\
Wiki & 2{,}405 & 17{,}981 & 4{,}973 & 17 & 0.61\\
UAT & 1{,}190 & 27{,}198 & 239 & 4 & 0.70\\
ACM & 3{,}025 & 26{,}256 & 1{,}870 & 3 & 0.82\\
TwitchGamers & 168{,}114 & 13{,}595{,}114 & 7 & 2 & 0.55\\
Arxiv & 169{,}343 & 2{,}315{,}598 & 128 & 40 & 0.65\\
Reddit & 232{,}965 & 114{,}615{,}892 & 602 & 41 & 0.76\\
Products & 2{,}449{,}029 & 123{,}718{,}152 & 100 & 47 & 0.81\\
\bottomrule
\end{tabular}
}%
\caption{Dataset statistics.}
\label{tab:dataset-statistics}
\end{table}

\subsection{Benchmark Results by Method Family}
\label{app:benchmark-results}
Tables~\ref{tab:attribute-missing-benchmark}--\ref{tab:generative-missing-benchmark}
report ACC, Macro-F1, NMI, and ARI for attribute-missing, conventional,
scalable, and attribute-completion methods, respectively. Each table includes
VISTA as a common reference under the shared benchmark protocol. Reporting
the metrics together reveals both differences within each family and cases
where label-matching accuracy, class-balanced performance, and partition
agreement favor different methods.

Among the attribute-missing methods in
Table~\ref{tab:attribute-missing-benchmark}, the strongest baseline changes
across datasets and sometimes across metrics on the same dataset. Their
strengths are therefore complementary rather than concentrated in one
consistently dominant approach. VISTA's improvements over this family
generally extend beyond ACC to the other clustering measures, while some
baselines remain competitive on individual metrics. This broader pattern
distinguishes improvements in overall clustering quality from advantages
confined to a particular score.

Table~\ref{tab:attribute-complete-benchmark} shows substantial variation within the conventional family. Strong results are distributed across multiple methods, with relative performance changing across datasets. Therefore, the best-of-family comparison does not imply that any single conventional method is consistently effective under missing attributes. VISTA remains competitive against this diverse set of alternatives.

For the scalable methods in Table~\ref{tab:scalable-complete-benchmark},
execution coverage and clustering quality provide distinct information.
Several methods produce results on large graphs, but their relative rankings
still vary across datasets and metrics. In particular, a leading ACC result
does not always coincide with the strongest Macro-F1 or NMI, making the
joint assessment of these measures important. VISTA combines broad execution
coverage with competitive scores, while other scalable methods remain strong
competitors. Resource and execution failures are recorded separately from
numerical scores rather than treated as poor clustering results.

The attribute-completion methods in
Table~\ref{tab:generative-missing-benchmark} also exhibit dataset-dependent
strengths: different completion pipelines provide the closest comparisons
to VISTA in different settings. Their clustering results reflect the complete
pipeline, including both attribute completion and subsequent representation
learning, rather than reconstruction quality in isolation. The variation
therefore motivates examining how completed attributes are used downstream,
not merely whether a completion stage is present. The controlled comparisons
in Appendix~\ref{app:controlled-frontends} examine these choices more directly.


\begin{table}[!htbp]
\centering
\scriptsize
\setlength{\tabcolsep}{2.2pt}
\renewcommand{\arraystretch}{0.92}
\resizebox{\textwidth}{!}{%
\begin{tabular}{llrrrrrrrrr}
\toprule
Dataset & Metric & AMGC & MVCG & AMMGC & PMAGC & CGIR & CSAGC & HyperAE & HCN-PAI & VISTA\\
\midrule
\multirow{4}{*}{Cora} & ACC & $\textnormal{66.84}\mathbin{\pm}\textnormal{1.88}$ & $\textnormal{64.76}\mathbin{\pm}\textnormal{1.13}$ & $\textnormal{67.95}\mathbin{\pm}\textnormal{1.89}$ & $\textnormal{65.81}\mathbin{\pm}\textnormal{0.76}$ & $\textnormal{60.27}\mathbin{\pm}\textnormal{2.14}$ & $\textnormal{57.05}\mathbin{\pm}\textnormal{3.54}$ & $\underline{\textnormal{68.57}\mathbin{\pm}\textnormal{0.63}}$ & $\textnormal{60.13}\mathbin{\pm}\textnormal{2.19}$ & $\textbf{72.70}\mathbin{\pm}\textbf{1.65}$\\*
 & F1 & $\textnormal{61.13}\mathbin{\pm}\textnormal{1.92}$ & $\textnormal{59.78}\mathbin{\pm}\textnormal{1.96}$ & $\underline{\textnormal{66.04}\mathbin{\pm}\textnormal{2.50}}$ & $\textnormal{63.74}\mathbin{\pm}\textnormal{1.23}$ & $\textnormal{59.41}\mathbin{\pm}\textnormal{1.42}$ & $\textnormal{55.63}\mathbin{\pm}\textnormal{3.05}$ & $\textnormal{63.96}\mathbin{\pm}\textnormal{1.38}$ & $\textnormal{58.45}\mathbin{\pm}\textnormal{2.62}$ & $\textbf{70.23}\mathbin{\pm}\textbf{1.70}$\\
 & NMI & $\textnormal{48.32}\mathbin{\pm}\textnormal{1.36}$ & $\textnormal{43.45}\mathbin{\pm}\textnormal{1.63}$ & $\underline{\textnormal{50.88}\mathbin{\pm}\textnormal{1.32}}$ & $\textnormal{47.66}\mathbin{\pm}\textnormal{1.22}$ & $\textnormal{40.77}\mathbin{\pm}\textnormal{1.28}$ & $\textnormal{38.19}\mathbin{\pm}\textnormal{2.54}$ & $\textnormal{48.58}\mathbin{\pm}\textnormal{0.62}$ & $\textnormal{42.58}\mathbin{\pm}\textnormal{2.06}$ & $\textbf{54.97}\mathbin{\pm}\textbf{1.96}$\\
\bottomrule
\end{tabular}%
}
\par
\normalsize
\caption{Comparison with attribute-missing graph clustering methods.}
\label{tab:attribute-missing-benchmark}
\end{table}

\begin{table}[!htbp]
\centering
\scriptsize
\setlength{\tabcolsep}{2.2pt}
\renewcommand{\arraystretch}{0.92}
\resizebox{\textwidth}{!}{%
\begin{tabular}{llrrrrrrrrr}
\toprule
Dataset & Metric & SDCN & DFCN & DCRN & HSAN & THESAURUS & DGAC & RAGC & CoCo & VISTA\\
\midrule
\multirow{4}{*}{Cora} & ACC & $\textnormal{36.41}\mathbin{\pm}\textnormal{3.65}$ & $\textnormal{47.17}\mathbin{\pm}\textnormal{1.69}$ & $\textnormal{57.30}\mathbin{\pm}\textnormal{1.75}$ & $\textnormal{59.22}\mathbin{\pm}\textnormal{1.18}$ & $\textnormal{68.38}\mathbin{\pm}\textnormal{1.67}$ & $\underline{\textnormal{70.63}\mathbin{\pm}\textnormal{1.55}}$ & $\textnormal{63.01}\mathbin{\pm}\textnormal{1.42}$ & $\textnormal{62.32}\mathbin{\pm}\textnormal{3.59}$ & $\textbf{72.70}\mathbin{\pm}\textbf{1.65}$\\*
 & F1 & $\textnormal{21.50}\mathbin{\pm}\textnormal{4.30}$ & $\textnormal{43.47}\mathbin{\pm}\textnormal{3.38}$ & $\textnormal{45.12}\mathbin{\pm}\textnormal{0.52}$ & $\textnormal{59.67}\mathbin{\pm}\textnormal{1.39}$ & $\textnormal{65.90}\mathbin{\pm}\textnormal{2.91}$ & $\underline{\textnormal{68.11}\mathbin{\pm}\textnormal{2.15}}$ & $\textnormal{62.10}\mathbin{\pm}\textnormal{1.62}$ & $\textnormal{56.46}\mathbin{\pm}\textnormal{2.56}$ & $\textbf{70.23}\mathbin{\pm}\textbf{1.70}$\\
 & NMI & $\textnormal{13.46}\mathbin{\pm}\textnormal{6.24}$ & $\textnormal{32.59}\mathbin{\pm}\textnormal{2.12}$ & $\textnormal{39.69}\mathbin{\pm}\textnormal{2.07}$ & $\textnormal{42.76}\mathbin{\pm}\textnormal{1.66}$ & $\textnormal{49.16}\mathbin{\pm}\textnormal{0.94}$ & $\underline{\textnormal{50.72}\mathbin{\pm}\textnormal{0.85}}$ & $\textnormal{45.45}\mathbin{\pm}\textnormal{1.92}$ & $\textnormal{39.53}\mathbin{\pm}\textnormal{2.77}$ & $\textbf{54.97}\mathbin{\pm}\textbf{1.96}$\\
\bottomrule
\end{tabular}%
}
\par
\normalsize
\caption{Comparison with conventional graph clustering methods.}
\label{tab:attribute-complete-benchmark}
\end{table}

\begin{table}[!htbp]
\centering
\renewcommand{\textnormal}[1]{#1}
\renewcommand{\textbf}[1]{\mathbf{#1}}
\scriptsize
\setlength{\tabcolsep}{2.2pt}
\renewcommand{\arraystretch}{0.92}
\resizebox{\textwidth}{!}{%
\begin{tabular}{llrrrrrrrrr}
\toprule
Dataset & Metric & MAGI & Dink-Net & S3GC & GGD & SSGC & SAGSC & M-S2CAG & ANCKA & VISTA\\
\midrule
\multirow{4}{*}{Cora} & ACC & $\textnormal{66.04}\mathbin{\pm}\textnormal{1.05}$ & $\textnormal{44.08}\mathbin{\pm}\textnormal{9.63}$ & $\underline{\textnormal{70.10}\mathbin{\pm}\textnormal{1.45}}$ & $\textnormal{46.80}\mathbin{\pm}\textnormal{3.29}$ & $\textnormal{61.05}\mathbin{\pm}\textnormal{4.02}$ & $\textnormal{54.70}\mathbin{\pm}\textnormal{1.78}$ & $\textnormal{68.05}\mathbin{\pm}\textnormal{1.78}$ & $\textnormal{61.49}\mathbin{\pm}\textnormal{6.16}$ & $\textbf{72.70}\mathbin{\pm}\textbf{1.65}$\\*
 & F1 & $\textnormal{63.80}\mathbin{\pm}\textnormal{0.88}$ & $\textnormal{43.90}\mathbin{\pm}\textnormal{9.09}$ & $\underline{\textnormal{68.72}\mathbin{\pm}\textnormal{1.51}}$ & $\textnormal{44.09}\mathbin{\pm}\textnormal{5.13}$ & $\textnormal{59.19}\mathbin{\pm}\textnormal{5.86}$ & $\textnormal{53.82}\mathbin{\pm}\textnormal{3.21}$ & $\textnormal{66.56}\mathbin{\pm}\textnormal{1.49}$ & $\textnormal{54.56}\mathbin{\pm}\textnormal{7.94}$ & $\textbf{70.23}\mathbin{\pm}\textbf{1.70}$\\
 & NMI & $\textnormal{45.63}\mathbin{\pm}\textnormal{0.81}$ & $\textnormal{25.64}\mathbin{\pm}\textnormal{7.16}$ & $\underline{\textnormal{53.56}\mathbin{\pm}\textnormal{1.85}}$ & $\textnormal{33.09}\mathbin{\pm}\textnormal{2.66}$ & $\textnormal{48.66}\mathbin{\pm}\textnormal{2.13}$ & $\textnormal{38.09}\mathbin{\pm}\textnormal{2.25}$ & $\textnormal{50.04}\mathbin{\pm}\textnormal{1.18}$ & $\textnormal{48.00}\mathbin{\pm}\textnormal{2.02}$ & $\textbf{54.97}\mathbin{\pm}\textbf{1.96}$\\
\bottomrule
\end{tabular}%
}
\par
\normalsize
\caption{Comparison with scalable graph clustering methods.}
\label{tab:scalable-complete-benchmark}
\end{table}

\begin{table}[!htbp]
\centering
\renewcommand{\textnormal}[1]{#1}
\renewcommand{\textbf}[1]{\mathbf{#1}}
\scriptsize
\setlength{\tabcolsep}{2.2pt}
\renewcommand{\arraystretch}{0.92}
\resizebox{\textwidth}{!}{%
\begin{tabular}{llrrrrrrrrr}
\toprule
Dataset & Metric & SVGA & TDAR & MIGDiff & MATE & AMER & SAT & ITR & PCFI & VISTA\\
\midrule
\multirow{4}{*}{Cora} & ACC & $\textnormal{63.46}\mathbin{\pm}\textnormal{6.31}$ & $\textnormal{69.08}\mathbin{\pm}\textnormal{1.23}$ & $\underline{\textnormal{69.33}\mathbin{\pm}\textnormal{1.51}}$ & $\textnormal{68.12}\mathbin{\pm}\textnormal{2.02}$ & $\textnormal{55.97}\mathbin{\pm}\textnormal{4.19}$ & $\textnormal{47.00}\mathbin{\pm}\textnormal{6.27}$ & $\textnormal{50.52}\mathbin{\pm}\textnormal{3.20}$ & $\textnormal{52.32}\mathbin{\pm}\textnormal{1.51}$ & $\textbf{72.70}\mathbin{\pm}\textbf{1.65}$\\*
 & F1 & $\textnormal{62.46}\mathbin{\pm}\textnormal{5.82}$ & $\textnormal{63.11}\mathbin{\pm}\textnormal{1.19}$ & $\underline{\textnormal{67.40}\mathbin{\pm}\textnormal{1.13}}$ & $\textnormal{61.67}\mathbin{\pm}\textnormal{2.12}$ & $\textnormal{53.56}\mathbin{\pm}\textnormal{2.31}$ & $\textnormal{45.05}\mathbin{\pm}\textnormal{6.07}$ & $\textnormal{49.36}\mathbin{\pm}\textnormal{2.71}$ & $\textnormal{51.61}\mathbin{\pm}\textnormal{5.67}$ & $\textbf{70.23}\mathbin{\pm}\textbf{1.70}$\\
 & NMI & $\textnormal{49.24}\mathbin{\pm}\textnormal{3.70}$ & $\underline{\textnormal{51.07}\mathbin{\pm}\textnormal{1.17}}$ & $\textnormal{50.61}\mathbin{\pm}\textnormal{1.91}$ & $\textnormal{48.75}\mathbin{\pm}\textnormal{1.50}$ & $\textnormal{39.58}\mathbin{\pm}\textnormal{3.61}$ & $\textnormal{26.91}\mathbin{\pm}\textnormal{3.76}$ & $\textnormal{33.24}\mathbin{\pm}\textnormal{3.46}$ & $\textnormal{37.02}\mathbin{\pm}\textnormal{2.69}$ & $\textbf{54.97}\mathbin{\pm}\textbf{1.96}$\\
\bottomrule
\end{tabular}%
}
\par
\normalsize
\caption{Comparison with attribute completion methods.}
\label{tab:generative-missing-benchmark}
\end{table}

\subsection{Robustness to Different Missing Rates}
\label{app:missing-rates}
\begin{figure}[!htbp]
    \centering
    \includegraphics[width=\textwidth]{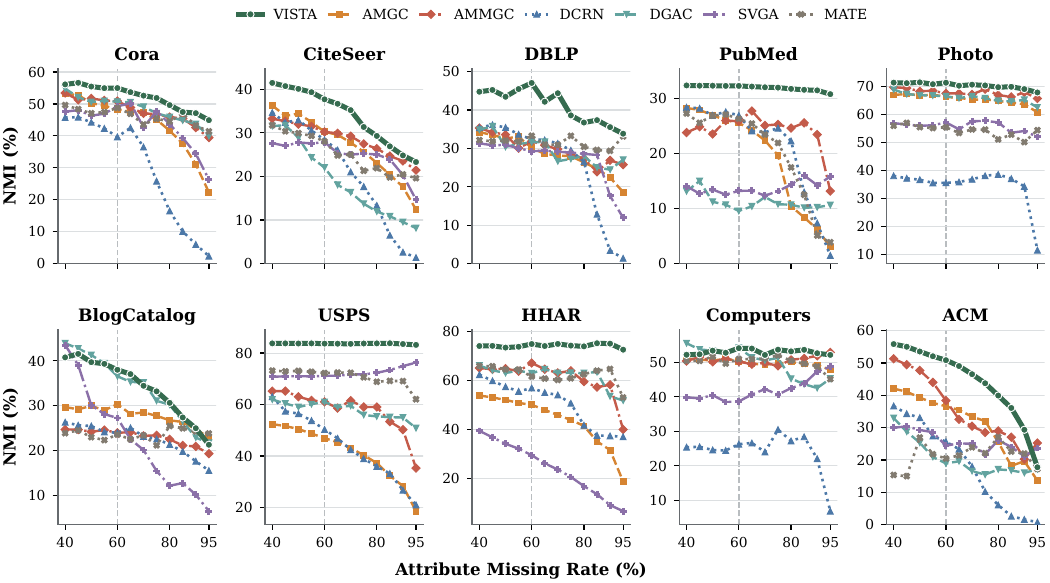}
    \caption{NMI across different attribute missing rates.}
    \label{fig:missing-rate-nmi-curves}
\end{figure}

\begin{figure}[!htbp]
    \centering
    \includegraphics[width=\textwidth]{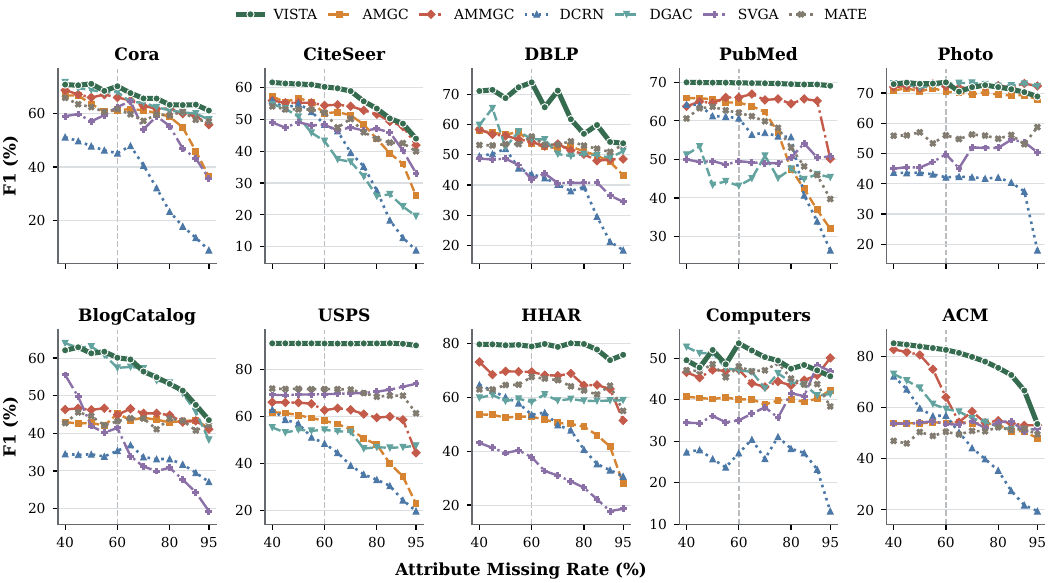}
    \caption{Macro-F1 across different attribute missing rates.}
    \label{fig:missing-rate-f1-curves}
\end{figure}

\begin{figure}[!htbp]
    \centering
    \includegraphics[width=\textwidth]{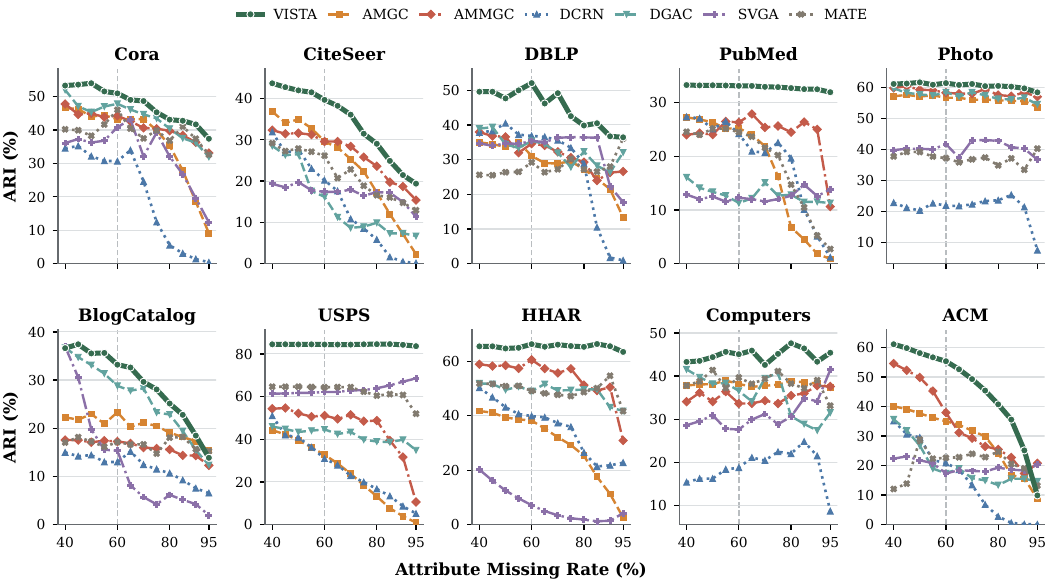}
    \caption{ARI across different attribute missing rates.}
    \label{fig:missing-rate-ari-curves}
\end{figure}

Figures~\ref{fig:missing-rate-nmi-curves}--\ref{fig:missing-rate-ari-curves}
report NMI, Macro-F1, and ARI across different missing rates,
complementing the ACC results in Figure~\ref{fig:missing-rate-curves}.
As the missing rate increases from 40\% to 95\% in five-percentage-point
increments, different methods exhibit varying degrees of performance
degradation. Nevertheless, VISTA maintains a relative advantage on most
datasets across the evaluated range, indicating robustness to different
degrees of attribute information loss.

The curves show pronounced degradation for some baselines as the missing
rate increases, whereas VISTA retains competitive performance in many of
these settings. This pattern is consistent with VISTA's use of the remaining
semantic evidence and graph structure. Specifically, VISTA recovers missing
semantic information through local topology and subsequently combines
structural propagation with clustering-oriented representation learning.
This design allows the limited observed information to be exploited more
fully, helping the resulting representations retain discriminative power
even at high missing rates.

Importantly, this robustness does not mean that VISTA is entirely
insensitive to the missing rate. As missingness increases, the initial
attribute evidence available for semantic recovery diminishes, and VISTA's
performance also declines on some datasets. However, it retains a relative
advantage in most settings. Robustness here therefore refers primarily to
maintaining relative competitiveness as information becomes scarcer, rather
than keeping absolute performance unchanged. These results support the
effectiveness of combining lightweight attribute recovery with
clustering-oriented learning across different degrees of missingness.

Taken together, Figure~\ref{fig:missing-rate-curves} and
Figures~\ref{fig:missing-rate-nmi-curves}--\ref{fig:missing-rate-ari-curves}
show that VISTA's strength lies not in eliminating the performance loss
caused by missing attributes, but in retaining useful clustering information
as the available evidence decreases. By combining local attribute recovery,
graph propagation, and clustering-oriented representation learning, VISTA
maintains effective clustering performance over a broad range of missing
rates.

\section{Ablation Analysis}
\label{app:ablations}
We assess the contribution of VISTA's view construction, sparse attribute
recovery, and Laplacian smoothing.
To make the variants easier to interpret, we denote the topology-conditioned
second view by TV, bounded attribute recovery by BAR, and Laplacian smoothing
by LS. VISTA is the complete BAR+LS+TV pipeline. The $\text{w/o}$ variants
remove TV, BAR, or LS, respectively. LS-only, BAR-only, and Raw-only retain
the corresponding input construction and use the shared learner, while
LS+KMeans directly clusters the fixed smoothed representation without the
VISTA learner. Table~\ref{tab:vista-ablation}
reports ACC, Macro-F1, NMI, and ARI for all variants in a single table.
The table uses BAR+LS+TV as the complete model. Dataset-level entries are left
unbolded; the macro-average
summary and its best-value highlighting are reported in
Table~\ref{tab:vista-ablation-summary}.

\begin{table}[!htbp]
\centering
\renewcommand{\textnormal}[1]{#1}
\renewcommand{\textbf}[1]{\mathbf{#1}}
\caption{Ablation results under a 60\% attribute missing rate.}
\label{tab:vista-ablation}
\tiny
\setlength{\tabcolsep}{1.25pt}
\renewcommand{\arraystretch}{0.72}
\resizebox{\textwidth}{!}{%
\begin{tabular}{llrrrrrrrr}
\toprule
Dataset & Metric & VISTA & w/o TV & w/o BAR & w/o LS & LS-only & BAR-only & Raw-only & LS+KMeans\\
\midrule
\multirow{4}{*}{Cora} & ACC & 72.70$\mathbin{\pm}$1.65 & 73.03$\mathbin{\pm}$1.63 & 72.67$\mathbin{\pm}$1.09 & 38.47$\mathbin{\pm}$1.69 & 71.73$\mathbin{\pm}$0.91 & 35.90$\mathbin{\pm}$1.15 & 27.03$\mathbin{\pm}$0.38 & 61.69$\mathbin{\pm}$5.16\\*
 & F1 & 70.23$\mathbin{\pm}$1.70 & 69.59$\mathbin{\pm}$3.98 & 70.19$\mathbin{\pm}$0.99 & 33.87$\mathbin{\pm}$3.29 & 69.12$\mathbin{\pm}$1.30 & 27.59$\mathbin{\pm}$2.78 & 14.55$\mathbin{\pm}$1.44 & 58.75$\mathbin{\pm}$5.45\\*
 & NMI & 54.97$\mathbin{\pm}$1.96 & 55.05$\mathbin{\pm}$1.64 & 54.69$\mathbin{\pm}$1.79 & 17.00$\mathbin{\pm}$2.67 & 53.77$\mathbin{\pm}$1.43 & 12.83$\mathbin{\pm}$2.53 & 1.97$\mathbin{\pm}$0.48 & 47.46$\mathbin{\pm}$2.38\\*
 & ARI & 50.98$\mathbin{\pm}$4.13 & 51.73$\mathbin{\pm}$2.78 & 51.74$\mathbin{\pm}$2.00 & 10.19$\mathbin{\pm}$1.11 & 50.88$\mathbin{\pm}$1.77 & 6.96$\mathbin{\pm}$2.84 & 0.21$\mathbin{\pm}$0.35 & 41.01$\mathbin{\pm}$4.46\\
\midrule
\multirow{4}{*}{CiteSeer} & ACC & 65.37$\mathbin{\pm}$0.75 & 65.66$\mathbin{\pm}$0.88 & 64.53$\mathbin{\pm}$1.69 & 55.85$\mathbin{\pm}$2.70 & 65.31$\mathbin{\pm}$1.13 & 59.17$\mathbin{\pm}$2.42 & 34.06$\mathbin{\pm}$0.57 & 56.19$\mathbin{\pm}$7.09\\*
 & F1 & 60.22$\mathbin{\pm}$0.96 & 60.52$\mathbin{\pm}$0.98 & 59.52$\mathbin{\pm}$1.69 & 51.88$\mathbin{\pm}$3.65 & 60.16$\mathbin{\pm}$1.28 & 55.49$\mathbin{\pm}$2.30 & 31.29$\mathbin{\pm}$0.70 & 50.87$\mathbin{\pm}$6.17\\*
 & NMI & 37.67$\mathbin{\pm}$0.71 & 38.14$\mathbin{\pm}$0.70 & 36.52$\mathbin{\pm}$1.81 & 28.05$\mathbin{\pm}$1.64 & 37.44$\mathbin{\pm}$1.10 & 31.26$\mathbin{\pm}$2.21 & 14.38$\mathbin{\pm}$0.36 & 32.27$\mathbin{\pm}$3.35\\*
 & ARI & 39.69$\mathbin{\pm}$0.67 & 40.08$\mathbin{\pm}$1.01 & 38.51$\mathbin{\pm}$2.22 & 28.07$\mathbin{\pm}$1.79 & 39.68$\mathbin{\pm}$1.32 & 31.35$\mathbin{\pm}$2.83 & 3.84$\mathbin{\pm}$0.14 & 30.65$\mathbin{\pm}$4.33\\
\midrule
\multirow{4}{*}{DBLP} & ACC & 78.26$\mathbin{\pm}$0.24 & 78.12$\mathbin{\pm}$0.31 & 74.50$\mathbin{\pm}$5.24 & 47.60$\mathbin{\pm}$1.02 & 73.46$\mathbin{\pm}$5.82 & 43.22$\mathbin{\pm}$0.32 & 39.82$\mathbin{\pm}$0.28 & 62.69$\mathbin{\pm}$5.72\\*
 & F1 & 73.95$\mathbin{\pm}$0.32 & 73.80$\mathbin{\pm}$0.33 & 69.46$\mathbin{\pm}$5.56 & 37.15$\mathbin{\pm}$4.91 & 69.37$\mathbin{\pm}$5.76 & 30.68$\mathbin{\pm}$2.46 & 26.05$\mathbin{\pm}$0.73 & 55.86$\mathbin{\pm}$6.63\\*
 & NMI & 47.03$\mathbin{\pm}$0.50 & 46.91$\mathbin{\pm}$0.41 & 43.15$\mathbin{\pm}$4.28 & 11.14$\mathbin{\pm}$2.28 & 43.08$\mathbin{\pm}$4.34 & 5.05$\mathbin{\pm}$1.63 & 2.41$\mathbin{\pm}$1.72 & 35.75$\mathbin{\pm}$1.94\\*
 & ARI & 52.06$\mathbin{\pm}$0.44 & 51.67$\mathbin{\pm}$0.59 & 48.36$\mathbin{\pm}$5.17 & 8.98$\mathbin{\pm}$2.96 & 47.04$\mathbin{\pm}$5.38 & 5.62$\mathbin{\pm}$1.13 & -0.02$\mathbin{\pm}$0.19 & 36.60$\mathbin{\pm}$7.38\\
\midrule
\multirow{4}{*}{PubMed} & ACC & 70.70$\mathbin{\pm}$0.25 & 70.72$\mathbin{\pm}$0.26 & 70.71$\mathbin{\pm}$0.27 & 61.75$\mathbin{\pm}$2.08 & 70.68$\mathbin{\pm}$0.29 & 49.58$\mathbin{\pm}$0.64 & 44.37$\mathbin{\pm}$1.92 & 70.65$\mathbin{\pm}$0.09\\*
 & F1 & 69.86$\mathbin{\pm}$0.22 & 69.88$\mathbin{\pm}$0.23 & 69.89$\mathbin{\pm}$0.23 & 62.00$\mathbin{\pm}$2.35 & 69.86$\mathbin{\pm}$0.27 & 49.31$\mathbin{\pm}$1.11 & 42.02$\mathbin{\pm}$4.57 & 69.85$\mathbin{\pm}$0.08\\*
 & NMI & 32.29$\mathbin{\pm}$0.24 & 32.31$\mathbin{\pm}$0.29 & 32.26$\mathbin{\pm}$0.24 & 24.15$\mathbin{\pm}$2.94 & 32.26$\mathbin{\pm}$0.20 & 13.46$\mathbin{\pm}$1.63 & 6.27$\mathbin{\pm}$2.46 & 32.50$\mathbin{\pm}$0.12\\*
 & ARI & 33.10$\mathbin{\pm}$0.47 & 33.16$\mathbin{\pm}$0.45 & 33.12$\mathbin{\pm}$0.43 & 22.44$\mathbin{\pm}$3.95 & 33.04$\mathbin{\pm}$0.49 & 13.55$\mathbin{\pm}$1.55 & 2.82$\mathbin{\pm}$1.25 & 33.17$\mathbin{\pm}$0.14\\
\midrule
\multirow{4}{*}{Photo} & ACC & 78.61$\mathbin{\pm}$0.95 & 78.80$\mathbin{\pm}$0.79 & 78.06$\mathbin{\pm}$0.86 & 64.27$\mathbin{\pm}$3.10 & 77.21$\mathbin{\pm}$2.70 & 66.35$\mathbin{\pm}$0.44 & 31.54$\mathbin{\pm}$1.89 & 76.70$\mathbin{\pm}$0.77\\*
 & F1 & 73.56$\mathbin{\pm}$1.19 & 73.42$\mathbin{\pm}$1.04 & 71.88$\mathbin{\pm}$1.91 & 57.03$\mathbin{\pm}$4.12 & 70.64$\mathbin{\pm}$5.17 & 60.11$\mathbin{\pm}$0.49 & 25.12$\mathbin{\pm}$5.03 & 69.99$\mathbin{\pm}$2.19\\*
 & NMI & 71.40$\mathbin{\pm}$0.98 & 71.43$\mathbin{\pm}$0.92 & 70.53$\mathbin{\pm}$1.59 & 52.76$\mathbin{\pm}$1.05 & 70.56$\mathbin{\pm}$1.78 & 52.72$\mathbin{\pm}$0.88 & 15.70$\mathbin{\pm}$3.34 & 67.69$\mathbin{\pm}$0.99\\*
 & ARI & 61.47$\mathbin{\pm}$1.68 & 61.64$\mathbin{\pm}$1.57 & 60.37$\mathbin{\pm}$1.60 & 43.10$\mathbin{\pm}$2.30 & 60.09$\mathbin{\pm}$2.56 & 44.33$\mathbin{\pm}$1.01 & 3.06$\mathbin{\pm}$0.51 & 58.15$\mathbin{\pm}$0.82\\
\midrule
\multirow{4}{*}{BlogCatalog} & ACC & 62.49$\mathbin{\pm}$1.08 & 56.13$\mathbin{\pm}$1.80 & 60.65$\mathbin{\pm}$1.85 & 30.41$\mathbin{\pm}$0.52 & 45.93$\mathbin{\pm}$2.41 & 28.20$\mathbin{\pm}$0.96 & 28.40$\mathbin{\pm}$0.74 & 54.24$\mathbin{\pm}$3.77\\*
 & F1 & 60.10$\mathbin{\pm}$1.86 & 55.31$\mathbin{\pm}$1.87 & 58.91$\mathbin{\pm}$1.77 & 31.91$\mathbin{\pm}$0.96 & 46.92$\mathbin{\pm}$2.08 & 29.16$\mathbin{\pm}$1.12 & 29.07$\mathbin{\pm}$1.17 & 52.48$\mathbin{\pm}$3.71\\*
 & NMI & 38.02$\mathbin{\pm}$0.78 & 30.45$\mathbin{\pm}$0.97 & 35.09$\mathbin{\pm}$0.82 & 14.65$\mathbin{\pm}$0.95 & 20.27$\mathbin{\pm}$2.15 & 11.46$\mathbin{\pm}$1.59 & 13.29$\mathbin{\pm}$1.31 & 28.66$\mathbin{\pm}$2.14\\*
 & ARI & 33.19$\mathbin{\pm}$0.83 & 27.06$\mathbin{\pm}$0.62 & 32.83$\mathbin{\pm}$0.69 & 4.87$\mathbin{\pm}$2.05 & 15.57$\mathbin{\pm}$1.93 & 2.90$\mathbin{\pm}$0.17 & 2.58$\mathbin{\pm}$0.26 & 26.59$\mathbin{\pm}$2.78\\
\midrule
\multirow{4}{*}{USPS} & ACC & 91.81$\mathbin{\pm}$0.06 & 91.80$\mathbin{\pm}$0.06 & 91.78$\mathbin{\pm}$0.12 & 62.02$\mathbin{\pm}$2.83 & 91.79$\mathbin{\pm}$0.12 & 63.06$\mathbin{\pm}$1.83 & 31.30$\mathbin{\pm}$0.69 & 70.87$\mathbin{\pm}$3.74\\*
 & F1 & 91.13$\mathbin{\pm}$0.09 & 91.12$\mathbin{\pm}$0.08 & 91.11$\mathbin{\pm}$0.14 & 62.47$\mathbin{\pm}$3.71 & 91.11$\mathbin{\pm}$0.14 & 63.61$\mathbin{\pm}$1.52 & 33.30$\mathbin{\pm}$0.85 & 66.20$\mathbin{\pm}$1.44\\*
 & NMI & 83.68$\mathbin{\pm}$0.11 & 83.68$\mathbin{\pm}$0.11 & 83.67$\mathbin{\pm}$0.19 & 52.45$\mathbin{\pm}$1.12 & 83.67$\mathbin{\pm}$0.19 & 52.62$\mathbin{\pm}$0.68 & 27.85$\mathbin{\pm}$0.90 & 78.04$\mathbin{\pm}$0.49\\*
 & ARI & 84.42$\mathbin{\pm}$0.10 & 84.41$\mathbin{\pm}$0.10 & 84.40$\mathbin{\pm}$0.21 & 37.23$\mathbin{\pm}$0.68 & 84.40$\mathbin{\pm}$0.21 & 37.69$\mathbin{\pm}$0.73 & 3.41$\mathbin{\pm}$0.18 & 66.73$\mathbin{\pm}$4.46\\
\midrule
\multirow{4}{*}{HHAR} & ACC & 79.70$\mathbin{\pm}$1.61 & 79.70$\mathbin{\pm}$1.62 & 79.37$\mathbin{\pm}$0.68 & 66.01$\mathbin{\pm}$0.99 & 78.81$\mathbin{\pm}$1.03 & 66.02$\mathbin{\pm}$1.14 & 33.14$\mathbin{\pm}$2.52 & 57.66$\mathbin{\pm}$7.53\\*
 & F1 & 78.91$\mathbin{\pm}$3.11 & 78.91$\mathbin{\pm}$3.13 & 78.83$\mathbin{\pm}$2.14 & 63.17$\mathbin{\pm}$1.27 & 77.50$\mathbin{\pm}$3.02 & 63.19$\mathbin{\pm}$1.46 & 32.82$\mathbin{\pm}$3.71 & 52.98$\mathbin{\pm}$8.38\\*
 & NMI & 74.91$\mathbin{\pm}$1.68 & 74.92$\mathbin{\pm}$1.68 & 74.60$\mathbin{\pm}$2.15 & 62.17$\mathbin{\pm}$0.55 & 75.52$\mathbin{\pm}$2.29 & 62.19$\mathbin{\pm}$0.63 & 26.34$\mathbin{\pm}$3.60 & 66.12$\mathbin{\pm}$1.97\\*
 & ARI & 66.32$\mathbin{\pm}$1.37 & 66.32$\mathbin{\pm}$1.37 & 65.78$\mathbin{\pm}$1.57 & 55.38$\mathbin{\pm}$0.92 & 66.37$\mathbin{\pm}$1.80 & 55.41$\mathbin{\pm}$1.04 & 6.37$\mathbin{\pm}$0.88 & 47.62$\mathbin{\pm}$7.60\\
\midrule
\multirow{4}{*}{EAT} & ACC & 58.25$\mathbin{\pm}$0.23 & 58.20$\mathbin{\pm}$0.28 & 58.20$\mathbin{\pm}$0.28 & 40.60$\mathbin{\pm}$0.59 & 58.20$\mathbin{\pm}$0.28 & 43.01$\mathbin{\pm}$1.13 & 26.97$\mathbin{\pm}$0.38 & 28.87$\mathbin{\pm}$0.27\\*
 & F1 & 58.42$\mathbin{\pm}$0.21 & 58.35$\mathbin{\pm}$0.29 & 58.35$\mathbin{\pm}$0.28 & 36.33$\mathbin{\pm}$3.32 & 58.34$\mathbin{\pm}$0.28 & 38.72$\mathbin{\pm}$3.39 & 13.78$\mathbin{\pm}$0.84 & 18.82$\mathbin{\pm}$0.30\\*
 & NMI & 34.38$\mathbin{\pm}$0.18 & 34.35$\mathbin{\pm}$0.21 & 34.31$\mathbin{\pm}$0.19 & 10.80$\mathbin{\pm}$0.83 & 34.23$\mathbin{\pm}$0.23 & 11.11$\mathbin{\pm}$1.37 & 3.53$\mathbin{\pm}$0.87 & 4.44$\mathbin{\pm}$0.02\\*
 & ARI & 27.83$\mathbin{\pm}$0.29 & 27.84$\mathbin{\pm}$0.29 & 27.81$\mathbin{\pm}$0.27 & 9.08$\mathbin{\pm}$1.30 & 27.75$\mathbin{\pm}$0.31 & 10.39$\mathbin{\pm}$1.27 & 0.09$\mathbin{\pm}$0.09 & 0.53$\mathbin{\pm}$0.06\\
\midrule
\multirow{4}{*}{BAT} & ACC & 80.61$\mathbin{\pm}$1.02 & 80.31$\mathbin{\pm}$1.00 & 79.23$\mathbin{\pm}$1.25 & 48.55$\mathbin{\pm}$2.20 & 79.39$\mathbin{\pm}$1.43 & 51.30$\mathbin{\pm}$2.72 & 30.99$\mathbin{\pm}$0.68 & 42.59$\mathbin{\pm}$1.47\\*
 & F1 & 80.65$\mathbin{\pm}$0.97 & 80.36$\mathbin{\pm}$0.94 & 79.22$\mathbin{\pm}$1.19 & 46.60$\mathbin{\pm}$3.36 & 79.42$\mathbin{\pm}$1.37 & 46.94$\mathbin{\pm}$2.01 & 20.28$\mathbin{\pm}$2.22 & 36.44$\mathbin{\pm}$2.06\\*
 & NMI & 56.77$\mathbin{\pm}$1.52 & 56.33$\mathbin{\pm}$1.46 & 54.83$\mathbin{\pm}$1.44 & 15.94$\mathbin{\pm}$1.68 & 55.10$\mathbin{\pm}$1.80 & 19.84$\mathbin{\pm}$2.09 & 8.47$\mathbin{\pm}$1.15 & 13.14$\mathbin{\pm}$1.43\\*
 & ARI & 55.76$\mathbin{\pm}$2.13 & 55.14$\mathbin{\pm}$2.06 & 53.34$\mathbin{\pm}$2.26 & 12.96$\mathbin{\pm}$2.26 & 53.51$\mathbin{\pm}$2.65 & 18.22$\mathbin{\pm}$2.44 & 0.40$\mathbin{\pm}$0.13 & 10.12$\mathbin{\pm}$1.06\\
\midrule
\multirow{4}{*}{CoraFull} & ACC & 42.42$\mathbin{\pm}$0.43 & 42.31$\mathbin{\pm}$0.36 & 42.24$\mathbin{\pm}$0.22 & 35.58$\mathbin{\pm}$0.66 & 42.28$\mathbin{\pm}$0.38 & 33.70$\mathbin{\pm}$0.42 & 14.02$\mathbin{\pm}$0.44 & 40.36$\mathbin{\pm}$1.22\\*
 & F1 & 33.62$\mathbin{\pm}$0.68 & 33.39$\mathbin{\pm}$0.58 & 33.49$\mathbin{\pm}$0.67 & 29.98$\mathbin{\pm}$0.53 & 33.53$\mathbin{\pm}$0.35 & 27.99$\mathbin{\pm}$0.69 & 12.08$\mathbin{\pm}$0.51 & 32.06$\mathbin{\pm}$1.11\\*
 & NMI & 54.48$\mathbin{\pm}$0.28 & 54.58$\mathbin{\pm}$0.08 & 54.39$\mathbin{\pm}$0.24 & 46.37$\mathbin{\pm}$0.19 & 54.56$\mathbin{\pm}$0.13 & 43.77$\mathbin{\pm}$0.40 & 20.49$\mathbin{\pm}$0.54 & 54.10$\mathbin{\pm}$0.52\\*
 & ARI & 29.47$\mathbin{\pm}$0.77 & 29.51$\mathbin{\pm}$0.43 & 29.31$\mathbin{\pm}$0.53 & 19.63$\mathbin{\pm}$0.49 & 29.58$\mathbin{\pm}$0.72 & 17.19$\mathbin{\pm}$0.73 & 0.28$\mathbin{\pm}$0.05 & 28.50$\mathbin{\pm}$1.12\\
\midrule
\multirow{4}{*}{Computers} & ACC & 64.02$\mathbin{\pm}$3.93 & 63.78$\mathbin{\pm}$4.30 & 65.31$\mathbin{\pm}$3.04 & 39.45$\mathbin{\pm}$0.33 & 65.33$\mathbin{\pm}$3.01 & 39.35$\mathbin{\pm}$0.63 & 29.55$\mathbin{\pm}$0.82 & 53.61$\mathbin{\pm}$4.33\\*
 & F1 & 53.62$\mathbin{\pm}$2.75 & 52.26$\mathbin{\pm}$5.03 & 51.07$\mathbin{\pm}$2.74 & 25.33$\mathbin{\pm}$1.26 & 51.08$\mathbin{\pm}$2.74 & 24.23$\mathbin{\pm}$2.66 & 9.75$\mathbin{\pm}$1.61 & 37.48$\mathbin{\pm}$10.13\\*
 & NMI & 54.07$\mathbin{\pm}$1.80 & 53.57$\mathbin{\pm}$1.25 & 55.50$\mathbin{\pm}$1.44 & 27.19$\mathbin{\pm}$1.31 & 55.50$\mathbin{\pm}$1.44 & 26.19$\mathbin{\pm}$2.58 & 2.55$\mathbin{\pm}$2.57 & 47.61$\mathbin{\pm}$2.85\\*
 & ARI & 45.07$\mathbin{\pm}$6.16 & 44.93$\mathbin{\pm}$5.99 & 48.63$\mathbin{\pm}$5.48 & 16.87$\mathbin{\pm}$0.68 & 48.65$\mathbin{\pm}$5.45 & 16.35$\mathbin{\pm}$1.29 & 0.73$\mathbin{\pm}$0.61 & 33.75$\mathbin{\pm}$2.62\\
\midrule
\multirow{4}{*}{CS} & ACC & 81.54$\mathbin{\pm}$3.27 & 80.53$\mathbin{\pm}$3.15 & 80.31$\mathbin{\pm}$2.58 & 65.46$\mathbin{\pm}$2.04 & 80.89$\mathbin{\pm}$2.60 & 54.72$\mathbin{\pm}$2.68 & 37.91$\mathbin{\pm}$0.75 & 71.11$\mathbin{\pm}$3.33\\*
 & F1 & 74.36$\mathbin{\pm}$4.26 & 74.87$\mathbin{\pm}$4.49 & 71.84$\mathbin{\pm}$3.42 & 60.41$\mathbin{\pm}$3.67 & 73.51$\mathbin{\pm}$3.94 & 55.40$\mathbin{\pm}$2.67 & 35.62$\mathbin{\pm}$3.86 & 64.74$\mathbin{\pm}$4.22\\*
 & NMI & 75.34$\mathbin{\pm}$0.72 & 75.28$\mathbin{\pm}$0.79 & 74.59$\mathbin{\pm}$0.39 & 61.86$\mathbin{\pm}$1.15 & 74.58$\mathbin{\pm}$0.56 & 53.69$\mathbin{\pm}$1.24 & 34.37$\mathbin{\pm}$0.56 & 72.74$\mathbin{\pm}$1.28\\*
 & ARI & 76.52$\mathbin{\pm}$1.78 & 74.46$\mathbin{\pm}$3.76 & 75.68$\mathbin{\pm}$1.06 & 50.87$\mathbin{\pm}$2.10 & 72.63$\mathbin{\pm}$5.89 & 31.80$\mathbin{\pm}$3.77 & 4.84$\mathbin{\pm}$0.87 & 63.13$\mathbin{\pm}$2.07\\
\midrule
\multirow{4}{*}{Physics} & ACC & 92.31$\mathbin{\pm}$0.26 & 90.97$\mathbin{\pm}$1.29 & 92.23$\mathbin{\pm}$0.22 & 65.30$\mathbin{\pm}$2.68 & 92.01$\mathbin{\pm}$0.13 & 56.47$\mathbin{\pm}$3.55 & 43.54$\mathbin{\pm}$0.81 & 78.16$\mathbin{\pm}$6.12\\*
 & F1 & 89.37$\mathbin{\pm}$0.39 & 87.03$\mathbin{\pm}$2.27 & 89.25$\mathbin{\pm}$0.37 & 65.73$\mathbin{\pm}$1.88 & 88.84$\mathbin{\pm}$0.29 & 56.97$\mathbin{\pm}$2.46 & 32.89$\mathbin{\pm}$2.11 & 69.56$\mathbin{\pm}$6.63\\*
 & NMI & 76.06$\mathbin{\pm}$0.39 & 73.78$\mathbin{\pm}$1.90 & 75.83$\mathbin{\pm}$0.44 & 49.33$\mathbin{\pm}$3.00 & 75.40$\mathbin{\pm}$0.30 & 38.43$\mathbin{\pm}$2.53 & 20.18$\mathbin{\pm}$0.67 & 65.95$\mathbin{\pm}$3.82\\*
 & ARI & 85.32$\mathbin{\pm}$0.33 & 83.78$\mathbin{\pm}$1.13 & 85.19$\mathbin{\pm}$0.23 & 38.29$\mathbin{\pm}$4.47 & 84.70$\mathbin{\pm}$0.23 & 27.89$\mathbin{\pm}$4.80 & 5.14$\mathbin{\pm}$0.97 & 69.33$\mathbin{\pm}$10.03\\
\midrule
\multirow{4}{*}{Wiki} & ACC & 52.68$\mathbin{\pm}$1.22 & 52.68$\mathbin{\pm}$1.22 & 53.06$\mathbin{\pm}$1.76 & 49.23$\mathbin{\pm}$2.70 & 53.05$\mathbin{\pm}$1.78 & 49.56$\mathbin{\pm}$2.49 & 28.32$\mathbin{\pm}$1.83 & 46.70$\mathbin{\pm}$3.97\\*
 & F1 & 42.97$\mathbin{\pm}$1.12 & 42.96$\mathbin{\pm}$1.12 & 43.86$\mathbin{\pm}$1.18 & 39.91$\mathbin{\pm}$1.80 & 43.84$\mathbin{\pm}$1.21 & 40.90$\mathbin{\pm}$1.66 & 21.03$\mathbin{\pm}$1.18 & 37.19$\mathbin{\pm}$3.77\\*
 & NMI & 47.22$\mathbin{\pm}$1.06 & 47.20$\mathbin{\pm}$1.06 & 46.68$\mathbin{\pm}$0.71 & 41.99$\mathbin{\pm}$1.26 & 46.65$\mathbin{\pm}$0.75 & 42.28$\mathbin{\pm}$1.11 & 24.29$\mathbin{\pm}$1.01 & 43.42$\mathbin{\pm}$1.15\\*
 & ARI & 31.11$\mathbin{\pm}$0.65 & 31.00$\mathbin{\pm}$0.69 & 33.22$\mathbin{\pm}$1.45 & 28.37$\mathbin{\pm}$1.49 & 33.19$\mathbin{\pm}$1.51 & 28.07$\mathbin{\pm}$1.43 & 2.32$\mathbin{\pm}$0.34 & 26.07$\mathbin{\pm}$3.34\\
\midrule
\multirow{4}{*}{UAT} & ACC & 54.69$\mathbin{\pm}$1.99 & 54.76$\mathbin{\pm}$1.71 & 54.74$\mathbin{\pm}$1.09 & 48.12$\mathbin{\pm}$1.48 & 54.55$\mathbin{\pm}$1.36 & 47.16$\mathbin{\pm}$1.40 & 32.94$\mathbin{\pm}$1.31 & 38.03$\mathbin{\pm}$2.49\\*
 & F1 & 52.56$\mathbin{\pm}$5.60 & 52.16$\mathbin{\pm}$5.92 & 55.75$\mathbin{\pm}$1.09 & 45.54$\mathbin{\pm}$3.23 & 55.53$\mathbin{\pm}$1.40 & 43.55$\mathbin{\pm}$1.80 & 22.47$\mathbin{\pm}$2.29 & 29.42$\mathbin{\pm}$4.03\\*
 & NMI & 25.92$\mathbin{\pm}$2.40 & 25.85$\mathbin{\pm}$2.18 & 26.47$\mathbin{\pm}$0.56 & 16.61$\mathbin{\pm}$2.72 & 26.26$\mathbin{\pm}$0.88 & 14.21$\mathbin{\pm}$1.98 & 7.28$\mathbin{\pm}$1.48 & 9.46$\mathbin{\pm}$1.45\\*
 & ARI & 24.03$\mathbin{\pm}$1.69 & 24.11$\mathbin{\pm}$1.30 & 22.78$\mathbin{\pm}$1.13 & 14.66$\mathbin{\pm}$1.71 & 22.68$\mathbin{\pm}$1.39 & 13.16$\mathbin{\pm}$1.49 & 2.09$\mathbin{\pm}$0.48 & 6.23$\mathbin{\pm}$0.92\\
\midrule
\multirow{4}{*}{ACM} & ACC & 82.84$\mathbin{\pm}$0.78 & 82.83$\mathbin{\pm}$0.81 & 82.24$\mathbin{\pm}$0.81 & 81.81$\mathbin{\pm}$0.73 & 82.21$\mathbin{\pm}$0.97 & 81.59$\mathbin{\pm}$0.54 & 53.96$\mathbin{\pm}$1.51 & 74.69$\mathbin{\pm}$12.90\\*
 & F1 & 82.69$\mathbin{\pm}$0.78 & 82.68$\mathbin{\pm}$0.82 & 82.07$\mathbin{\pm}$0.82 & 81.67$\mathbin{\pm}$0.73 & 82.05$\mathbin{\pm}$1.00 & 81.44$\mathbin{\pm}$0.54 & 51.10$\mathbin{\pm}$1.79 & 74.76$\mathbin{\pm}$13.05\\*
 & NMI & 50.84$\mathbin{\pm}$1.64 & 50.89$\mathbin{\pm}$1.54 & 49.71$\mathbin{\pm}$1.75 & 48.50$\mathbin{\pm}$1.70 & 49.74$\mathbin{\pm}$1.83 & 48.13$\mathbin{\pm}$1.01 & 17.87$\mathbin{\pm}$2.43 & 43.36$\mathbin{\pm}$10.50\\*
 & ARI & 55.32$\mathbin{\pm}$1.74 & 55.31$\mathbin{\pm}$1.79 & 53.99$\mathbin{\pm}$1.75 & 52.91$\mathbin{\pm}$1.63 & 53.91$\mathbin{\pm}$2.11 & 52.42$\mathbin{\pm}$1.26 & 8.33$\mathbin{\pm}$0.96 & 44.06$\mathbin{\pm}$12.88\\
\bottomrule
\end{tabular}%
}
\end{table}

Table~\ref{tab:vista-ablation} presents detailed ablation results for VISTA
under different component combinations. Overall, the complete BAR+LS+TV
framework provides the most stable performance across the evaluated datasets
and metrics, suggesting that the three components are complementary. Within
the scope of this ablation study, LS is the main source of the performance
gain, while BAR and TV provide additional information on top of the smoothed
representation.

Removing LS causes the clearest degradation. The w/o LS variant retains BAR
and TV but no longer applies Laplacian smoothing, and its performance drops
substantially on many datasets. This result shows that attribute recovery and
view construction alone do not directly produce representations that are
well suited to clustering. LS propagates information along the graph and
further integrates neighborhood semantics, allowing the recovered attributes
to form more discriminative clustering representations. In this framework,
LS therefore provides the central connection between missing semantic
information and graph topology.

By contrast, removing BAR or TV causes relatively limited changes. The w/o BAR
variant retains LS and TV, allowing the model to exploit topology-aware
propagation and the topology-conditioned view. The w/o TV variant retains BAR
and LS, allowing the recovered attributes to be fully exploited through
structural smoothing. Thus, when either BAR or TV is removed individually,
the remaining components can partly compensate for the missing information.
However, LS-only still falls clearly below the complete model, showing that
LS alone is insufficient when both BAR and TV are absent. BAR and TV do not
individually determine the final performance, but they complement LS and
together improve the quality of the learned representation.

The LS-only, BAR-only, and Raw-only variants further clarify the role of the
input-construction modules. LS-only substantially outperforms BAR-only,
indicating that recovering missing attributes alone is insufficient to obtain
a strong clustering structure. BAR provides initial semantic evidence for
missing nodes, whereas LS subsequently propagates this information through
the graph and makes the representation more suitable for clustering. The
inferior Raw-only results show that the VISTA learner cannot by itself recover
effective structural information from a severely incomplete attribute matrix,
which confirms the importance of front-end information construction.

Finally, comparing LS-only with LS+KMeans highlights the contribution of the
VISTA learner. Although the fixed smoothed representation already contains
useful topological information, directly applying KMeans to it performs worse
than optimizing the representation with the shared learner. This indicates
that VISTA's advantage does not come solely from topology smoothing; the
cross-view prototype-learning objective further shapes the representation
space for clustering.

Overall, the ablation results reveal a hierarchical design. BAR provides initial semantic recovery, LS establishes the topology-aware representation, and TV with cross-view prototype learning further refines the clustering space. These lightweight components are complementary rather than merely stacked, jointly improving clustering on attribute-missing graphs.

\section{Robustness to Non-Random Missingness}
\label{app:missing-mechanisms}
Tables~\ref{tab:specific-high_degree} and~\ref{tab:specific-high_norm}
extend Section~\ref{sec:nonrandom-missingness} with results on ten datasets
under high-degree and high-norm node-wise missingness, respectively. Both
settings retain a 60\% attribute missing rate and use seeds 41--45. Results
are percentages reported as mean$\mathbin{\pm}$standard deviation. The highest
and second-highest means in each row are boldfaced and underlined,
respectively; \textsc{OOM} denotes out-of-memory runs. Unlike
the missing-rate sweep, this experiment changes which nodes are more likely
to lose their attributes rather than the overall amount of missing data.
High-degree missingness preferentially selects highly connected nodes,
whereas high-norm missingness favors nodes with larger attribute norms in
the shared standardized feature space. Selection is biased rather than
restricted deterministically to the highest-scoring nodes. The graph itself
is retained in both settings. Thus, the two mechanisms probe robustness to
structure-dependent and attribute-dependent changes in the available
semantic evidence.

The full results show that the advantage extends beyond the three datasets
highlighted in the main text. VISTA achieves the highest mean ACC in all
20 dataset--mechanism comparisons. Its advantage also extends to Macro-F1
and ARI throughout these comparisons, indicating that the improvement is
not restricted to overall label-matching accuracy: it is also reflected in
class-balanced performance and agreement between the predicted and reference
partitions. NMI provides a similar picture. On Physics under high-degree
missingness, THESAURUS has a slightly higher NMI, while VISTA leads on the
other three metrics; under high-norm missingness, VISTA leads on all four.
The overall consistency across metrics is more informative than relying on
a single clustering score.

Comparing the two tables also reveals that the strongest competing method
can change with the missingness mechanism. On ACM, AMMGC is the strongest
baseline on all four metrics under high-degree missingness, whereas
THESAURUS takes that position under high-norm missingness. VISTA remains
ahead in both cases. On USPS, SVGA is the strongest baseline under both
mechanisms, yet VISTA maintains higher scores on all four metrics, with
small standard deviations across the five runs. These examples distinguish
robustness across missingness mechanisms from superiority over a particular
baseline: VISTA remains competitive even when the distribution of missing
attributes changes which alternative method performs best.

This behavior is consistent with the complementary roles of recovery and
representation learning in VISTA. Although the location of missing
attributes changes, BAR can still draw on available neighborhood evidence,
and LS propagates and integrates the recovered information over the retained
graph. The topology-conditioned view and prototype-learning objective then
use these inputs to learn clustering-oriented representations. The two
mechanisms need not affect every dataset in the same direction: for example,
VISTA's ACC is lower under high-norm than high-degree missingness on ACM and
USPS, but slightly higher on Physics. Robustness therefore concerns the
ability to maintain effective clustering under different observation
patterns, rather than identical scores across mechanisms. Together, the
results support the effectiveness of VISTA when attribute availability
depends on either graph structure or node attributes.

\begin{table}[!htbp]
\centering
\renewcommand{\textnormal}[1]{#1}
\renewcommand{\textbf}[1]{\mathbf{#1}}
\scriptsize
\setlength{\tabcolsep}{2.5pt}
\renewcommand{\arraystretch}{1.0}
\resizebox{\textwidth}{!}{%
\begin{tabular}{llrrrrrrrrr}
\toprule
Dataset & Metric & SDCN & DCRN & DGAC & THESAURUS & AMGC & AMMGC & HCN-PAI & SVGA & VISTA\\
\midrule
\multirow{4}{*}{Cora} & ACC & $\textnormal{33.23}\mathbin{\pm}\textnormal{1.98}$ & $\textnormal{30.59}\mathbin{\pm}\textnormal{2.52}$ & $\textnormal{65.60}\mathbin{\pm}\textnormal{2.24}$ & $\textnormal{57.87}\mathbin{\pm}\textnormal{5.49}$ & $\textnormal{63.78}\mathbin{\pm}\textnormal{2.82}$ & $\underline{\textnormal{70.54}\mathbin{\pm}\textnormal{0.99}}$ & $\textnormal{56.03}\mathbin{\pm}\textnormal{2.46}$ & $\textnormal{53.04}\mathbin{\pm}\textnormal{1.83}$ & $\textbf{73.02}\mathbin{\pm}\textbf{1.18}$\\
 & F1 & $\textnormal{17.28}\mathbin{\pm}\textnormal{2.97}$ & $\textnormal{19.52}\mathbin{\pm}\textnormal{3.96}$ & $\textnormal{64.27}\mathbin{\pm}\textnormal{2.82}$ & $\textnormal{52.59}\mathbin{\pm}\textnormal{5.93}$ & $\textnormal{57.78}\mathbin{\pm}\textnormal{3.22}$ & $\underline{\textnormal{69.00}\mathbin{\pm}\textnormal{1.81}}$ & $\textnormal{53.90}\mathbin{\pm}\textnormal{2.48}$ & $\textnormal{46.90}\mathbin{\pm}\textnormal{1.96}$ & $\textbf{69.81}\mathbin{\pm}\textbf{2.17}$\\
 & NMI & $\textnormal{9.70}\mathbin{\pm}\textnormal{3.16}$ & $\textnormal{11.96}\mathbin{\pm}\textnormal{3.53}$ & $\textnormal{46.15}\mathbin{\pm}\textnormal{3.17}$ & $\textnormal{39.09}\mathbin{\pm}\textnormal{4.16}$ & $\textnormal{45.51}\mathbin{\pm}\textnormal{1.43}$ & $\underline{\textnormal{52.47}\mathbin{\pm}\textnormal{0.98}}$ & $\textnormal{41.14}\mathbin{\pm}\textnormal{1.12}$ & $\textnormal{38.28}\mathbin{\pm}\textnormal{1.01}$ & $\textbf{53.90}\mathbin{\pm}\textbf{2.32}$\\
 & ARI & $\textnormal{3.87}\mathbin{\pm}\textnormal{2.31}$ & $\textnormal{4.67}\mathbin{\pm}\textnormal{4.35}$ & $\textnormal{39.98}\mathbin{\pm}\textnormal{2.40}$ & $\textnormal{32.45}\mathbin{\pm}\textnormal{6.70}$ & $\textnormal{38.92}\mathbin{\pm}\textnormal{2.51}$ & $\underline{\textnormal{47.58}\mathbin{\pm}\textnormal{0.58}}$ & $\textnormal{33.96}\mathbin{\pm}\textnormal{2.24}$ & $\textnormal{24.73}\mathbin{\pm}\textnormal{1.63}$ & $\textbf{50.84}\mathbin{\pm}\textbf{3.11}$\\
\midrule
\multirow{4}{*}{CiteSeer} & ACC & $\textnormal{31.10}\mathbin{\pm}\textnormal{2.44}$ & $\textnormal{33.13}\mathbin{\pm}\textnormal{1.25}$ & $\textnormal{40.42}\mathbin{\pm}\textnormal{0.95}$ & $\textnormal{43.80}\mathbin{\pm}\textnormal{1.85}$ & $\textnormal{56.50}\mathbin{\pm}\textnormal{2.13}$ & $\underline{\textnormal{59.09}\mathbin{\pm}\textnormal{2.02}}$ & $\textnormal{46.58}\mathbin{\pm}\textnormal{2.01}$ & $\textnormal{46.91}\mathbin{\pm}\textnormal{2.95}$ & $\textbf{66.85}\mathbin{\pm}\textbf{1.40}$\\
 & F1 & $\textnormal{24.95}\mathbin{\pm}\textnormal{2.36}$ & $\textnormal{26.99}\mathbin{\pm}\textnormal{0.94}$ & $\textnormal{37.25}\mathbin{\pm}\textnormal{1.03}$ & $\textnormal{41.20}\mathbin{\pm}\textnormal{2.08}$ & $\textnormal{52.96}\mathbin{\pm}\textnormal{2.17}$ & $\underline{\textnormal{55.02}\mathbin{\pm}\textnormal{1.84}}$ & $\textnormal{44.32}\mathbin{\pm}\textnormal{1.62}$ & $\textnormal{43.13}\mathbin{\pm}\textnormal{4.29}$ & $\textbf{59.46}\mathbin{\pm}\textbf{1.53}$\\
 & NMI & $\textnormal{8.10}\mathbin{\pm}\textnormal{1.73}$ & $\textnormal{11.37}\mathbin{\pm}\textnormal{1.04}$ & $\textnormal{16.98}\mathbin{\pm}\textnormal{1.04}$ & $\textnormal{19.86}\mathbin{\pm}\textnormal{1.61}$ & $\textnormal{29.23}\mathbin{\pm}\textnormal{1.47}$ & $\underline{\textnormal{31.51}\mathbin{\pm}\textnormal{1.63}}$ & $\textnormal{20.37}\mathbin{\pm}\textnormal{1.14}$ & $\textnormal{25.03}\mathbin{\pm}\textnormal{3.82}$ & $\textbf{38.45}\mathbin{\pm}\textbf{1.60}$\\
 & ARI & $\textnormal{3.93}\mathbin{\pm}\textnormal{2.23}$ & $\textnormal{3.16}\mathbin{\pm}\textnormal{0.61}$ & $\textnormal{6.11}\mathbin{\pm}\textnormal{1.26}$ & $\textnormal{16.31}\mathbin{\pm}\textnormal{1.63}$ & $\textnormal{28.35}\mathbin{\pm}\textnormal{2.23}$ & $\underline{\textnormal{30.79}\mathbin{\pm}\textnormal{2.59}}$ & $\textnormal{19.14}\mathbin{\pm}\textnormal{1.21}$ & $\textnormal{15.23}\mathbin{\pm}\textnormal{2.58}$ & $\textbf{40.68}\mathbin{\pm}\textbf{1.80}$\\
\midrule
\multirow{4}{*}{DBLP} & ACC & $\textnormal{53.99}\mathbin{\pm}\textnormal{2.29}$ & $\textnormal{53.17}\mathbin{\pm}\textnormal{1.22}$ & $\textnormal{61.23}\mathbin{\pm}\textnormal{2.06}$ & $\underline{\textnormal{64.82}\mathbin{\pm}\textnormal{0.96}}$ & $\textnormal{59.93}\mathbin{\pm}\textnormal{3.04}$ & $\textnormal{60.36}\mathbin{\pm}\textnormal{4.40}$ & $\textnormal{52.02}\mathbin{\pm}\textnormal{1.59}$ & $\textnormal{60.23}\mathbin{\pm}\textnormal{0.25}$ & $\textbf{73.09}\mathbin{\pm}\textbf{5.41}$\\
 & F1 & $\textnormal{29.96}\mathbin{\pm}\textnormal{1.02}$ & $\textnormal{35.69}\mathbin{\pm}\textnormal{2.07}$ & $\textnormal{54.02}\mathbin{\pm}\textnormal{5.34}$ & $\underline{\textnormal{58.63}\mathbin{\pm}\textnormal{1.73}}$ & $\textnormal{53.77}\mathbin{\pm}\textnormal{4.30}$ & $\textnormal{55.18}\mathbin{\pm}\textnormal{3.70}$ & $\textnormal{46.99}\mathbin{\pm}\textnormal{1.58}$ & $\textnormal{47.83}\mathbin{\pm}\textnormal{0.29}$ & $\textbf{68.99}\mathbin{\pm}\textbf{5.82}$\\
 & NMI & $\textnormal{9.91}\mathbin{\pm}\textnormal{1.57}$ & $\textnormal{14.41}\mathbin{\pm}\textnormal{1.82}$ & $\textnormal{24.61}\mathbin{\pm}\textnormal{3.40}$ & $\textnormal{30.39}\mathbin{\pm}\textnormal{2.32}$ & $\textnormal{29.59}\mathbin{\pm}\textnormal{2.63}$ & $\underline{\textnormal{32.41}\mathbin{\pm}\textnormal{3.09}}$ & $\textnormal{29.02}\mathbin{\pm}\textnormal{1.46}$ & $\textnormal{30.95}\mathbin{\pm}\textnormal{0.18}$ & $\textbf{42.32}\mathbin{\pm}\textbf{3.09}$\\
 & ARI & $\textnormal{12.52}\mathbin{\pm}\textnormal{2.38}$ & $\textnormal{8.62}\mathbin{\pm}\textnormal{1.37}$ & $\textnormal{26.26}\mathbin{\pm}\textnormal{2.09}$ & $\underline{\textnormal{37.42}\mathbin{\pm}\textnormal{1.48}}$ & $\textnormal{32.90}\mathbin{\pm}\textnormal{3.10}$ & $\textnormal{32.98}\mathbin{\pm}\textnormal{6.33}$ & $\textnormal{26.56}\mathbin{\pm}\textnormal{1.10}$ & $\textnormal{35.50}\mathbin{\pm}\textnormal{0.75}$ & $\textbf{48.26}\mathbin{\pm}\textbf{2.92}$\\
\midrule
\multirow{4}{*}{PubMed} & ACC & $\textnormal{43.88}\mathbin{\pm}\textnormal{2.30}$ & $\underline{\textnormal{68.98}\mathbin{\pm}\textnormal{1.04}}$ & $\textnormal{56.02}\mathbin{\pm}\textnormal{1.56}$ & $\textnormal{40.35}\mathbin{\pm}\textnormal{0.26}$ & $\textnormal{63.85}\mathbin{\pm}\textnormal{1.83}$ & $\textnormal{65.63}\mathbin{\pm}\textnormal{2.43}$ & $\textnormal{62.31}\mathbin{\pm}\textnormal{0.81}$ & $\textnormal{55.94}\mathbin{\pm}\textnormal{0.54}$ & $\textbf{71.00}\mathbin{\pm}\textbf{0.25}$\\
 & F1 & $\textnormal{34.50}\mathbin{\pm}\textnormal{9.51}$ & $\underline{\textnormal{67.97}\mathbin{\pm}\textnormal{0.79}}$ & $\textnormal{44.15}\mathbin{\pm}\textnormal{5.35}$ & $\textnormal{30.67}\mathbin{\pm}\textnormal{3.96}$ & $\textnormal{63.53}\mathbin{\pm}\textnormal{1.82}$ & $\textnormal{65.12}\mathbin{\pm}\textnormal{2.48}$ & $\textnormal{62.10}\mathbin{\pm}\textnormal{0.80}$ & $\textnormal{49.38}\mathbin{\pm}\textnormal{0.52}$ & $\textbf{70.25}\mathbin{\pm}\textbf{0.25}$\\
 & NMI & $\textnormal{4.79}\mathbin{\pm}\textnormal{3.79}$ & $\underline{\textnormal{27.97}\mathbin{\pm}\textnormal{2.10}}$ & $\textnormal{9.70}\mathbin{\pm}\textnormal{1.61}$ & $\textnormal{0.45}\mathbin{\pm}\textnormal{0.34}$ & $\textnormal{23.32}\mathbin{\pm}\textnormal{1.77}$ & $\textnormal{24.50}\mathbin{\pm}\textnormal{3.55}$ & $\textnormal{18.82}\mathbin{\pm}\textnormal{1.12}$ & $\textnormal{12.31}\mathbin{\pm}\textnormal{1.40}$ & $\textbf{32.33}\mathbin{\pm}\textbf{0.31}$\\
 & ARI & $\textnormal{2.57}\mathbin{\pm}\textnormal{1.93}$ & $\underline{\textnormal{29.24}\mathbin{\pm}\textnormal{1.84}}$ & $\textnormal{11.57}\mathbin{\pm}\textnormal{2.14}$ & $\textnormal{0.24}\mathbin{\pm}\textnormal{0.33}$ & $\textnormal{23.06}\mathbin{\pm}\textnormal{2.53}$ & $\textnormal{25.37}\mathbin{\pm}\textnormal{3.86}$ & $\textnormal{19.15}\mathbin{\pm}\textnormal{1.07}$ & $\textnormal{11.87}\mathbin{\pm}\textnormal{0.85}$ & $\textbf{33.44}\mathbin{\pm}\textbf{0.32}$\\
\midrule
\multirow{4}{*}{ACM} & ACC & $\textnormal{46.70}\mathbin{\pm}\textnormal{1.40}$ & $\textnormal{43.36}\mathbin{\pm}\textnormal{2.46}$ & $\textnormal{52.75}\mathbin{\pm}\textnormal{1.90}$ & $\textnormal{53.17}\mathbin{\pm}\textnormal{1.66}$ & $\textnormal{43.54}\mathbin{\pm}\textnormal{8.30}$ & $\underline{\textnormal{68.40}\mathbin{\pm}\textnormal{10.28}}$ & $\textnormal{57.26}\mathbin{\pm}\textnormal{4.89}$ & $\textnormal{53.32}\mathbin{\pm}\textnormal{0.97}$ & $\textbf{85.45}\mathbin{\pm}\textbf{0.49}$\\
 & F1 & $\textnormal{46.73}\mathbin{\pm}\textnormal{1.17}$ & $\textnormal{40.02}\mathbin{\pm}\textnormal{3.52}$ & $\textnormal{52.96}\mathbin{\pm}\textnormal{1.67}$ & $\textnormal{54.18}\mathbin{\pm}\textnormal{1.74}$ & $\textnormal{38.57}\mathbin{\pm}\textnormal{7.17}$ & $\underline{\textnormal{68.38}\mathbin{\pm}\textnormal{10.40}}$ & $\textnormal{56.27}\mathbin{\pm}\textnormal{4.48}$ & $\textnormal{54.60}\mathbin{\pm}\textnormal{0.96}$ & $\textbf{85.44}\mathbin{\pm}\textbf{0.48}$\\
 & NMI & $\textnormal{11.11}\mathbin{\pm}\textnormal{0.81}$ & $\textnormal{7.73}\mathbin{\pm}\textnormal{2.48}$ & $\textnormal{16.99}\mathbin{\pm}\textnormal{2.04}$ & $\textnormal{20.08}\mathbin{\pm}\textnormal{2.20}$ & $\textnormal{9.74}\mathbin{\pm}\textnormal{15.69}$ & $\underline{\textnormal{37.62}\mathbin{\pm}\textnormal{6.96}}$ & $\textnormal{29.24}\mathbin{\pm}\textnormal{3.23}$ & $\textnormal{26.49}\mathbin{\pm}\textnormal{0.94}$ & $\textbf{55.06}\mathbin{\pm}\textbf{1.35}$\\
 & ARI & $\textnormal{6.42}\mathbin{\pm}\textnormal{1.38}$ & $\textnormal{2.54}\mathbin{\pm}\textnormal{1.01}$ & $\textnormal{14.70}\mathbin{\pm}\textnormal{3.15}$ & $\textnormal{15.33}\mathbin{\pm}\textnormal{1.60}$ & $\textnormal{9.62}\mathbin{\pm}\textnormal{15.02}$ & $\underline{\textnormal{38.22}\mathbin{\pm}\textnormal{10.45}}$ & $\textnormal{24.34}\mathbin{\pm}\textnormal{6.20}$ & $\textnormal{18.43}\mathbin{\pm}\textnormal{1.95}$ & $\textbf{61.25}\mathbin{\pm}\textbf{1.24}$\\
\midrule
\multirow{4}{*}{CS} & ACC & $\textnormal{42.35}\mathbin{\pm}\textnormal{3.20}$ & $\textnormal{46.29}\mathbin{\pm}\textnormal{1.41}$ & $\textnormal{68.55}\mathbin{\pm}\textnormal{1.56}$ & $\textnormal{68.16}\mathbin{\pm}\textnormal{0.78}$ & $\textnormal{75.42}\mathbin{\pm}\textnormal{0.73}$ & $\underline{\textnormal{76.27}\mathbin{\pm}\textnormal{1.34}}$ & $\textnormal{61.58}\mathbin{\pm}\textnormal{1.07}$ & $\textnormal{67.03}\mathbin{\pm}\textnormal{1.74}$ & $\textbf{81.10}\mathbin{\pm}\textbf{1.27}$\\
 & F1 & $\textnormal{20.19}\mathbin{\pm}\textnormal{3.08}$ & $\textnormal{28.46}\mathbin{\pm}\textnormal{1.06}$ & $\textnormal{63.31}\mathbin{\pm}\textnormal{1.85}$ & $\textnormal{59.54}\mathbin{\pm}\textnormal{1.66}$ & $\underline{\textnormal{71.73}\mathbin{\pm}\textnormal{1.24}}$ & $\textnormal{70.14}\mathbin{\pm}\textnormal{1.53}$ & $\textnormal{50.93}\mathbin{\pm}\textnormal{2.15}$ & $\textnormal{66.71}\mathbin{\pm}\textnormal{1.82}$ & $\textbf{76.30}\mathbin{\pm}\textbf{3.50}$\\
 & NMI & $\textnormal{37.21}\mathbin{\pm}\textnormal{4.82}$ & $\textnormal{54.03}\mathbin{\pm}\textnormal{2.10}$ & $\textnormal{72.41}\mathbin{\pm}\textnormal{0.45}$ & $\textnormal{72.70}\mathbin{\pm}\textnormal{1.00}$ & $\underline{\textnormal{76.40}\mathbin{\pm}\textnormal{0.47}}$ & $\textnormal{73.95}\mathbin{\pm}\textnormal{0.88}$ & $\textnormal{61.08}\mathbin{\pm}\textnormal{1.56}$ & $\textnormal{75.02}\mathbin{\pm}\textnormal{1.00}$ & $\textbf{77.06}\mathbin{\pm}\textbf{0.57}$\\
 & ARI & $\textnormal{26.62}\mathbin{\pm}\textnormal{3.69}$ & $\textnormal{32.50}\mathbin{\pm}\textnormal{4.34}$ & $\textnormal{60.74}\mathbin{\pm}\textnormal{2.12}$ & $\textnormal{62.15}\mathbin{\pm}\textnormal{1.27}$ & $\textnormal{67.47}\mathbin{\pm}\textnormal{0.46}$ & $\underline{\textnormal{68.01}\mathbin{\pm}\textnormal{1.09}}$ & $\textnormal{51.91}\mathbin{\pm}\textnormal{2.14}$ & $\textnormal{59.99}\mathbin{\pm}\textnormal{3.08}$ & $\textbf{75.90}\mathbin{\pm}\textbf{3.59}$\\
\midrule
\multirow{4}{*}{USPS} & ACC & $\textnormal{36.42}\mathbin{\pm}\textnormal{2.59}$ & $\textnormal{45.78}\mathbin{\pm}\textnormal{1.31}$ & $\textnormal{55.91}\mathbin{\pm}\textnormal{2.12}$ & $\textnormal{56.59}\mathbin{\pm}\textnormal{1.77}$ & $\textnormal{61.17}\mathbin{\pm}\textnormal{2.58}$ & $\textnormal{61.41}\mathbin{\pm}\textnormal{1.61}$ & $\textnormal{69.36}\mathbin{\pm}\textnormal{0.37}$ & $\underline{\textnormal{70.56}\mathbin{\pm}\textnormal{0.60}}$ & $\textbf{91.96}\mathbin{\pm}\textbf{0.14}$\\
 & F1 & $\textnormal{39.22}\mathbin{\pm}\textnormal{1.27}$ & $\textnormal{43.93}\mathbin{\pm}\textnormal{1.63}$ & $\textnormal{53.45}\mathbin{\pm}\textnormal{2.32}$ & $\textnormal{54.77}\mathbin{\pm}\textnormal{1.61}$ & $\textnormal{59.99}\mathbin{\pm}\textnormal{3.10}$ & $\textnormal{60.64}\mathbin{\pm}\textnormal{1.78}$ & $\textnormal{67.50}\mathbin{\pm}\textnormal{0.43}$ & $\underline{\textnormal{68.74}\mathbin{\pm}\textnormal{0.59}}$ & $\textbf{91.28}\mathbin{\pm}\textbf{0.15}$\\
 & NMI & $\textnormal{35.26}\mathbin{\pm}\textnormal{0.99}$ & $\textnormal{43.83}\mathbin{\pm}\textnormal{1.79}$ & $\textnormal{58.79}\mathbin{\pm}\textnormal{2.45}$ & $\textnormal{48.89}\mathbin{\pm}\textnormal{1.19}$ & $\textnormal{51.52}\mathbin{\pm}\textnormal{1.06}$ & $\textnormal{56.32}\mathbin{\pm}\textnormal{1.39}$ & $\textnormal{66.24}\mathbin{\pm}\textnormal{0.56}$ & $\underline{\textnormal{69.91}\mathbin{\pm}\textnormal{0.48}}$ & $\textbf{83.98}\mathbin{\pm}\textbf{0.20}$\\
 & ARI & $\textnormal{6.59}\mathbin{\pm}\textnormal{1.17}$ & $\textnormal{26.57}\mathbin{\pm}\textnormal{3.29}$ & $\textnormal{42.88}\mathbin{\pm}\textnormal{2.94}$ & $\textnormal{40.27}\mathbin{\pm}\textnormal{1.60}$ & $\textnormal{43.16}\mathbin{\pm}\textnormal{1.39}$ & $\textnormal{46.32}\mathbin{\pm}\textnormal{1.04}$ & $\textnormal{58.63}\mathbin{\pm}\textnormal{0.74}$ & $\underline{\textnormal{60.59}\mathbin{\pm}\textnormal{0.77}}$ & $\textbf{84.75}\mathbin{\pm}\textbf{0.27}$\\
\midrule
\multirow{4}{*}{HHAR} & ACC & $\textnormal{35.87}\mathbin{\pm}\textnormal{3.26}$ & $\textnormal{36.29}\mathbin{\pm}\textnormal{1.25}$ & $\textnormal{61.12}\mathbin{\pm}\textnormal{2.81}$ & $\textnormal{47.12}\mathbin{\pm}\textnormal{0.69}$ & $\textnormal{56.30}\mathbin{\pm}\textnormal{0.79}$ & $\underline{\textnormal{68.16}\mathbin{\pm}\textnormal{5.75}}$ & $\textnormal{50.52}\mathbin{\pm}\textnormal{2.23}$ & $\textnormal{34.64}\mathbin{\pm}\textnormal{0.19}$ & $\textbf{79.25}\mathbin{\pm}\textbf{1.69}$\\
 & F1 & $\textnormal{35.26}\mathbin{\pm}\textnormal{6.60}$ & $\textnormal{35.45}\mathbin{\pm}\textnormal{2.02}$ & $\textnormal{57.51}\mathbin{\pm}\textnormal{2.45}$ & $\textnormal{46.43}\mathbin{\pm}\textnormal{1.76}$ & $\textnormal{53.44}\mathbin{\pm}\textnormal{0.58}$ & $\underline{\textnormal{65.86}\mathbin{\pm}\textnormal{7.29}}$ & $\textnormal{48.15}\mathbin{\pm}\textnormal{3.87}$ & $\textnormal{34.99}\mathbin{\pm}\textnormal{0.32}$ & $\textbf{79.14}\mathbin{\pm}\textbf{1.52}$\\
 & NMI & $\textnormal{27.66}\mathbin{\pm}\textnormal{6.05}$ & $\textnormal{38.06}\mathbin{\pm}\textnormal{1.38}$ & $\textnormal{61.69}\mathbin{\pm}\textnormal{2.94}$ & $\textnormal{40.94}\mathbin{\pm}\textnormal{1.70}$ & $\textnormal{53.78}\mathbin{\pm}\textnormal{0.82}$ & $\underline{\textnormal{65.04}\mathbin{\pm}\textnormal{3.43}}$ & $\textnormal{46.84}\mathbin{\pm}\textnormal{0.77}$ & $\textnormal{28.33}\mathbin{\pm}\textnormal{0.14}$ & $\textbf{73.46}\mathbin{\pm}\textbf{0.94}$\\
 & ARI & $\textnormal{7.47}\mathbin{\pm}\textnormal{2.60}$ & $\textnormal{20.87}\mathbin{\pm}\textnormal{0.61}$ & $\textnormal{47.22}\mathbin{\pm}\textnormal{4.65}$ & $\textnormal{26.44}\mathbin{\pm}\textnormal{2.26}$ & $\textnormal{40.98}\mathbin{\pm}\textnormal{1.55}$ & $\underline{\textnormal{57.80}\mathbin{\pm}\textnormal{4.83}}$ & $\textnormal{31.84}\mathbin{\pm}\textnormal{1.12}$ & $\textnormal{6.76}\mathbin{\pm}\textnormal{0.05}$ & $\textbf{65.14}\mathbin{\pm}\textbf{1.47}$\\
\midrule
\multirow{4}{*}{BAT} & ACC & $\textnormal{36.03}\mathbin{\pm}\textnormal{2.01}$ & $\textnormal{57.56}\mathbin{\pm}\textnormal{3.37}$ & $\textnormal{63.51}\mathbin{\pm}\textnormal{2.13}$ & $\underline{\textnormal{71.45}\mathbin{\pm}\textnormal{3.43}}$ & $\textnormal{41.07}\mathbin{\pm}\textnormal{2.34}$ & $\textnormal{66.11}\mathbin{\pm}\textnormal{2.03}$ & $\textnormal{50.53}\mathbin{\pm}\textnormal{1.22}$ & $\textnormal{48.24}\mathbin{\pm}\textnormal{3.84}$ & $\textbf{78.62}\mathbin{\pm}\textbf{0.97}$\\
 & F1 & $\textnormal{28.12}\mathbin{\pm}\textnormal{2.74}$ & $\textnormal{55.73}\mathbin{\pm}\textnormal{4.65}$ & $\textnormal{63.42}\mathbin{\pm}\textnormal{2.44}$ & $\underline{\textnormal{70.90}\mathbin{\pm}\textnormal{4.29}}$ & $\textnormal{36.52}\mathbin{\pm}\textnormal{3.04}$ & $\textnormal{62.88}\mathbin{\pm}\textnormal{3.29}$ & $\textnormal{47.44}\mathbin{\pm}\textnormal{1.53}$ & $\textnormal{43.07}\mathbin{\pm}\textnormal{4.12}$ & $\textbf{78.65}\mathbin{\pm}\textbf{0.94}$\\
 & NMI & $\textnormal{19.41}\mathbin{\pm}\textnormal{2.97}$ & $\textnormal{39.30}\mathbin{\pm}\textnormal{1.99}$ & $\textnormal{42.18}\mathbin{\pm}\textnormal{2.81}$ & $\underline{\textnormal{46.04}\mathbin{\pm}\textnormal{4.61}}$ & $\textnormal{20.16}\mathbin{\pm}\textnormal{2.61}$ & $\textnormal{45.98}\mathbin{\pm}\textnormal{1.32}$ & $\textnormal{27.20}\mathbin{\pm}\textnormal{7.92}$ & $\textnormal{29.48}\mathbin{\pm}\textnormal{5.49}$ & $\textbf{54.08}\mathbin{\pm}\textbf{1.26}$\\
 & ARI & $\textnormal{5.25}\mathbin{\pm}\textnormal{1.07}$ & $\textnormal{27.86}\mathbin{\pm}\textnormal{2.03}$ & $\textnormal{33.17}\mathbin{\pm}\textnormal{3.90}$ & $\underline{\textnormal{41.56}\mathbin{\pm}\textnormal{5.04}}$ & $\textnormal{11.79}\mathbin{\pm}\textnormal{4.16}$ & $\textnormal{41.41}\mathbin{\pm}\textnormal{1.36}$ & $\textnormal{21.02}\mathbin{\pm}\textnormal{5.68}$ & $\textnormal{19.52}\mathbin{\pm}\textnormal{6.87}$ & $\textbf{52.20}\mathbin{\pm}\textbf{1.79}$\\
\midrule
\multirow{4}{*}{Physics} & ACC & $\textnormal{72.76}\mathbin{\pm}\textnormal{6.78}$ & \multicolumn{1}{c}{\multirow{4}{*}{\textsc{OOM}}} & $\textnormal{80.40}\mathbin{\pm}\textnormal{2.18}$ & $\underline{\textnormal{90.83}\mathbin{\pm}\textnormal{1.68}}$ & $\textnormal{67.60}\mathbin{\pm}\textnormal{10.22}$ & $\textnormal{71.96}\mathbin{\pm}\textnormal{2.21}$ & $\textnormal{78.82}\mathbin{\pm}\textnormal{4.21}$ & $\textnormal{88.99}\mathbin{\pm}\textnormal{0.29}$ & $\textbf{91.82}\mathbin{\pm}\textbf{0.16}$\\
 & F1 & $\textnormal{56.32}\mathbin{\pm}\textnormal{8.85}$ &  & $\textnormal{74.23}\mathbin{\pm}\textnormal{4.58}$ & $\underline{\textnormal{86.99}\mathbin{\pm}\textnormal{2.57}}$ & $\textnormal{65.88}\mathbin{\pm}\textnormal{8.85}$ & $\textnormal{64.57}\mathbin{\pm}\textnormal{6.41}$ & $\textnormal{64.88}\mathbin{\pm}\textnormal{5.44}$ & $\textnormal{84.66}\mathbin{\pm}\textnormal{0.50}$ & $\textbf{88.84}\mathbin{\pm}\textbf{0.25}$\\
 & NMI & $\textnormal{46.97}\mathbin{\pm}\textnormal{10.49}$ &  & $\textnormal{60.02}\mathbin{\pm}\textnormal{3.57}$ & $\textbf{75.70}\mathbin{\pm}\textbf{2.73}$ & $\textnormal{62.27}\mathbin{\pm}\textnormal{2.04}$ & $\textnormal{55.78}\mathbin{\pm}\textnormal{2.22}$ & $\textnormal{60.68}\mathbin{\pm}\textnormal{4.24}$ & $\textnormal{72.39}\mathbin{\pm}\textnormal{0.29}$ & $\underline{\textnormal{74.99}\mathbin{\pm}\textnormal{0.29}}$\\
 & ARI & $\textnormal{45.76}\mathbin{\pm}\textnormal{12.50}$ &  & $\textnormal{64.90}\mathbin{\pm}\textnormal{2.38}$ & $\underline{\textnormal{83.84}\mathbin{\pm}\textnormal{2.55}}$ & $\textnormal{54.72}\mathbin{\pm}\textnormal{6.60}$ & $\textnormal{53.60}\mathbin{\pm}\textnormal{7.76}$ & $\textnormal{70.74}\mathbin{\pm}\textnormal{4.78}$ & $\textnormal{80.82}\mathbin{\pm}\textnormal{0.20}$ & $\textbf{84.18}\mathbin{\pm}\textbf{0.21}$\\
\bottomrule
\end{tabular}%
}
\par
\normalsize
\caption{Clustering results under high-degree missingness.}
\label{tab:specific-high_degree}
\end{table}

\begin{table}[!htbp]
\centering
\renewcommand{\textnormal}[1]{#1}
\renewcommand{\textbf}[1]{\mathbf{#1}}
\scriptsize
\setlength{\tabcolsep}{2.5pt}
\renewcommand{\arraystretch}{1.0}
\resizebox{\textwidth}{!}{%
\begin{tabular}{llrrrrrrrrr}
\toprule
Dataset & Metric & SDCN & DCRN & DGAC & THESAURUS & AMGC & AMMGC & HCN-PAI & SVGA & VISTA\\
\midrule
\multirow{4}{*}{Cora} & ACC & $\textnormal{36.21}\mathbin{\pm}\textnormal{3.05}$ & $\textnormal{54.18}\mathbin{\pm}\textnormal{1.44}$ & $\underline{\textnormal{68.53}\mathbin{\pm}\textnormal{1.75}}$ & $\textnormal{67.61}\mathbin{\pm}\textnormal{2.67}$ & $\textnormal{66.95}\mathbin{\pm}\textnormal{1.35}$ & $\textnormal{67.97}\mathbin{\pm}\textnormal{0.94}$ & $\textnormal{57.78}\mathbin{\pm}\textnormal{5.26}$ & $\textnormal{59.71}\mathbin{\pm}\textnormal{5.46}$ & $\textbf{73.16}\mathbin{\pm}\textbf{0.66}$\\
 & F1 & $\textnormal{22.64}\mathbin{\pm}\textnormal{5.09}$ & $\textnormal{48.62}\mathbin{\pm}\textnormal{3.90}$ & $\textnormal{65.20}\mathbin{\pm}\textnormal{1.64}$ & $\textnormal{65.75}\mathbin{\pm}\textnormal{2.90}$ & $\textnormal{63.23}\mathbin{\pm}\textnormal{0.96}$ & $\underline{\textnormal{66.91}\mathbin{\pm}\textnormal{1.55}}$ & $\textnormal{55.74}\mathbin{\pm}\textnormal{5.07}$ & $\textnormal{55.23}\mathbin{\pm}\textnormal{7.97}$ & $\textbf{70.82}\mathbin{\pm}\textbf{0.40}$\\
 & NMI & $\textnormal{10.90}\mathbin{\pm}\textnormal{3.03}$ & $\textnormal{38.65}\mathbin{\pm}\textnormal{2.38}$ & $\textnormal{49.05}\mathbin{\pm}\textnormal{1.25}$ & $\textnormal{48.38}\mathbin{\pm}\textnormal{1.32}$ & $\textnormal{49.19}\mathbin{\pm}\textnormal{1.18}$ & $\underline{\textnormal{50.54}\mathbin{\pm}\textnormal{0.85}}$ & $\textnormal{40.64}\mathbin{\pm}\textnormal{2.73}$ & $\textnormal{46.55}\mathbin{\pm}\textnormal{3.13}$ & $\textbf{55.11}\mathbin{\pm}\textbf{0.82}$\\
 & ARI & $\textnormal{8.33}\mathbin{\pm}\textnormal{6.17}$ & $\textnormal{26.22}\mathbin{\pm}\textnormal{1.58}$ & $\underline{\textnormal{44.17}\mathbin{\pm}\textnormal{3.72}}$ & $\textnormal{42.44}\mathbin{\pm}\textnormal{4.94}$ & $\textnormal{42.41}\mathbin{\pm}\textnormal{1.97}$ & $\textnormal{43.32}\mathbin{\pm}\textnormal{0.18}$ & $\textnormal{33.36}\mathbin{\pm}\textnormal{3.52}$ & $\textnormal{38.22}\mathbin{\pm}\textnormal{3.73}$ & $\textbf{51.71}\mathbin{\pm}\textbf{1.46}$\\
\midrule
\multirow{4}{*}{CiteSeer} & ACC & $\textnormal{33.53}\mathbin{\pm}\textnormal{2.39}$ & $\textnormal{50.67}\mathbin{\pm}\textnormal{0.84}$ & $\textnormal{48.30}\mathbin{\pm}\textnormal{2.75}$ & $\textnormal{52.67}\mathbin{\pm}\textnormal{4.16}$ & $\underline{\textnormal{58.54}\mathbin{\pm}\textnormal{1.99}}$ & $\textnormal{58.26}\mathbin{\pm}\textnormal{2.32}$ & $\textnormal{44.09}\mathbin{\pm}\textnormal{1.22}$ & $\textnormal{47.84}\mathbin{\pm}\textnormal{2.34}$ & $\textbf{64.75}\mathbin{\pm}\textbf{0.57}$\\
 & F1 & $\textnormal{24.85}\mathbin{\pm}\textnormal{4.58}$ & $\textnormal{45.73}\mathbin{\pm}\textnormal{1.19}$ & $\textnormal{42.19}\mathbin{\pm}\textnormal{2.64}$ & $\textnormal{50.38}\mathbin{\pm}\textnormal{4.35}$ & $\underline{\textnormal{55.25}\mathbin{\pm}\textnormal{1.85}}$ & $\textnormal{55.15}\mathbin{\pm}\textnormal{2.15}$ & $\textnormal{42.49}\mathbin{\pm}\textnormal{1.13}$ & $\textnormal{46.74}\mathbin{\pm}\textnormal{3.01}$ & $\textbf{59.98}\mathbin{\pm}\textbf{0.67}$\\
 & NMI & $\textnormal{11.09}\mathbin{\pm}\textnormal{2.20}$ & $\textnormal{26.33}\mathbin{\pm}\textnormal{0.57}$ & $\textnormal{21.01}\mathbin{\pm}\textnormal{1.80}$ & $\textnormal{26.83}\mathbin{\pm}\textnormal{2.48}$ & $\underline{\textnormal{31.41}\mathbin{\pm}\textnormal{1.68}}$ & $\textnormal{30.63}\mathbin{\pm}\textnormal{2.43}$ & $\textnormal{19.63}\mathbin{\pm}\textnormal{0.76}$ & $\textnormal{25.41}\mathbin{\pm}\textnormal{2.66}$ & $\textbf{37.46}\mathbin{\pm}\textbf{1.00}$\\
 & ARI & $\textnormal{6.29}\mathbin{\pm}\textnormal{1.49}$ & $\textnormal{16.32}\mathbin{\pm}\textnormal{1.84}$ & $\textnormal{14.72}\mathbin{\pm}\textnormal{3.13}$ & $\textnormal{25.28}\mathbin{\pm}\textnormal{2.76}$ & $\underline{\textnormal{31.00}\mathbin{\pm}\textnormal{2.39}}$ & $\textnormal{30.11}\mathbin{\pm}\textnormal{2.90}$ & $\textnormal{17.50}\mathbin{\pm}\textnormal{1.48}$ & $\textnormal{19.33}\mathbin{\pm}\textnormal{1.42}$ & $\textbf{38.94}\mathbin{\pm}\textbf{0.74}$\\
\midrule
\multirow{4}{*}{DBLP} & ACC & $\textnormal{47.96}\mathbin{\pm}\textnormal{4.91}$ & $\textnormal{64.18}\mathbin{\pm}\textnormal{1.04}$ & $\textnormal{64.20}\mathbin{\pm}\textnormal{1.85}$ & $\underline{\textnormal{66.53}\mathbin{\pm}\textnormal{4.70}}$ & $\textnormal{58.38}\mathbin{\pm}\textnormal{2.28}$ & $\textnormal{62.31}\mathbin{\pm}\textnormal{2.12}$ & $\textnormal{56.73}\mathbin{\pm}\textnormal{0.95}$ & $\textnormal{64.20}\mathbin{\pm}\textnormal{0.84}$ & $\textbf{72.90}\mathbin{\pm}\textbf{3.91}$\\
 & F1 & $\textnormal{26.06}\mathbin{\pm}\textnormal{8.56}$ & $\textnormal{48.49}\mathbin{\pm}\textnormal{1.33}$ & $\textnormal{49.25}\mathbin{\pm}\textnormal{3.71}$ & $\underline{\textnormal{60.26}\mathbin{\pm}\textnormal{5.75}}$ & $\textnormal{53.48}\mathbin{\pm}\textnormal{1.92}$ & $\textnormal{55.48}\mathbin{\pm}\textnormal{3.84}$ & $\textnormal{50.52}\mathbin{\pm}\textnormal{0.85}$ & $\textnormal{39.91}\mathbin{\pm}\textnormal{0.57}$ & $\textbf{63.35}\mathbin{\pm}\textbf{9.54}$\\
 & NMI & $\textnormal{5.43}\mathbin{\pm}\textnormal{6.71}$ & $\textnormal{33.58}\mathbin{\pm}\textnormal{0.83}$ & $\textnormal{27.51}\mathbin{\pm}\textnormal{1.70}$ & $\underline{\textnormal{33.90}\mathbin{\pm}\textnormal{3.21}}$ & $\textnormal{28.92}\mathbin{\pm}\textnormal{0.58}$ & $\textnormal{29.84}\mathbin{\pm}\textnormal{2.32}$ & $\textnormal{30.17}\mathbin{\pm}\textnormal{0.83}$ & $\textnormal{28.31}\mathbin{\pm}\textnormal{0.82}$ & $\textbf{42.56}\mathbin{\pm}\textbf{2.98}$\\
 & ARI & $\textnormal{6.39}\mathbin{\pm}\textnormal{8.99}$ & $\textnormal{34.81}\mathbin{\pm}\textnormal{1.79}$ & $\textnormal{29.37}\mathbin{\pm}\textnormal{4.98}$ & $\underline{\textnormal{38.47}\mathbin{\pm}\textnormal{3.86}}$ & $\textnormal{29.03}\mathbin{\pm}\textnormal{2.44}$ & $\textnormal{33.29}\mathbin{\pm}\textnormal{3.85}$ & $\textnormal{32.14}\mathbin{\pm}\textnormal{1.35}$ & $\textnormal{34.70}\mathbin{\pm}\textnormal{1.71}$ & $\textbf{45.72}\mathbin{\pm}\textbf{4.72}$\\
\midrule
\multirow{4}{*}{PubMed} & ACC & $\textnormal{46.90}\mathbin{\pm}\textnormal{1.69}$ & $\underline{\textnormal{66.00}\mathbin{\pm}\textnormal{1.66}}$ & $\textnormal{57.91}\mathbin{\pm}\textnormal{2.47}$ & $\textnormal{41.40}\mathbin{\pm}\textnormal{2.17}$ & $\textnormal{64.15}\mathbin{\pm}\textnormal{1.20}$ & $\textnormal{65.20}\mathbin{\pm}\textnormal{0.87}$ & $\textnormal{61.41}\mathbin{\pm}\textnormal{0.42}$ & $\textnormal{56.46}\mathbin{\pm}\textnormal{0.18}$ & $\textbf{70.46}\mathbin{\pm}\textbf{0.10}$\\
 & F1 & $\textnormal{34.89}\mathbin{\pm}\textnormal{0.84}$ & $\underline{\textnormal{65.13}\mathbin{\pm}\textnormal{1.75}}$ & $\textnormal{48.29}\mathbin{\pm}\textnormal{7.57}$ & $\textnormal{33.66}\mathbin{\pm}\textnormal{5.73}$ & $\textnormal{63.68}\mathbin{\pm}\textnormal{1.27}$ & $\textnormal{65.01}\mathbin{\pm}\textnormal{0.62}$ & $\textnormal{61.30}\mathbin{\pm}\textnormal{0.32}$ & $\textnormal{49.65}\mathbin{\pm}\textnormal{0.32}$ & $\textbf{69.50}\mathbin{\pm}\textbf{0.10}$\\
 & NMI & $\textnormal{2.86}\mathbin{\pm}\textnormal{0.69}$ & $\underline{\textnormal{28.40}\mathbin{\pm}\textnormal{1.22}}$ & $\textnormal{11.77}\mathbin{\pm}\textnormal{2.36}$ & $\textnormal{2.32}\mathbin{\pm}\textnormal{3.79}$ & $\textnormal{24.47}\mathbin{\pm}\textnormal{1.49}$ & $\textnormal{24.85}\mathbin{\pm}\textnormal{2.06}$ & $\textnormal{17.85}\mathbin{\pm}\textnormal{0.50}$ & $\textnormal{14.51}\mathbin{\pm}\textnormal{0.06}$ & $\textbf{31.91}\mathbin{\pm}\textbf{0.57}$\\
 & ARI & $\textnormal{1.86}\mathbin{\pm}\textnormal{0.84}$ & $\underline{\textnormal{27.05}\mathbin{\pm}\textnormal{1.87}}$ & $\textnormal{13.83}\mathbin{\pm}\textnormal{3.68}$ & $\textnormal{1.84}\mathbin{\pm}\textnormal{3.57}$ & $\textnormal{23.65}\mathbin{\pm}\textnormal{1.90}$ & $\textnormal{24.30}\mathbin{\pm}\textnormal{1.73}$ & $\textnormal{17.89}\mathbin{\pm}\textnormal{0.53}$ & $\textnormal{12.77}\mathbin{\pm}\textnormal{0.20}$ & $\textbf{32.71}\mathbin{\pm}\textbf{0.44}$\\
\midrule
\multirow{4}{*}{ACM} & ACC & $\textnormal{48.20}\mathbin{\pm}\textnormal{2.29}$ & $\textnormal{52.22}\mathbin{\pm}\textnormal{2.15}$ & $\textnormal{57.85}\mathbin{\pm}\textnormal{1.55}$ & $\underline{\textnormal{77.57}\mathbin{\pm}\textnormal{1.52}}$ & $\textnormal{58.21}\mathbin{\pm}\textnormal{1.32}$ & $\textnormal{63.21}\mathbin{\pm}\textnormal{8.51}$ & $\textnormal{59.03}\mathbin{\pm}\textnormal{6.33}$ & $\textnormal{53.30}\mathbin{\pm}\textnormal{0.76}$ & $\textbf{82.86}\mathbin{\pm}\textbf{0.26}$\\
 & F1 & $\textnormal{42.83}\mathbin{\pm}\textnormal{2.07}$ & $\textnormal{47.08}\mathbin{\pm}\textnormal{2.19}$ & $\textnormal{57.91}\mathbin{\pm}\textnormal{2.52}$ & $\underline{\textnormal{77.71}\mathbin{\pm}\textnormal{1.45}}$ & $\textnormal{55.72}\mathbin{\pm}\textnormal{1.45}$ & $\textnormal{62.19}\mathbin{\pm}\textnormal{9.10}$ & $\textnormal{58.08}\mathbin{\pm}\textnormal{6.47}$ & $\textnormal{54.68}\mathbin{\pm}\textnormal{0.74}$ & $\textbf{82.97}\mathbin{\pm}\textbf{0.37}$\\
 & NMI & $\textnormal{9.81}\mathbin{\pm}\textnormal{4.58}$ & $\textnormal{18.36}\mathbin{\pm}\textnormal{4.60}$ & $\textnormal{19.52}\mathbin{\pm}\textnormal{2.34}$ & $\underline{\textnormal{42.94}\mathbin{\pm}\textnormal{2.77}}$ & $\textnormal{35.35}\mathbin{\pm}\textnormal{1.03}$ & $\textnormal{36.01}\mathbin{\pm}\textnormal{5.28}$ & $\textnormal{21.83}\mathbin{\pm}\textnormal{3.66}$ & $\textnormal{28.07}\mathbin{\pm}\textnormal{1.08}$ & $\textbf{50.96}\mathbin{\pm}\textbf{0.70}$\\
 & ARI & $\textnormal{8.39}\mathbin{\pm}\textnormal{6.22}$ & $\textnormal{13.98}\mathbin{\pm}\textnormal{4.35}$ & $\textnormal{17.18}\mathbin{\pm}\textnormal{4.04}$ & $\underline{\textnormal{43.11}\mathbin{\pm}\textnormal{2.84}}$ & $\textnormal{34.85}\mathbin{\pm}\textnormal{0.85}$ & $\textnormal{35.17}\mathbin{\pm}\textnormal{6.60}$ & $\textnormal{21.56}\mathbin{\pm}\textnormal{3.87}$ & $\textnormal{20.33}\mathbin{\pm}\textnormal{1.35}$ & $\textbf{54.75}\mathbin{\pm}\textbf{0.33}$\\
\midrule
\multirow{4}{*}{CS} & ACC & $\textnormal{41.22}\mathbin{\pm}\textnormal{5.33}$ & $\textnormal{52.65}\mathbin{\pm}\textnormal{2.86}$ & $\textnormal{67.47}\mathbin{\pm}\textnormal{1.79}$ & $\textnormal{66.69}\mathbin{\pm}\textnormal{1.43}$ & $\textnormal{72.22}\mathbin{\pm}\textnormal{0.89}$ & $\underline{\textnormal{72.41}\mathbin{\pm}\textnormal{1.76}}$ & $\textnormal{62.24}\mathbin{\pm}\textnormal{0.76}$ & $\textnormal{69.27}\mathbin{\pm}\textnormal{4.86}$ & $\textbf{80.23}\mathbin{\pm}\textbf{2.06}$\\
 & F1 & $\textnormal{17.39}\mathbin{\pm}\textnormal{2.97}$ & $\textnormal{40.23}\mathbin{\pm}\textnormal{2.47}$ & $\textnormal{61.62}\mathbin{\pm}\textnormal{2.69}$ & $\textnormal{56.20}\mathbin{\pm}\textnormal{3.35}$ & $\textnormal{66.21}\mathbin{\pm}\textnormal{1.56}$ & $\textnormal{65.41}\mathbin{\pm}\textnormal{4.47}$ & $\textnormal{50.52}\mathbin{\pm}\textnormal{1.63}$ & $\underline{\textnormal{67.61}\mathbin{\pm}\textnormal{5.36}}$ & $\textbf{73.51}\mathbin{\pm}\textbf{2.43}$\\
 & NMI & $\textnormal{37.58}\mathbin{\pm}\textnormal{7.50}$ & $\textnormal{60.18}\mathbin{\pm}\textnormal{1.49}$ & $\textnormal{71.20}\mathbin{\pm}\textnormal{0.94}$ & $\textnormal{68.89}\mathbin{\pm}\textnormal{1.05}$ & $\textnormal{73.48}\mathbin{\pm}\textnormal{0.19}$ & $\textnormal{71.85}\mathbin{\pm}\textnormal{1.35}$ & $\textnormal{60.36}\mathbin{\pm}\textnormal{2.05}$ & $\underline{\textnormal{74.10}\mathbin{\pm}\textnormal{1.04}}$ & $\textbf{74.97}\mathbin{\pm}\textbf{0.50}$\\
 & ARI & $\textnormal{28.10}\mathbin{\pm}\textnormal{9.32}$ & $\textnormal{39.02}\mathbin{\pm}\textnormal{3.58}$ & $\textnormal{60.08}\mathbin{\pm}\textnormal{1.24}$ & $\textnormal{59.02}\mathbin{\pm}\textnormal{1.30}$ & $\textnormal{64.80}\mathbin{\pm}\textnormal{0.50}$ & $\underline{\textnormal{65.42}\mathbin{\pm}\textnormal{0.98}}$ & $\textnormal{52.19}\mathbin{\pm}\textnormal{1.37}$ & $\textnormal{61.78}\mathbin{\pm}\textnormal{4.61}$ & $\textbf{75.92}\mathbin{\pm}\textbf{0.72}$\\
\midrule
\multirow{4}{*}{USPS} & ACC & $\textnormal{45.62}\mathbin{\pm}\textnormal{1.97}$ & $\textnormal{44.88}\mathbin{\pm}\textnormal{1.70}$ & $\textnormal{54.01}\mathbin{\pm}\textnormal{1.62}$ & $\textnormal{41.80}\mathbin{\pm}\textnormal{3.37}$ & $\textnormal{51.14}\mathbin{\pm}\textnormal{0.73}$ & $\textnormal{64.88}\mathbin{\pm}\textnormal{1.94}$ & $\textnormal{63.96}\mathbin{\pm}\textnormal{3.41}$ & $\underline{\textnormal{72.96}\mathbin{\pm}\textnormal{0.90}}$ & $\textbf{90.61}\mathbin{\pm}\textbf{0.21}$\\
 & F1 & $\textnormal{44.85}\mathbin{\pm}\textnormal{2.89}$ & $\textnormal{46.19}\mathbin{\pm}\textnormal{1.65}$ & $\textnormal{49.68}\mathbin{\pm}\textnormal{2.28}$ & $\textnormal{41.87}\mathbin{\pm}\textnormal{3.57}$ & $\textnormal{53.42}\mathbin{\pm}\textnormal{0.86}$ & $\textnormal{63.24}\mathbin{\pm}\textnormal{2.57}$ & $\textnormal{62.22}\mathbin{\pm}\textnormal{3.88}$ & $\underline{\textnormal{71.10}\mathbin{\pm}\textnormal{0.74}}$ & $\textbf{89.70}\mathbin{\pm}\textbf{0.23}$\\
 & NMI & $\textnormal{44.24}\mathbin{\pm}\textnormal{1.06}$ & $\textnormal{44.32}\mathbin{\pm}\textnormal{1.50}$ & $\textnormal{59.18}\mathbin{\pm}\textnormal{1.09}$ & $\textnormal{36.77}\mathbin{\pm}\textnormal{2.31}$ & $\textnormal{44.84}\mathbin{\pm}\textnormal{0.53}$ & $\textnormal{59.69}\mathbin{\pm}\textnormal{2.53}$ & $\textnormal{58.92}\mathbin{\pm}\textnormal{1.88}$ & $\underline{\textnormal{73.23}\mathbin{\pm}\textnormal{0.60}}$ & $\textbf{81.91}\mathbin{\pm}\textbf{0.26}$\\
 & ARI & $\textnormal{15.00}\mathbin{\pm}\textnormal{0.83}$ & $\textnormal{22.25}\mathbin{\pm}\textnormal{0.83}$ & $\textnormal{42.39}\mathbin{\pm}\textnormal{1.86}$ & $\textnormal{19.92}\mathbin{\pm}\textnormal{2.19}$ & $\textnormal{26.13}\mathbin{\pm}\textnormal{0.36}$ & $\textnormal{50.01}\mathbin{\pm}\textnormal{2.47}$ & $\textnormal{49.93}\mathbin{\pm}\textnormal{2.65}$ & $\underline{\textnormal{64.39}\mathbin{\pm}\textnormal{0.92}}$ & $\textbf{82.52}\mathbin{\pm}\textbf{0.34}$\\
\midrule
\multirow{4}{*}{HHAR} & ACC & $\textnormal{39.23}\mathbin{\pm}\textnormal{2.91}$ & $\textnormal{47.73}\mathbin{\pm}\textnormal{0.22}$ & $\textnormal{64.28}\mathbin{\pm}\textnormal{4.40}$ & $\textnormal{41.98}\mathbin{\pm}\textnormal{0.83}$ & $\textnormal{54.68}\mathbin{\pm}\textnormal{0.92}$ & $\underline{\textnormal{70.36}\mathbin{\pm}\textnormal{3.28}}$ & $\textnormal{48.76}\mathbin{\pm}\textnormal{1.50}$ & $\textnormal{38.70}\mathbin{\pm}\textnormal{0.32}$ & $\textbf{76.94}\mathbin{\pm}\textbf{2.42}$\\
 & F1 & $\textnormal{34.03}\mathbin{\pm}\textnormal{8.07}$ & $\textnormal{46.92}\mathbin{\pm}\textnormal{0.24}$ & $\textnormal{61.44}\mathbin{\pm}\textnormal{4.58}$ & $\textnormal{41.16}\mathbin{\pm}\textnormal{0.79}$ & $\textnormal{54.90}\mathbin{\pm}\textnormal{0.82}$ & $\underline{\textnormal{67.73}\mathbin{\pm}\textnormal{3.39}}$ & $\textnormal{47.07}\mathbin{\pm}\textnormal{2.33}$ & $\textnormal{41.13}\mathbin{\pm}\textnormal{0.38}$ & $\textbf{75.69}\mathbin{\pm}\textbf{3.02}$\\
 & NMI & $\textnormal{29.32}\mathbin{\pm}\textnormal{5.67}$ & $\textnormal{42.37}\mathbin{\pm}\textnormal{0.63}$ & $\textnormal{60.26}\mathbin{\pm}\textnormal{4.40}$ & $\textnormal{32.71}\mathbin{\pm}\textnormal{0.85}$ & $\textnormal{46.54}\mathbin{\pm}\textnormal{0.84}$ & $\underline{\textnormal{64.27}\mathbin{\pm}\textnormal{2.84}}$ & $\textnormal{46.05}\mathbin{\pm}\textnormal{0.76}$ & $\textnormal{30.28}\mathbin{\pm}\textnormal{0.28}$ & $\textbf{74.10}\mathbin{\pm}\textbf{2.10}$\\
 & ARI & $\textnormal{12.05}\mathbin{\pm}\textnormal{2.54}$ & $\textnormal{26.75}\mathbin{\pm}\textnormal{0.53}$ & $\textnormal{47.39}\mathbin{\pm}\textnormal{5.33}$ & $\textnormal{17.58}\mathbin{\pm}\textnormal{0.82}$ & $\textnormal{31.72}\mathbin{\pm}\textnormal{1.17}$ & $\underline{\textnormal{56.18}\mathbin{\pm}\textnormal{3.05}}$ & $\textnormal{30.94}\mathbin{\pm}\textnormal{1.04}$ & $\textnormal{7.08}\mathbin{\pm}\textnormal{0.11}$ & $\textbf{63.70}\mathbin{\pm}\textbf{2.55}$\\
\midrule
\multirow{4}{*}{BAT} & ACC & $\textnormal{37.71}\mathbin{\pm}\textnormal{1.24}$ & $\textnormal{58.17}\mathbin{\pm}\textnormal{4.46}$ & $\textnormal{63.21}\mathbin{\pm}\textnormal{2.79}$ & $\underline{\textnormal{74.81}\mathbin{\pm}\textnormal{3.48}}$ & $\textnormal{43.05}\mathbin{\pm}\textnormal{2.30}$ & $\textnormal{67.48}\mathbin{\pm}\textnormal{2.30}$ & $\textnormal{51.60}\mathbin{\pm}\textnormal{1.14}$ & $\textnormal{49.47}\mathbin{\pm}\textnormal{2.01}$ & $\textbf{79.39}\mathbin{\pm}\textbf{1.28}$\\
 & F1 & $\textnormal{28.85}\mathbin{\pm}\textnormal{1.84}$ & $\textnormal{55.93}\mathbin{\pm}\textnormal{5.28}$ & $\textnormal{62.56}\mathbin{\pm}\textnormal{2.92}$ & $\underline{\textnormal{74.56}\mathbin{\pm}\textnormal{4.28}}$ & $\textnormal{39.33}\mathbin{\pm}\textnormal{3.82}$ & $\textnormal{64.34}\mathbin{\pm}\textnormal{3.48}$ & $\textnormal{48.40}\mathbin{\pm}\textnormal{1.93}$ & $\textnormal{44.81}\mathbin{\pm}\textnormal{1.38}$ & $\textbf{79.42}\mathbin{\pm}\textbf{1.16}$\\
 & NMI & $\textnormal{15.34}\mathbin{\pm}\textnormal{2.99}$ & $\textnormal{38.55}\mathbin{\pm}\textnormal{4.08}$ & $\textnormal{42.31}\mathbin{\pm}\textnormal{3.23}$ & $\underline{\textnormal{51.07}\mathbin{\pm}\textnormal{2.30}}$ & $\textnormal{21.22}\mathbin{\pm}\textnormal{4.14}$ & $\textnormal{46.69}\mathbin{\pm}\textnormal{1.05}$ & $\textnormal{28.94}\mathbin{\pm}\textnormal{8.82}$ & $\textnormal{28.21}\mathbin{\pm}\textnormal{6.03}$ & $\textbf{55.17}\mathbin{\pm}\textbf{1.73}$\\
 & ARI & $\textnormal{5.09}\mathbin{\pm}\textnormal{1.48}$ & $\textnormal{27.96}\mathbin{\pm}\textnormal{5.43}$ & $\textnormal{33.65}\mathbin{\pm}\textnormal{4.91}$ & $\underline{\textnormal{47.33}\mathbin{\pm}\textnormal{2.64}}$ & $\textnormal{13.44}\mathbin{\pm}\textnormal{5.12}$ & $\textnormal{42.46}\mathbin{\pm}\textnormal{1.15}$ & $\textnormal{22.90}\mathbin{\pm}\textnormal{6.83}$ & $\textnormal{20.54}\mathbin{\pm}\textnormal{4.83}$ & $\textbf{53.53}\mathbin{\pm}\textbf{2.68}$\\
\midrule
\multirow{4}{*}{Physics} & ACC & $\textnormal{59.28}\mathbin{\pm}\textnormal{4.24}$ & \multicolumn{1}{c}{\multirow{4}{*}{\textsc{OOM}}} & $\textnormal{70.62}\mathbin{\pm}\textnormal{2.84}$ & $\underline{\textnormal{89.53}\mathbin{\pm}\textnormal{2.48}}$ & $\textnormal{55.26}\mathbin{\pm}\textnormal{0.39}$ & $\textnormal{76.86}\mathbin{\pm}\textnormal{4.31}$ & $\textnormal{83.76}\mathbin{\pm}\textnormal{3.08}$ & $\textnormal{84.71}\mathbin{\pm}\textnormal{1.33}$ & $\textbf{92.27}\mathbin{\pm}\textbf{0.19}$\\
 & F1 & $\textnormal{29.85}\mathbin{\pm}\textnormal{4.00}$ &  & $\textnormal{59.73}\mathbin{\pm}\textnormal{8.16}$ & $\underline{\textnormal{85.86}\mathbin{\pm}\textnormal{2.69}}$ & $\textnormal{54.01}\mathbin{\pm}\textnormal{0.33}$ & $\textnormal{74.34}\mathbin{\pm}\textnormal{3.16}$ & $\textnormal{73.74}\mathbin{\pm}\textnormal{7.55}$ & $\textnormal{81.31}\mathbin{\pm}\textnormal{0.94}$ & $\textbf{89.25}\mathbin{\pm}\textbf{0.29}$\\
 & NMI & $\textnormal{30.33}\mathbin{\pm}\textnormal{12.81}$ &  & $\textnormal{51.67}\mathbin{\pm}\textnormal{2.28}$ & $\underline{\textnormal{71.92}\mathbin{\pm}\textnormal{4.26}}$ & $\textnormal{56.54}\mathbin{\pm}\textnormal{1.26}$ & $\textnormal{58.97}\mathbin{\pm}\textnormal{2.86}$ & $\textnormal{61.26}\mathbin{\pm}\textnormal{3.07}$ & $\textnormal{66.73}\mathbin{\pm}\textnormal{1.20}$ & $\textbf{75.86}\mathbin{\pm}\textbf{0.25}$\\
 & ARI & $\textnormal{33.16}\mathbin{\pm}\textnormal{14.59}$ &  & $\textnormal{52.56}\mathbin{\pm}\textnormal{7.82}$ & $\underline{\textnormal{80.29}\mathbin{\pm}\textnormal{5.31}}$ & $\textnormal{44.39}\mathbin{\pm}\textnormal{1.58}$ & $\textnormal{55.47}\mathbin{\pm}\textnormal{8.54}$ & $\textnormal{73.37}\mathbin{\pm}\textnormal{1.57}$ & $\textnormal{70.53}\mathbin{\pm}\textnormal{2.98}$ & $\textbf{85.23}\mathbin{\pm}\textbf{0.32}$\\
\bottomrule
\end{tabular}%
}
\par
\normalsize
\caption{Clustering results under high-norm missingness.}
\label{tab:specific-high_norm}
\end{table}

\section{Comparison of Attribute Recovery Strategies}
\label{app:controlled-frontends}
Some existing attribute-missing graph clustering methods focus primarily on
recovering missing attributes or constructing structural views, while their
outputs still need to be processed by a downstream clustering procedure.
Therefore, comparing front-ends alone does not fully explain differences in
final clustering performance, nor does it reveal whether the recovered or
constructed information is effectively used. We consequently use several
representative recovery and view-construction methods as front-ends and
combine them with either direct KMeans or the same VISTA learner to examine
their behavior under different downstream clustering procedures. All
configurations use the same missing masks and preprocessing to ensure a
consistent comparison.

Specifically, we consider FP, CMV-ND, and DTRGC. FP uses graph-based feature
propagation to transfer attributes from observed nodes to missing nodes while
keeping the observed attributes unchanged during propagation, producing
recovered features without an additional learnable imputer. CMV-ND focuses on
organizing recovered information: based on the recovered features, it further
separates neighborhood information at different hop distances and constructs
complementary multi-hop structural views, allowing node-level semantics and
topological information at different scales to be used separately. In
contrast, DTRGC adopts a clustering-driven recovery strategy that uses
temporary cluster assignments to adjust information transfer during
propagation, together with hierarchical neighborhood interpolation and
multi-hop representation enhancement, thereby coupling attribute recovery
more closely with the clustering process.

Based on these front-ends, we construct two groups of variants. The first group directly applies KMeans to the resulting representations, including FP-KMeans, FP-CMV-KMeans, and DTRGC-KMeans. The second group uses the shared VISTA learner, including FP-VISTA, FP-CMV-VISTA, DTRGC-VISTA, and BAR-CMV-VISTA. Specifically, these variants replace the recovery operator or view organization while keeping other components unchanged: FP uses propagation-based recovery, CMV-ND provides multi-hop view construction, DTRGC uses clustering-driven recovery, and BAR replaces FP in BAR-CMV-VISTA. These combinations allow us to isolate the effects of recovery, view organization, and downstream representation learning.

\begin{table}[!t]
\centering
\scriptsize
\setlength{\tabcolsep}{1.5pt}
\renewcommand{\arraystretch}{1.04}
\resizebox{\textwidth}{!}{%
\begin{tabular}{@{}llrrrrrrr@{\hspace{5pt}}r@{}}
\toprule
 & & \multicolumn{3}{c}{Fixed representations + KMeans} & \multicolumn{4}{c}{Shared VISTA learner} & Reference\\
\cmidrule(lr){3-5}\cmidrule(lr){6-9}\cmidrule(l){10-10}
Dataset & Metric & \multicolumn{1}{c}{FP-KMeans} & \multicolumn{1}{c}{\shortstack[c]{FP-CMV-\\KMeans}} & \multicolumn{1}{c}{\shortstack[c]{DTRGC-\\KMeans}} & \multicolumn{1}{c}{\shortstack[c]{FP-\\VISTA}} & \multicolumn{1}{c}{\shortstack[c]{FP-CMV-\\VISTA}} & \multicolumn{1}{c}{\shortstack[c]{DTRGC-\\VISTA}} & \multicolumn{1}{c}{\shortstack[c]{BAR-CMV-\\VISTA}} & \multicolumn{1}{c}{\shortstack[c]{VISTA\\(Ours)}}\\
\midrule
\multirow{2}{*}{Cora} & ACC & $32.50\mathord{\pm}4.73$ & $46.03\mathord{\pm}3.30$ & $27.45\mathord{\pm}2.39$ & $56.89\mathord{\pm}9.38$ & $55.48\mathord{\pm}2.88$ & $31.34\mathord{\pm}1.00$ & $\underline{59.01\mathord{\pm}5.43}$ & $\mathbf{72.70\mathord{\pm}1.65}$\\*
 & F1 & $14.58\mathord{\pm}5.37$ & $29.80\mathord{\pm}2.27$ & $10.21\mathord{\pm}2.54$ & $52.68\mathord{\pm}8.19$ & $51.51\mathord{\pm}4.70$ & $15.45\mathord{\pm}5.21$ & $\underline{55.35\mathord{\pm}4.23}$ & $\mathbf{70.23\mathord{\pm}1.70}$\\
\midrule
\multirow{2}{*}{CiteSeer} & ACC & $39.80\mathord{\pm}4.91$ & $38.44\mathord{\pm}3.36$ & $22.06\mathord{\pm}1.69$ & $\underline{54.66\mathord{\pm}6.90}$ & $49.04\mathord{\pm}0.64$ & $43.82\mathord{\pm}3.83$ & $49.26\mathord{\pm}0.56$ & $\mathbf{65.37\mathord{\pm}0.75}$\\*
 & F1 & $30.86\mathord{\pm}7.74$ & $26.58\mathord{\pm}6.11$ & $7.69\mathord{\pm}2.33$ & $\underline{47.39\mathord{\pm}9.40}$ & $46.00\mathord{\pm}2.49$ & $38.32\mathord{\pm}3.98$ & $45.21\mathord{\pm}2.97$ & $\mathbf{60.22\mathord{\pm}0.96}$\\
\midrule
\multirow{2}{*}{DBLP} & ACC & $41.76\mathord{\pm}3.55$ & $\underline{63.70\mathord{\pm}5.52}$ & $44.77\mathord{\pm}0.02$ & $60.91\mathord{\pm}7.58$ & $63.37\mathord{\pm}7.96$ & $45.33\mathord{\pm}0.19$ & $61.71\mathord{\pm}9.51$ & $\mathbf{78.26\mathord{\pm}0.24}$\\*
 & F1 & $23.56\mathord{\pm}2.89$ & $49.46\mathord{\pm}2.52$ & $15.64\mathord{\pm}0.06$ & $\underline{55.18\mathord{\pm}8.64}$ & $48.36\mathord{\pm}14.74$ & $17.55\mathord{\pm}0.65$ & $51.60\mathord{\pm}13.45$ & $\mathbf{73.95\mathord{\pm}0.32}$\\
\midrule
\multirow{2}{*}{PubMed} & ACC & $49.83\mathord{\pm}7.11$ & $60.37\mathord{\pm}12.26$ & $39.95\mathord{\pm}0.02$ & $\underline{70.69\mathord{\pm}0.26}$ & $64.74\mathord{\pm}10.59$ & $48.10\mathord{\pm}7.27$ & $68.12\mathord{\pm}1.22$ & $\mathbf{70.70\mathord{\pm}0.25}$\\*
 & F1 & $47.65\mathord{\pm}10.03$ & $56.13\mathord{\pm}17.41$ & $19.09\mathord{\pm}0.02$ & $\underline{69.83\mathord{\pm}0.23}$ & $62.35\mathord{\pm}14.75$ & $42.84\mathord{\pm}10.53$ & $67.70\mathord{\pm}0.96$ & $\mathbf{69.86\mathord{\pm}0.22}$\\
\midrule
\multirow{2}{*}{Photo} & ACC & $34.05\mathord{\pm}4.33$ & $47.36\mathord{\pm}3.52$ & $29.60\mathord{\pm}3.46$ & $37.28\mathord{\pm}1.11$ & $\underline{47.99\mathord{\pm}3.15}$ & $29.33\mathord{\pm}6.29$ & $41.47\mathord{\pm}6.66$ & $\mathbf{78.61\mathord{\pm}0.95}$\\*
 & F1 & $28.05\mathord{\pm}6.34$ & $40.96\mathord{\pm}7.55$ & $12.33\mathord{\pm}3.73$ & $31.10\mathord{\pm}1.48$ & $\underline{43.72\mathord{\pm}2.05}$ & $23.80\mathord{\pm}7.99$ & $36.16\mathord{\pm}3.51$ & $\mathbf{73.56\mathord{\pm}1.19}$\\
\midrule
\multirow{2}{*}{BlogCatalog} & ACC & $27.06\mathord{\pm}0.74$ & $25.14\mathord{\pm}1.79$ & $29.07\mathord{\pm}3.11$ & $\underline{46.56\mathord{\pm}2.83}$ & $37.81\mathord{\pm}3.52$ & $38.51\mathord{\pm}5.20$ & $27.49\mathord{\pm}1.68$ & $\mathbf{62.49\mathord{\pm}1.08}$\\*
 & F1 & $26.33\mathord{\pm}1.07$ & $20.52\mathord{\pm}3.40$ & $27.84\mathord{\pm}4.22$ & $\underline{43.25\mathord{\pm}3.46}$ & $34.24\mathord{\pm}4.05$ & $37.61\mathord{\pm}7.99$ & $26.56\mathord{\pm}1.30$ & $\mathbf{60.10\mathord{\pm}1.86}$\\
\midrule
\multirow{2}{*}{USPS} & ACC & $58.21\mathord{\pm}5.78$ & $63.02\mathord{\pm}7.56$ & $17.10\mathord{\pm}0.14$ & $76.31\mathord{\pm}4.75$ & $\underline{76.57\mathord{\pm}5.05}$ & $68.61\mathord{\pm}7.00$ & $76.46\mathord{\pm}5.68$ & $\mathbf{91.81\mathord{\pm}0.06}$\\*
 & F1 & $54.13\mathord{\pm}5.96$ & $58.72\mathord{\pm}8.30$ & $3.74\mathord{\pm}0.28$ & $70.00\mathord{\pm}5.76$ & $\underline{75.44\mathord{\pm}5.81}$ & $65.07\mathord{\pm}8.45$ & $75.37\mathord{\pm}6.50$ & $\mathbf{91.13\mathord{\pm}0.09}$\\
\midrule
\multirow{2}{*}{HHAR} & ACC & $53.71\mathord{\pm}5.16$ & $51.62\mathord{\pm}8.04$ & $19.01\mathord{\pm}0.16$ & $52.15\mathord{\pm}7.52$ & $56.00\mathord{\pm}8.75$ & $\underline{59.52\mathord{\pm}7.95}$ & $51.78\mathord{\pm}4.73$ & $\mathbf{79.70\mathord{\pm}1.61}$\\*
 & F1 & $50.19\mathord{\pm}8.19$ & $45.02\mathord{\pm}9.46$ & $5.82\mathord{\pm}0.35$ & $46.86\mathord{\pm}8.01$ & $51.54\mathord{\pm}11.54$ & $\underline{55.77\mathord{\pm}10.30}$ & $48.10\mathord{\pm}7.35$ & $\mathbf{78.91\mathord{\pm}3.11}$\\
\midrule
\multirow{2}{*}{EAT} & ACC & $39.90\mathord{\pm}2.59$ & $36.79\mathord{\pm}4.79$ & $47.72\mathord{\pm}3.07$ & $\underline{54.44\mathord{\pm}2.76}$ & $34.29\mathord{\pm}1.85$ & $40.90\mathord{\pm}3.78$ & $34.59\mathord{\pm}1.41$ & $\mathbf{58.25\mathord{\pm}0.23}$\\*
 & F1 & $31.22\mathord{\pm}1.98$ & $29.52\mathord{\pm}5.24$ & $41.92\mathord{\pm}3.92$ & $\underline{53.99\mathord{\pm}3.67}$ & $31.22\mathord{\pm}1.75$ & $32.84\mathord{\pm}4.38$ & $30.92\mathord{\pm}2.19$ & $\mathbf{58.42\mathord{\pm}0.21}$\\
\midrule
\multirow{2}{*}{BAT} & ACC & $40.00\mathord{\pm}3.64$ & $41.37\mathord{\pm}6.28$ & $60.31\mathord{\pm}10.89$ & $\underline{77.56\mathord{\pm}2.89}$ & $36.49\mathord{\pm}1.82$ & $49.77\mathord{\pm}8.52$ & $36.49\mathord{\pm}2.44$ & $\mathbf{80.61\mathord{\pm}1.02}$\\*
 & F1 & $36.42\mathord{\pm}3.95$ & $36.79\mathord{\pm}7.79$ & $56.47\mathord{\pm}13.18$ & $\underline{77.47\mathord{\pm}2.96}$ & $33.86\mathord{\pm}1.46$ & $45.10\mathord{\pm}8.35$ & $35.01\mathord{\pm}3.08$ & $\mathbf{80.65\mathord{\pm}0.97}$\\
\midrule
\multirow{2}{*}{CoraFull} & ACC & $24.63\mathord{\pm}2.22$ & $35.09\mathord{\pm}2.21$ & $5.40\mathord{\pm}0.46$ & $38.03\mathord{\pm}1.43$ & $\underline{38.33\mathord{\pm}0.44}$ & $8.04\mathord{\pm}1.23$ & $37.88\mathord{\pm}0.88$ & $\mathbf{42.42\mathord{\pm}0.43}$\\*
 & F1 & $15.97\mathord{\pm}1.21$ & $21.99\mathord{\pm}2.50$ & $3.73\mathord{\pm}0.49$ & $32.00\mathord{\pm}0.56$ & $\underline{32.03\mathord{\pm}0.33}$ & $5.09\mathord{\pm}1.23$ & $31.72\mathord{\pm}1.32$ & $\mathbf{33.62\mathord{\pm}0.68}$\\
\midrule
\multirow{2}{*}{Computers} & ACC & $22.73\mathord{\pm}1.32$ & $25.98\mathord{\pm}1.96$ & $37.06\mathord{\pm}1.55$ & $\underline{54.21\mathord{\pm}1.71}$ & $39.24\mathord{\pm}3.18$ & $36.07\mathord{\pm}4.63$ & $36.59\mathord{\pm}2.95$ & $\mathbf{64.02\mathord{\pm}3.93}$\\*
 & F1 & $15.24\mathord{\pm}2.04$ & $17.83\mathord{\pm}1.68$ & $9.79\mathord{\pm}3.12$ & $\underline{38.33\mathord{\pm}3.94}$ & $26.97\mathord{\pm}1.67$ & $24.42\mathord{\pm}6.09$ & $24.56\mathord{\pm}3.37$ & $\mathbf{53.62\mathord{\pm}2.75}$\\
\midrule
\multirow{2}{*}{CS} & ACC & $57.13\mathord{\pm}1.72$ & $62.48\mathord{\pm}5.20$ & $19.62\mathord{\pm}2.18$ & $64.95\mathord{\pm}5.92$ & $\underline{65.01\mathord{\pm}3.06}$ & $22.91\mathord{\pm}3.53$ & $62.74\mathord{\pm}2.08$ & $\mathbf{81.54\mathord{\pm}3.27}$\\*
 & F1 & $49.57\mathord{\pm}3.89$ & $52.35\mathord{\pm}8.41$ & $9.39\mathord{\pm}0.83$ & $57.66\mathord{\pm}6.12$ & $\underline{59.00\mathord{\pm}2.64}$ & $8.27\mathord{\pm}1.23$ & $55.87\mathord{\pm}3.75$ & $\mathbf{74.36\mathord{\pm}4.26}$\\
\midrule
\multirow{2}{*}{Physics} & ACC & $57.60\mathord{\pm}4.37$ & $61.38\mathord{\pm}10.01$ & $49.69\mathord{\pm}1.79$ & $\underline{83.56\mathord{\pm}11.48}$ & $66.52\mathord{\pm}9.96$ & $50.60\mathord{\pm}1.16$ & $67.84\mathord{\pm}11.91$ & $\mathbf{92.31\mathord{\pm}0.26}$\\*
 & F1 & $50.98\mathord{\pm}2.31$ & $58.76\mathord{\pm}11.00$ & $18.25\mathord{\pm}4.30$ & $\underline{79.40\mathord{\pm}12.80}$ & $64.28\mathord{\pm}9.05$ & $16.17\mathord{\pm}1.64$ & $63.44\mathord{\pm}12.83$ & $\mathbf{89.37\mathord{\pm}0.39}$\\
\midrule
\multirow{2}{*}{Wiki} & ACC & $35.95\mathord{\pm}3.58$ & $31.19\mathord{\pm}3.11$ & $19.48\mathord{\pm}2.74$ & $\underline{43.97\mathord{\pm}3.92}$ & $40.05\mathord{\pm}4.94$ & $24.86\mathord{\pm}6.53$ & $36.41\mathord{\pm}4.99$ & $\mathbf{52.68\mathord{\pm}1.22}$\\*
 & F1 & $27.37\mathord{\pm}4.02$ & $26.42\mathord{\pm}3.18$ & $8.85\mathord{\pm}2.10$ & $\underline{36.90\mathord{\pm}2.64}$ & $33.86\mathord{\pm}4.10$ & $21.47\mathord{\pm}6.38$ & $31.14\mathord{\pm}3.37$ & $\mathbf{42.97\mathord{\pm}1.12}$\\
\midrule
\multirow{2}{*}{UAT} & ACC & $36.86\mathord{\pm}6.30$ & $35.58\mathord{\pm}1.77$ & $41.19\mathord{\pm}5.79$ & $\underline{54.45\mathord{\pm}1.46}$ & $38.94\mathord{\pm}2.33$ & $48.40\mathord{\pm}7.06$ & $38.79\mathord{\pm}2.61$ & $\mathbf{54.69\mathord{\pm}1.99}$\\*
 & F1 & $28.92\mathord{\pm}9.26$ & $25.20\mathord{\pm}2.08$ & $34.11\mathord{\pm}8.31$ & $\underline{51.31\mathord{\pm}4.88}$ & $36.38\mathord{\pm}1.91$ & $42.79\mathord{\pm}8.51$ & $34.71\mathord{\pm}2.92$ & $\mathbf{52.56\mathord{\pm}5.60}$\\
\midrule
\multirow{2}{*}{ACM} & ACC & $59.11\mathord{\pm}5.81$ & $45.51\mathord{\pm}14.98$ & $35.15\mathord{\pm}0.22$ & $\underline{73.65\mathord{\pm}9.50}$ & $52.65\mathord{\pm}1.16$ & $49.90\mathord{\pm}4.36$ & $55.99\mathord{\pm}9.23$ & $\mathbf{82.84\mathord{\pm}0.78}$\\*
 & F1 & $51.83\mathord{\pm}10.24$ & $33.17\mathord{\pm}22.82$ & $17.65\mathord{\pm}0.31$ & $\underline{72.56\mathord{\pm}11.72}$ & $53.18\mathord{\pm}0.80$ & $49.45\mathord{\pm}5.13$ & $56.51\mathord{\pm}8.72$ & $\mathbf{82.69\mathord{\pm}0.78}$\\
\bottomrule
\end{tabular}%
}
\par\normalsize
\caption{Front-end comparison on ACC and Macro-F1.}
\label{tab:controlled-frontends-acc-f1}
\end{table}

Tables~\ref{tab:controlled-frontends-acc-f1}
and~\ref{tab:controlled-frontends-nmi-ari} report the complete dataset-level
results for the variants above, with Table~\ref{tab:controlled-frontends-acc-f1}
reporting ACC and Macro-F1 and Table~\ref{tab:controlled-frontends-nmi-ari}
reporting NMI and ARI. The dataset-level results show that the effects of
different front-end designs depend on both the graph and the way the
components are combined. For example, multi-hop views provide useful
complementary information on DBLP and Photo, but do not produce the same
benefit on ACM and Computers. Similarly, DTRGC performs relatively strongly
in some fixed-representation configurations, but this advantage is not
consistently retained when the representations are passed to the shared
learner. Meanwhile, when the CMV-ND view organization and VISTA learner are
fixed, replacing the recovery operator does not produce a consistent change
in performance. These observations show that the recovery operator, view
organization, and downstream representation learning are not independent;
their effects also depend on the graph and the compatibility among components.
In other words, strengthening recovery alone or adding structural views does
not guarantee better clustering. More importantly, recovered information must
be organized appropriately for the graph and effectively used by the
downstream learner.

\begin{table}[!t]
\centering
\scriptsize
\setlength{\tabcolsep}{1.5pt}
\renewcommand{\arraystretch}{1.04}
\resizebox{\textwidth}{!}{%
\begin{tabular}{@{}llrrrrrrr@{\hspace{5pt}}r@{}}
\toprule
 & & \multicolumn{3}{c}{Fixed representations + KMeans} & \multicolumn{4}{c}{Shared VISTA learner} & Reference\\
\cmidrule(lr){3-5}\cmidrule(lr){6-9}\cmidrule(l){10-10}
Dataset & Metric & \multicolumn{1}{c}{FP-KMeans} & \multicolumn{1}{c}{\shortstack[c]{FP-CMV-\\KMeans}} & \multicolumn{1}{c}{\shortstack[c]{DTRGC-\\KMeans}} & \multicolumn{1}{c}{\shortstack[c]{FP-\\VISTA}} & \multicolumn{1}{c}{\shortstack[c]{FP-CMV-\\VISTA}} & \multicolumn{1}{c}{\shortstack[c]{DTRGC-\\VISTA}} & \multicolumn{1}{c}{\shortstack[c]{BAR-CMV-\\VISTA}} & \multicolumn{1}{c}{\shortstack[c]{VISTA\\(Ours)}}\\
\midrule
\multirow{2}{*}{Cora} & NMI & $11.35\mathord{\pm}7.84$ & $33.34\mathord{\pm}1.08$ & $2.79\mathord{\pm}1.06$ & $\underline{43.66\mathord{\pm}3.62}$ & $42.57\mathord{\pm}1.56$ & $13.08\mathord{\pm}7.29$ & $43.26\mathord{\pm}1.23$ & $\mathbf{54.97\mathord{\pm}1.96}$\\*
 & ARI & $2.83\mathord{\pm}4.58$ & $16.79\mathord{\pm}5.74$ & $0.47\mathord{\pm}1.07$ & $30.70\mathord{\pm}8.12$ & $32.48\mathord{\pm}2.83$ & $2.36\mathord{\pm}2.30$ & $\underline{33.62\mathord{\pm}4.59}$ & $\mathbf{50.98\mathord{\pm}4.13}$\\
\midrule
\multirow{2}{*}{CiteSeer} & NMI & $19.24\mathord{\pm}3.74$ & $18.13\mathord{\pm}2.71$ & $1.96\mathord{\pm}1.96$ & $\underline{31.97\mathord{\pm}4.40}$ & $26.46\mathord{\pm}1.79$ & $19.31\mathord{\pm}3.16$ & $26.25\mathord{\pm}1.88$ & $\mathbf{37.67\mathord{\pm}0.71}$\\*
 & ARI & $11.19\mathord{\pm}2.90$ & $13.68\mathord{\pm}2.69$ & $0.03\mathord{\pm}0.09$ & $\underline{31.04\mathord{\pm}5.88}$ & $20.10\mathord{\pm}0.80$ & $14.69\mathord{\pm}3.52$ & $19.85\mathord{\pm}1.17$ & $\mathbf{39.69\mathord{\pm}0.67}$\\
\midrule
\multirow{2}{*}{DBLP} & NMI & $5.01\mathord{\pm}1.82$ & $\underline{36.08\mathord{\pm}1.94}$ & $0.23\mathord{\pm}0.03$ & $34.35\mathord{\pm}3.00$ & $35.43\mathord{\pm}4.04$ & $1.95\mathord{\pm}0.59$ & $32.57\mathord{\pm}5.78$ & $\mathbf{47.03\mathord{\pm}0.50}$\\*
 & ARI & $0.05\mathord{\pm}1.74$ & $\underline{38.24\mathord{\pm}5.87}$ & $0.03\mathord{\pm}0.03$ & $35.15\mathord{\pm}7.74$ & $37.34\mathord{\pm}7.02$ & $0.46\mathord{\pm}0.33$ & $33.79\mathord{\pm}10.75$ & $\mathbf{52.06\mathord{\pm}0.44}$\\
\midrule
\multirow{2}{*}{PubMed} & NMI & $12.73\mathord{\pm}4.42$ & $25.23\mathord{\pm}8.92$ & $0.06\mathord{\pm}0.04$ & $\underline{32.22\mathord{\pm}0.44}$ & $26.99\mathord{\pm}8.34$ & $7.86\mathord{\pm}7.29$ & $28.79\mathord{\pm}1.95$ & $\mathbf{32.29\mathord{\pm}0.24}$\\*
 & ARI & $6.98\mathord{\pm}4.32$ & $23.40\mathord{\pm}11.87$ & $0.00\mathord{\pm}0.01$ & $\mathbf{33.14\mathord{\pm}0.48}$ & $26.24\mathord{\pm}11.57$ & $7.89\mathord{\pm}8.36$ & $29.33\mathord{\pm}1.99$ & $\underline{33.10\mathord{\pm}0.47}$\\
\midrule
\multirow{2}{*}{Photo} & NMI & $23.09\mathord{\pm}5.40$ & $37.82\mathord{\pm}4.04$ & $8.22\mathord{\pm}3.48$ & $31.31\mathord{\pm}1.98$ & $\underline{41.11\mathord{\pm}4.77}$ & $13.45\mathord{\pm}7.86$ & $29.58\mathord{\pm}4.96$ & $\mathbf{71.40\mathord{\pm}0.98}$\\*
 & ARI & $15.04\mathord{\pm}4.24$ & $23.96\mathord{\pm}5.20$ & $3.53\mathord{\pm}2.67$ & $18.60\mathord{\pm}1.82$ & $\underline{27.44\mathord{\pm}4.86}$ & $6.51\mathord{\pm}4.15$ & $18.86\mathord{\pm}6.48$ & $\mathbf{61.47\mathord{\pm}1.68}$\\
\midrule
\multirow{2}{*}{BlogCatalog} & NMI & $8.81\mathord{\pm}0.69$ & $6.29\mathord{\pm}3.23$ & $12.39\mathord{\pm}3.16$ & $\underline{30.23\mathord{\pm}1.63}$ & $13.47\mathord{\pm}2.66$ & $20.02\mathord{\pm}4.46$ & $7.78\mathord{\pm}0.72$ & $\mathbf{38.02\mathord{\pm}0.78}$\\*
 & ARI & $2.77\mathord{\pm}0.23$ & $2.13\mathord{\pm}0.76$ & $4.05\mathord{\pm}1.71$ & $\underline{21.75\mathord{\pm}1.87}$ & $10.14\mathord{\pm}1.76$ & $8.77\mathord{\pm}1.52$ & $3.19\mathord{\pm}0.58$ & $\mathbf{33.19\mathord{\pm}0.83}$\\
\midrule
\multirow{2}{*}{USPS} & NMI & $58.70\mathord{\pm}3.15$ & $68.19\mathord{\pm}3.53$ & $1.17\mathord{\pm}0.24$ & $\underline{78.25\mathord{\pm}1.77}$ & $72.50\mathord{\pm}0.94$ & $64.15\mathord{\pm}4.11$ & $72.08\mathord{\pm}2.03$ & $\mathbf{83.68\mathord{\pm}0.11}$\\*
 & ARI & $45.53\mathord{\pm}6.81$ & $54.13\mathord{\pm}7.82$ & $0.03\mathord{\pm}0.02$ & $\underline{71.79\mathord{\pm}5.45}$ & $64.77\mathord{\pm}2.94$ & $55.33\mathord{\pm}6.36$ & $64.50\mathord{\pm}4.20$ & $\mathbf{84.42\mathord{\pm}0.10}$\\
\midrule
\multirow{2}{*}{HHAR} & NMI & $57.31\mathord{\pm}2.07$ & $63.37\mathord{\pm}1.20$ & $0.74\mathord{\pm}0.29$ & $\underline{64.12\mathord{\pm}1.79}$ & $63.62\mathord{\pm}2.83$ & $62.32\mathord{\pm}2.85$ & $57.12\mathord{\pm}1.18$ & $\mathbf{74.91\mathord{\pm}1.68}$\\*
 & ARI & $40.87\mathord{\pm}1.33$ & $43.35\mathord{\pm}5.88$ & $0.05\mathord{\pm}0.05$ & $44.27\mathord{\pm}7.64$ & $44.55\mathord{\pm}6.43$ & $\underline{48.16\mathord{\pm}6.34}$ & $40.68\mathord{\pm}2.64$ & $\mathbf{66.32\mathord{\pm}1.37}$\\
\midrule
\multirow{2}{*}{EAT} & NMI & $15.40\mathord{\pm}4.84$ & $9.63\mathord{\pm}5.05$ & $27.45\mathord{\pm}3.81$ & $\underline{31.62\mathord{\pm}1.87}$ & $4.02\mathord{\pm}1.19$ & $17.95\mathord{\pm}5.48$ & $6.22\mathord{\pm}1.31$ & $\mathbf{34.38\mathord{\pm}0.18}$\\*
 & ARI & $10.09\mathord{\pm}4.12$ & $6.13\mathord{\pm}4.46$ & $21.14\mathord{\pm}2.43$ & $\underline{25.59\mathord{\pm}0.99}$ & $2.11\mathord{\pm}0.97$ & $14.07\mathord{\pm}7.35$ & $3.87\mathord{\pm}2.14$ & $\mathbf{27.83\mathord{\pm}0.29}$\\
\midrule
\multirow{2}{*}{BAT} & NMI & $16.69\mathord{\pm}3.97$ & $17.76\mathord{\pm}6.29$ & $40.61\mathord{\pm}11.24$ & $\underline{53.68\mathord{\pm}2.63}$ & $8.48\mathord{\pm}3.00$ & $28.89\mathord{\pm}7.92$ & $8.30\mathord{\pm}2.30$ & $\mathbf{56.77\mathord{\pm}1.52}$\\*
 & ARI & $7.22\mathord{\pm}4.66$ & $9.86\mathord{\pm}7.34$ & $33.53\mathord{\pm}10.46$ & $\underline{51.16\mathord{\pm}4.19}$ & $3.39\mathord{\pm}2.08$ & $21.81\mathord{\pm}9.83$ & $3.18\mathord{\pm}2.04$ & $\mathbf{55.76\mathord{\pm}2.13}$\\
\midrule
\multirow{2}{*}{CoraFull} & NMI & $36.05\mathord{\pm}1.25$ & $49.12\mathord{\pm}0.75$ & $6.99\mathord{\pm}2.56$ & $\underline{52.25\mathord{\pm}0.54}$ & $51.51\mathord{\pm}0.22$ & $11.29\mathord{\pm}3.40$ & $51.15\mathord{\pm}0.23$ & $\mathbf{54.48\mathord{\pm}0.28}$\\*
 & ARI & $4.29\mathord{\pm}0.51$ & $20.21\mathord{\pm}0.94$ & $0.73\mathord{\pm}0.54$ & $20.99\mathord{\pm}2.09$ & $\underline{24.12\mathord{\pm}0.31}$ & $0.27\mathord{\pm}0.26$ & $23.76\mathord{\pm}0.67$ & $\mathbf{29.47\mathord{\pm}0.77}$\\
\midrule
\multirow{2}{*}{Computers} & NMI & $9.06\mathord{\pm}3.73$ & $11.35\mathord{\pm}2.57$ & $3.79\mathord{\pm}1.92$ & $\underline{47.91\mathord{\pm}0.35}$ & $26.90\mathord{\pm}4.86$ & $22.89\mathord{\pm}6.95$ & $22.20\mathord{\pm}3.20$ & $\mathbf{54.07\mathord{\pm}1.80}$\\*
 & ARI & $4.91\mathord{\pm}1.45$ & $6.28\mathord{\pm}2.14$ & $4.02\mathord{\pm}4.55$ & $\underline{35.58\mathord{\pm}0.37}$ & $17.39\mathord{\pm}4.00$ & $12.25\mathord{\pm}7.32$ & $13.20\mathord{\pm}3.10$ & $\mathbf{45.07\mathord{\pm}6.16}$\\
\midrule
\multirow{2}{*}{CS} & NMI & $63.69\mathord{\pm}1.45$ & $68.99\mathord{\pm}2.58$ & $5.47\mathord{\pm}1.48$ & $\underline{70.83\mathord{\pm}1.73}$ & $69.56\mathord{\pm}0.95$ & $7.25\mathord{\pm}2.33$ & $67.70\mathord{\pm}1.33$ & $\mathbf{75.34\mathord{\pm}0.72}$\\*
 & ARI & $42.57\mathord{\pm}2.35$ & $52.71\mathord{\pm}5.94$ & $2.84\mathord{\pm}1.37$ & $\underline{56.90\mathord{\pm}5.64}$ & $54.60\mathord{\pm}2.78$ & $0.66\mathord{\pm}2.06$ & $51.65\mathord{\pm}1.93$ & $\mathbf{76.52\mathord{\pm}1.78}$\\
\midrule
\multirow{2}{*}{Physics} & NMI & $45.18\mathord{\pm}3.88$ & $57.29\mathord{\pm}4.16$ & $4.70\mathord{\pm}4.41$ & $\underline{71.28\mathord{\pm}5.50}$ & $56.26\mathord{\pm}2.65$ & $2.99\mathord{\pm}1.59$ & $54.82\mathord{\pm}4.94$ & $\mathbf{76.06\mathord{\pm}0.39}$\\*
 & ARI & $29.22\mathord{\pm}8.39$ & $46.91\mathord{\pm}8.42$ & $7.88\mathord{\pm}8.05$ & $\underline{74.11\mathord{\pm}14.78}$ & $49.25\mathord{\pm}8.76$ & $1.08\mathord{\pm}1.62$ & $50.61\mathord{\pm}11.77$ & $\mathbf{85.32\mathord{\pm}0.33}$\\
\midrule
\multirow{2}{*}{Wiki} & NMI & $35.19\mathord{\pm}2.22$ & $28.06\mathord{\pm}4.82$ & $8.44\mathord{\pm}2.77$ & $\underline{42.19\mathord{\pm}2.02}$ & $35.67\mathord{\pm}4.89$ & $18.14\mathord{\pm}6.92$ & $32.82\mathord{\pm}4.22$ & $\mathbf{47.22\mathord{\pm}1.06}$\\*
 & ARI & $7.39\mathord{\pm}1.95$ & $8.87\mathord{\pm}1.83$ & $1.54\mathord{\pm}0.93$ & $\underline{20.75\mathord{\pm}2.51}$ & $16.52\mathord{\pm}3.49$ & $5.99\mathord{\pm}3.11$ & $12.84\mathord{\pm}4.89$ & $\mathbf{31.11\mathord{\pm}0.65}$\\
\midrule
\multirow{2}{*}{UAT} & NMI & $14.88\mathord{\pm}8.04$ & $8.10\mathord{\pm}1.58$ & $18.46\mathord{\pm}6.09$ & $\underline{24.53\mathord{\pm}1.67}$ & $8.56\mathord{\pm}1.18$ & $17.32\mathord{\pm}5.37$ & $8.09\mathord{\pm}2.03$ & $\mathbf{25.92\mathord{\pm}2.40}$\\*
 & ARI & $5.50\mathord{\pm}3.76$ & $4.78\mathord{\pm}1.43$ & $7.23\mathord{\pm}3.29$ & $\underline{23.93\mathord{\pm}0.84}$ & $6.70\mathord{\pm}1.87$ & $16.71\mathord{\pm}6.84$ & $6.35\mathord{\pm}2.78$ & $\mathbf{24.03\mathord{\pm}1.69}$\\
\midrule
\multirow{2}{*}{ACM} & NMI & $33.39\mathord{\pm}4.26$ & $12.41\mathord{\pm}16.41$ & $0.52\mathord{\pm}0.16$ & $\underline{41.54\mathord{\pm}7.95}$ & $22.63\mathord{\pm}4.14$ & $12.51\mathord{\pm}6.83$ & $27.55\mathord{\pm}5.38$ & $\mathbf{50.84\mathord{\pm}1.64}$\\*
 & ARI & $24.13\mathord{\pm}3.60$ & $9.23\mathord{\pm}12.69$ & $0.00\mathord{\pm}0.02$ & $\underline{41.81\mathord{\pm}8.74}$ & $19.40\mathord{\pm}2.71$ & $11.94\mathord{\pm}6.95$ & $23.85\mathord{\pm}5.64$ & $\mathbf{55.32\mathord{\pm}1.74}$\\
\bottomrule
\end{tabular}%
}
\par\normalsize
\caption{Front-end comparison on NMI and ARI.}
\label{tab:controlled-frontends-nmi-ari}
\end{table}

\subsection{Transferability of the Recovery Module}
\label{app:ax-transfer}
\begin{table}[!htbp]
\centering
\scriptsize
\setlength{\tabcolsep}{2pt}
\renewcommand{\arraystretch}{1.10}
\resizebox{\textwidth}{!}{%
\begin{tabular}{llrrrrrrrrrr}
\toprule
\multirow{2}{*}{Dataset} & \multirow{2}{*}{Metric} & \multicolumn{2}{c}{CoCo} & \multicolumn{2}{c}{Dink-Net} & \multicolumn{2}{c}{SDCN} & \multicolumn{2}{c}{SAGSC} & \multicolumn{2}{c}{GGD}\\
\cmidrule(lr){3-4}\cmidrule(lr){5-6}\cmidrule(lr){7-8}\cmidrule(lr){9-10}\cmidrule(lr){11-12}
 & & BAR+LS & $\Delta$ & BAR+LS & $\Delta$ & BAR+LS & $\Delta$ & BAR+LS & $\Delta$ & BAR+LS & $\Delta$\\
\midrule
\multirow{2}{*}{Cora} & ACC & $\textnormal{64.69}\mathbin{\pm}\textnormal{1.30}$ & $+2.37$ & $\textnormal{66.18}\mathbin{\pm}\textnormal{3.36}$ & $+22.10$ & $\textnormal{51.38}\mathbin{\pm}\textnormal{4.44}$ & $+14.97$ & $\textnormal{63.51}\mathbin{\pm}\textnormal{2.80}$ & $+8.81$ & $\textnormal{72.87}\mathbin{\pm}\textnormal{2.43}$ & $+26.06$\\*
 & F1 & $\textnormal{59.12}\mathbin{\pm}\textnormal{1.39}$ & $+2.66$ & $\textnormal{61.74}\mathbin{\pm}\textnormal{3.01}$ & $+17.84$ & $\textnormal{38.56}\mathbin{\pm}\textnormal{4.68}$ & $+17.06$ & $\textnormal{60.75}\mathbin{\pm}\textnormal{3.20}$ & $+6.92$ & $\textnormal{68.76}\mathbin{\pm}\textnormal{3.65}$ & $+24.67$\\
\specialrule{0.3pt}{1pt}{1pt}
\multirow{2}{*}{CiteSeer} & ACC & $\textnormal{49.24}\mathbin{\pm}\textnormal{2.09}$ & $+4.39$ & $\textnormal{48.85}\mathbin{\pm}\textnormal{3.36}$ & $+20.00$ & $\textnormal{58.78}\mathbin{\pm}\textnormal{4.09}$ & $+27.42$ & $\textnormal{57.59}\mathbin{\pm}\textnormal{1.06}$ & $+7.75$ & $\textnormal{59.20}\mathbin{\pm}\textnormal{1.06}$ & $+24.59$\\*
 & F1 & $\textnormal{46.67}\mathbin{\pm}\textnormal{3.86}$ & $+6.03$ & $\textnormal{46.99}\mathbin{\pm}\textnormal{3.00}$ & $+21.29$ & $\textnormal{51.31}\mathbin{\pm}\textnormal{6.78}$ & $+27.37$ & $\textnormal{54.90}\mathbin{\pm}\textnormal{1.02}$ & $+5.62$ & $\textnormal{57.12}\mathbin{\pm}\textnormal{1.03}$ & $+23.49$\\
\specialrule{0.3pt}{1pt}{1pt}
\multirow{2}{*}{DBLP} & ACC & $\textnormal{68.16}\mathbin{\pm}\textnormal{3.10}$ & $+11.44$ & $\textnormal{60.32}\mathbin{\pm}\textnormal{3.06}$ & $+3.99$ & $\textnormal{66.46}\mathbin{\pm}\textnormal{3.60}$ & $+17.11$ & $\textnormal{50.38}\mathbin{\pm}\textnormal{2.41}$ & $+4.37$ & $\textnormal{58.73}\mathbin{\pm}\textnormal{6.67}$ & $+13.38$\\*
 & F1 & $\textnormal{55.63}\mathbin{\pm}\textnormal{7.25}$ & $+6.73$ & $\textnormal{50.34}\mathbin{\pm}\textnormal{1.97}$ & $+1.66$ & $\textnormal{48.99}\mathbin{\pm}\textnormal{9.17}$ & $+18.14$ & $\textnormal{46.61}\mathbin{\pm}\textnormal{3.59}$ & $+3.08$ & $\textnormal{54.79}\mathbin{\pm}\textnormal{8.31}$ & $+13.98$\\
\specialrule{0.3pt}{1pt}{1pt}
\multirow{2}{*}{PubMed} & ACC & $\textnormal{61.76}\mathbin{\pm}\textnormal{2.74}$ & $+7.00$ & $\textnormal{66.43}\mathbin{\pm}\textnormal{1.52}$ & $+17.09$ & $\textnormal{63.20}\mathbin{\pm}\textnormal{3.88}$ & $+16.41$ & $\textnormal{70.55}\mathbin{\pm}\textnormal{0.08}$ & $+2.10$ & $\textnormal{68.12}\mathbin{\pm}\textnormal{0.47}$ & $+7.98$\\*
 & F1 & $\textnormal{60.35}\mathbin{\pm}\textnormal{3.98}$ & $+7.71$ & $\textnormal{66.07}\mathbin{\pm}\textnormal{1.35}$ & $+16.82$ & $\textnormal{62.72}\mathbin{\pm}\textnormal{3.75}$ & $+25.75$ & $\textnormal{69.31}\mathbin{\pm}\textnormal{0.07}$ & $+2.00$ & $\textnormal{67.51}\mathbin{\pm}\textnormal{0.49}$ & $+9.00$\\
\specialrule{0.3pt}{1pt}{1pt}
\multirow{2}{*}{Photo} & ACC & $\textnormal{66.19}\mathbin{\pm}\textnormal{1.51}$ & $+12.79$ & $\textnormal{71.51}\mathbin{\pm}\textnormal{4.75}$ & $+12.19$ & $\textnormal{57.08}\mathbin{\pm}\textnormal{5.74}$ & $+20.69$ & $\textnormal{66.14}\mathbin{\pm}\textnormal{4.11}$ & $-2.09$ & $\textnormal{51.87}\mathbin{\pm}\textnormal{1.41}$ & $+15.39$\\*
 & F1 & $\textnormal{60.70}\mathbin{\pm}\textnormal{1.84}$ & $+9.85$ & $\textnormal{66.30}\mathbin{\pm}\textnormal{6.52}$ & $+12.79$ & $\textnormal{39.00}\mathbin{\pm}\textnormal{8.87}$ & $+18.36$ & $\textnormal{66.73}\mathbin{\pm}\textnormal{4.50}$ & $-2.44$ & $\textnormal{47.11}\mathbin{\pm}\textnormal{3.24}$ & $+18.82$\\
\specialrule{0.3pt}{1pt}{1pt}
\multirow{2}{*}{USPS} & ACC & $\textnormal{65.41}\mathbin{\pm}\textnormal{1.76}$ & $+1.18$ & $\textnormal{55.48}\mathbin{\pm}\textnormal{3.32}$ & $+13.66$ & $\textnormal{65.64}\mathbin{\pm}\textnormal{5.86}$ & $+31.00$ & $\textnormal{60.04}\mathbin{\pm}\textnormal{3.59}$ & $+14.96$ & $\textnormal{66.22}\mathbin{\pm}\textnormal{0.83}$ & $+23.07$\\*
 & F1 & $\textnormal{65.91}\mathbin{\pm}\textnormal{2.18}$ & $+0.78$ & $\textnormal{53.22}\mathbin{\pm}\textnormal{3.58}$ & $+10.09$ & $\textnormal{61.27}\mathbin{\pm}\textnormal{4.94}$ & $+24.08$ & $\textnormal{57.61}\mathbin{\pm}\textnormal{4.66}$ & $+9.58$ & $\textnormal{64.91}\mathbin{\pm}\textnormal{0.82}$ & $+19.67$\\
\specialrule{0.3pt}{1pt}{1pt}
\multirow{2}{*}{HHAR} & ACC & $\textnormal{52.20}\mathbin{\pm}\textnormal{1.47}$ & $+4.69$ & $\textnormal{45.12}\mathbin{\pm}\textnormal{6.80}$ & $+6.41$ & $\textnormal{48.74}\mathbin{\pm}\textnormal{2.56}$ & $+12.23$ & $\textnormal{69.67}\mathbin{\pm}\textnormal{7.98}$ & $+13.81$ & $\textnormal{48.00}\mathbin{\pm}\textnormal{2.54}$ & $+8.90$\\*
 & F1 & $\textnormal{51.73}\mathbin{\pm}\textnormal{1.49}$ & $+3.51$ & $\textnormal{40.70}\mathbin{\pm}\textnormal{13.71}$ & $+6.90$ & $\textnormal{36.83}\mathbin{\pm}\textnormal{4.66}$ & $+0.49$ & $\textnormal{69.47}\mathbin{\pm}\textnormal{8.56}$ & $+12.02$ & $\textnormal{48.42}\mathbin{\pm}\textnormal{2.44}$ & $+9.54$\\
\specialrule{0.3pt}{1pt}{1pt}
\multirow{2}{*}{EAT} & ACC & $\textnormal{58.50}\mathbin{\pm}\textnormal{1.01}$ & $+2.51$ & $\textnormal{42.06}\mathbin{\pm}\textnormal{2.67}$ & $-0.65$ & $\textnormal{43.11}\mathbin{\pm}\textnormal{5.31}$ & $+11.68$ & $\textnormal{44.51}\mathbin{\pm}\textnormal{0.38}$ & $-0.75$ & $\textnormal{44.41}\mathbin{\pm}\textnormal{1.10}$ & $+0.75$\\*
 & F1 & $\textnormal{59.07}\mathbin{\pm}\textnormal{1.03}$ & $+3.73$ & $\textnormal{37.85}\mathbin{\pm}\textnormal{4.70}$ & $-2.23$ & $\textnormal{36.75}\mathbin{\pm}\textnormal{8.70}$ & $+15.07$ & $\textnormal{38.93}\mathbin{\pm}\textnormal{0.67}$ & $-1.31$ & $\textnormal{40.36}\mathbin{\pm}\textnormal{1.84}$ & $+4.73$\\
\specialrule{0.3pt}{1pt}{1pt}
\multirow{2}{*}{BAT} & ACC & $\textnormal{79.39}\mathbin{\pm}\textnormal{0.54}$ & $+5.34$ & $\textnormal{45.80}\mathbin{\pm}\textnormal{3.28}$ & $+3.66$ & $\textnormal{43.36}\mathbin{\pm}\textnormal{2.72}$ & $+9.47$ & $\textnormal{55.73}\mathbin{\pm}\textnormal{2.35}$ & $+4.89$ & $\textnormal{49.47}\mathbin{\pm}\textnormal{3.34}$ & $+4.43$\\*
 & F1 & $\textnormal{79.13}\mathbin{\pm}\textnormal{0.64}$ & $+5.94$ & $\textnormal{41.15}\mathbin{\pm}\textnormal{4.52}$ & $+1.74$ & $\textnormal{32.87}\mathbin{\pm}\textnormal{4.77}$ & $+7.50$ & $\textnormal{55.97}\mathbin{\pm}\textnormal{2.14}$ & $+5.92$ & $\textnormal{46.19}\mathbin{\pm}\textnormal{4.56}$ & $+5.97$\\
\specialrule{0.3pt}{1pt}{1pt}
\multirow{2}{*}{CoraFull} & ACC & $\textnormal{41.40}\mathbin{\pm}\textnormal{0.71}$ & $+4.56$ & $\textnormal{28.45}\mathbin{\pm}\textnormal{8.55}$ & $+11.70$ & $\textnormal{26.83}\mathbin{\pm}\textnormal{0.30}$ & $+14.70$ & $\textnormal{38.10}\mathbin{\pm}\textnormal{0.82}$ & $-0.26$ & $\textnormal{28.82}\mathbin{\pm}\textnormal{1.37}$ & $+7.74$\\*
 & F1 & $\textnormal{32.26}\mathbin{\pm}\textnormal{1.57}$ & $+3.40$ & $\textnormal{22.56}\mathbin{\pm}\textnormal{9.47}$ & $+9.52$ & $\textnormal{21.78}\mathbin{\pm}\textnormal{0.69}$ & $+16.44$ & $\textnormal{32.46}\mathbin{\pm}\textnormal{0.25}$ & $-0.03$ & $\textnormal{22.20}\mathbin{\pm}\textnormal{1.59}$ & $+6.33$\\
\specialrule{0.3pt}{1pt}{1pt}
\multirow{2}{*}{Computers} & ACC & $\textnormal{48.45}\mathbin{\pm}\textnormal{1.13}$ & $+8.30$ & $\textnormal{43.67}\mathbin{\pm}\textnormal{6.23}$ & $+2.64$ & $\textnormal{53.85}\mathbin{\pm}\textnormal{4.10}$ & $+13.44$ & $\textnormal{33.50}\mathbin{\pm}\textnormal{0.60}$ & $+1.93$ & $\textnormal{39.70}\mathbin{\pm}\textnormal{0.47}$ & $+1.15$\\*
 & F1 & $\textnormal{52.50}\mathbin{\pm}\textnormal{2.64}$ & $+8.71$ & $\textnormal{13.28}\mathbin{\pm}\textnormal{4.23}$ & $-0.59$ & $\textnormal{27.80}\mathbin{\pm}\textnormal{8.47}$ & $+15.19$ & $\textnormal{32.51}\mathbin{\pm}\textnormal{2.52}$ & $+4.68$ & $\textnormal{26.39}\mathbin{\pm}\textnormal{0.58}$ & $+4.11$\\
\specialrule{0.3pt}{1pt}{1pt}
\multirow{2}{*}{CS} & ACC & $\textnormal{82.94}\mathbin{\pm}\textnormal{1.95}$ & $+5.94$ & $\textnormal{57.85}\mathbin{\pm}\textnormal{10.63}$ & $-0.53$ & $\textnormal{59.29}\mathbin{\pm}\textnormal{3.73}$ & $+9.32$ & $\textnormal{64.81}\mathbin{\pm}\textnormal{3.53}$ & $-0.04$ & $\textnormal{70.12}\mathbin{\pm}\textnormal{1.99}$ & $+10.91$\\*
 & F1 & $\textnormal{73.69}\mathbin{\pm}\textnormal{4.14}$ & $+4.03$ & $\textnormal{46.54}\mathbin{\pm}\textnormal{17.23}$ & $-3.69$ & $\textnormal{33.30}\mathbin{\pm}\textnormal{5.64}$ & $+9.98$ & $\textnormal{60.34}\mathbin{\pm}\textnormal{4.91}$ & $+0.81$ & $\textnormal{66.82}\mathbin{\pm}\textnormal{3.89}$ & $+11.32$\\
\specialrule{0.3pt}{1pt}{1pt}
\multirow{2}{*}{Physics} & ACC & $\textnormal{88.47}\mathbin{\pm}\textnormal{2.10}$ & $-3.03$ & $\textnormal{69.22}\mathbin{\pm}\textnormal{12.06}$ & $-4.80$ & $\textnormal{83.09}\mathbin{\pm}\textnormal{1.21}$ & $+19.68$ & $\textnormal{59.80}\mathbin{\pm}\textnormal{1.25}$ & $+1.65$ & $\textnormal{84.24}\mathbin{\pm}\textnormal{1.85}$ & $+4.91$\\*
 & F1 & $\textnormal{85.28}\mathbin{\pm}\textnormal{3.14}$ & $-3.91$ & $\textnormal{67.68}\mathbin{\pm}\textnormal{11.45}$ & $-3.69$ & $\textnormal{77.48}\mathbin{\pm}\textnormal{2.12}$ & $+41.94$ & $\textnormal{61.28}\mathbin{\pm}\textnormal{1.33}$ & $+2.12$ & $\textnormal{81.14}\mathbin{\pm}\textnormal{1.44}$ & $+3.81$\\
\specialrule{0.3pt}{1pt}{1pt}
\multirow{2}{*}{Wiki} & ACC & $\textnormal{49.50}\mathbin{\pm}\textnormal{1.22}$ & $+2.49$ & $\textnormal{40.37}\mathbin{\pm}\textnormal{4.57}$ & $+6.41$ & $\textnormal{38.27}\mathbin{\pm}\textnormal{4.18}$ & $+4.14$ & $\textnormal{44.18}\mathbin{\pm}\textnormal{1.91}$ & $+5.09$ & $\textnormal{40.91}\mathbin{\pm}\textnormal{2.53}$ & $+2.89$\\*
 & F1 & $\textnormal{38.89}\mathbin{\pm}\textnormal{1.23}$ & $-1.05$ & $\textnormal{33.17}\mathbin{\pm}\textnormal{6.08}$ & $+5.42$ & $\textnormal{24.80}\mathbin{\pm}\textnormal{3.50}$ & $+3.28$ & $\textnormal{38.60}\mathbin{\pm}\textnormal{1.39}$ & $+3.07$ & $\textnormal{35.61}\mathbin{\pm}\textnormal{2.56}$ & $+3.54$\\
\specialrule{0.3pt}{1pt}{1pt}
\multirow{2}{*}{UAT} & ACC & $\textnormal{56.47}\mathbin{\pm}\textnormal{0.52}$ & $+3.41$ & $\textnormal{48.54}\mathbin{\pm}\textnormal{1.12}$ & $+9.48$ & $\textnormal{42.32}\mathbin{\pm}\textnormal{2.78}$ & $+7.41$ & $\textnormal{51.11}\mathbin{\pm}\textnormal{1.00}$ & $+4.52$ & $\textnormal{46.99}\mathbin{\pm}\textnormal{0.72}$ & $+4.62$\\*
 & F1 & $\textnormal{53.48}\mathbin{\pm}\textnormal{2.06}$ & $+5.86$ & $\textnormal{46.35}\mathbin{\pm}\textnormal{0.83}$ & $+10.60$ & $\textnormal{35.28}\mathbin{\pm}\textnormal{5.33}$ & $+8.88$ & $\textnormal{48.81}\mathbin{\pm}\textnormal{1.52}$ & $+4.53$ & $\textnormal{43.67}\mathbin{\pm}\textnormal{2.28}$ & $+3.20$\\
\specialrule{0.3pt}{1pt}{1pt}
\multirow{2}{*}{ACM} & ACC & $\textnormal{50.20}\mathbin{\pm}\textnormal{0.41}$ & $+8.42$ & $\textnormal{58.47}\mathbin{\pm}\textnormal{6.38}$ & $+12.01$ & $\textnormal{59.03}\mathbin{\pm}\textnormal{2.10}$ & $+8.56$ & $\textnormal{79.29}\mathbin{\pm}\textnormal{3.33}$ & $+23.25$ & $\textnormal{79.73}\mathbin{\pm}\textnormal{0.92}$ & $+25.65$\\*
 & F1 & $\textnormal{47.42}\mathbin{\pm}\textnormal{0.57}$ & $+8.66$ & $\textnormal{56.28}\mathbin{\pm}\textnormal{7.58}$ & $+12.18$ & $\textnormal{53.31}\mathbin{\pm}\textnormal{5.61}$ & $+4.70$ & $\textnormal{79.28}\mathbin{\pm}\textnormal{2.97}$ & $+22.49$ & $\textnormal{80.06}\mathbin{\pm}\textnormal{0.85}$ & $+31.18$\\
\midrule
\multirow{2}{*}{Mean} & ACC & $61.43$ & $+5.11$ & $53.02$ & $+8.46$ & $53.78$ & $+14.89$ & $56.81$ & $+5.62$ & $56.84$ & $+11.40$\\
 & F1 & $57.61$ & $+4.54$ & $46.89$ & $+7.29$ & $42.63$ & $+15.89$ & $54.60$ & $+4.94$ & $53.19$ & $+12.08$\\
\multirow{2}{*}{Gains $>0$} & ACC & \multicolumn{2}{c}{15/16} & \multicolumn{2}{c}{13/16} & \multicolumn{2}{c}{16/16} & \multicolumn{2}{c}{12/16} & \multicolumn{2}{c}{16/16}\\
 & F1 & \multicolumn{2}{c}{14/16} & \multicolumn{2}{c}{12/16} & \multicolumn{2}{c}{16/16} & \multicolumn{2}{c}{13/16} & \multicolumn{2}{c}{16/16}\\
\bottomrule
\end{tabular}%
}
\caption{ACC and F1 gains from one-step BAR+LS.}
\label{tab:ax-transfer-acc-f1}
\end{table}

To evaluate the transferability of BAR+LS, we apply it to five representative
clustering methods: CoCo, Dink-Net, SDCN, SAGSC, and GGD. These methods are
not designed for attribute-missing settings, making them suitable for testing
whether BAR+LS can benefit existing clustering learners beyond VISTA. The
experiment covers 16 datasets. For each method, we prepend one BAR step and
one LS step while keeping the original preprocessing, training configuration,
clustering head, and checkpoint selection unchanged. This front-end introduces
no additional learnable parameters and does not modify the clustering
objective. Raw results from directly applying the original methods to masked
attributes are reported in Appendix~\ref{app:benchmark}.

Tables~\ref{tab:ax-transfer-acc-f1} and~\ref{tab:ax-transfer-nmi-ari}
report the dataset-level results for ACC, Macro-F1, NMI, and ARI,
respectively. Here, $\Delta$ denotes the change after adding BAR+LS relative
to the corresponding Raw result, measured in percentage points. The Mean row
uses an equal weight for the 16 datasets and summarizes the overall gain for
each method, while Gains $>0$ counts the datasets with a positive gain and
reflects the consistency of the improvement across datasets. Results use a
60\% node-wise attribute missing rate and seeds 41--45; only complete
five-seed results are included in the tables.

Overall, BAR+LS yields positive improvements on most datasets and evaluation
metrics across the five downstream methods, and increases the average
performance of every method on all four metrics. SDCN shows the most
pronounced improvement: its average gains in ACC, Macro-F1, NMI, and ARI are
14.89, 15.89, 17.68, and 19.37 percentage points, respectively, and all four
metrics improve on all 16 datasets. GGD also exhibits consistent gains, with
average improvements of 11.40, 12.08, 10.96, and 13.78 percentage points;
ACC and Macro-F1 improve on all 16 datasets, while NMI and ARI improve on 15.
These results show that recovered attribute information can be effectively
exploited by different graph representation learners, and that the benefits
of BAR+LS are not limited to VISTA's own learning process.

From a mechanistic perspective, BAR first provides missing nodes with usable
semantic evidence, after which LS propagates and integrates this information
along the graph to produce a more reliable input representation for the
downstream clustering learner. A small number of dataset--metric pairs still
show negative gains, but the decreases are generally limited in magnitude;
positive gains are more common and the average improvements remain positive
for every method. Together with the Mean and Gains $>0$ results, this pattern
indicates that BAR+LS provides a stable and transferable front-end across the
evaluated clustering frameworks. The experiment nevertheless evaluates the
combined module and does not isolate the individual contributions of BAR and
LS.

\section{Embedding Visualization}
\label{app:embedding-visualization}

\begin{figure}[!t]
    \centering
    \includegraphics[width=\textwidth]{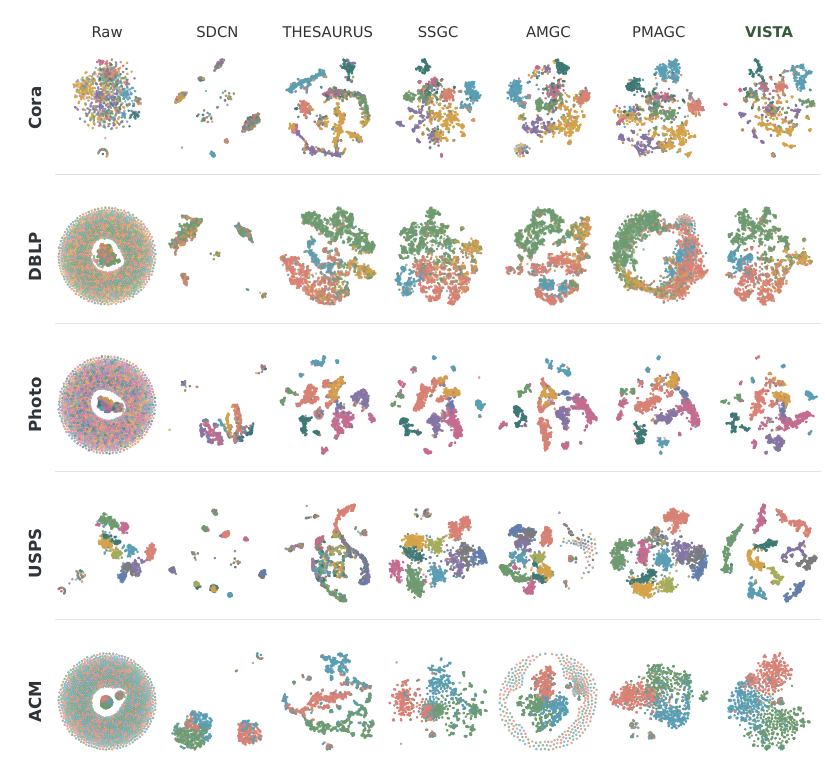}
    \caption{Visualization of node representations.}
    \label{fig:embedding-visualization}
\end{figure}

Figure~\ref{fig:embedding-visualization} shows the node representations obtained
by different methods with seed 42 at 60\% node-wise attribute missingness.
Raw denotes the original node features with missing nodes' feature vectors
set to zero. The other panels show the representations used for clustering,
except that SDCN is visualized through its autoencoder latent representation.
For consistent comparisons within each dataset, we uniformly sample at most
3,000 nodes without replacement and use the same nodes across all methods.
Each representation is independently reduced to at most 50 dimensions by PCA
and then projected into two dimensions using t-SNE with perplexity 30,
1,000 iterations, and random seed 42. Ground-truth labels are used only for
coloring, consistently within each row. These projections support qualitative
inspection of within-class compactness and between-class separation rather
than replacing quantitative clustering metrics; absolute distances across
independently projected panels are not directly comparable.

\begin{table}[!t]
\centering
\scriptsize
\setlength{\tabcolsep}{2pt}
\renewcommand{\arraystretch}{1.10}
\resizebox{\textwidth}{!}{%
\begin{tabular}{llrrrrrrrrrr}
\toprule
\multirow{2}{*}{Dataset} & \multirow{2}{*}{Metric} & \multicolumn{2}{c}{CoCo} & \multicolumn{2}{c}{Dink-Net} & \multicolumn{2}{c}{SDCN} & \multicolumn{2}{c}{SAGSC} & \multicolumn{2}{c}{GGD}\\
\cmidrule(lr){3-4}\cmidrule(lr){5-6}\cmidrule(lr){7-8}\cmidrule(lr){9-10}\cmidrule(lr){11-12}
 & & BAR+LS & $\Delta$ & BAR+LS & $\Delta$ & BAR+LS & $\Delta$ & BAR+LS & $\Delta$ & BAR+LS & $\Delta$\\
\midrule
\multirow{2}{*}{Cora} & NMI & $\textnormal{45.17}\mathbin{\pm}\textnormal{1.83}$ & $+5.65$ & $\textnormal{48.15}\mathbin{\pm}\textnormal{2.77}$ & $+22.50$ & $\textnormal{31.20}\mathbin{\pm}\textnormal{3.55}$ & $+17.74$ & $\textnormal{48.42}\mathbin{\pm}\textnormal{2.68}$ & $+10.33$ & $\textnormal{55.86}\mathbin{\pm}\textnormal{1.64}$ & $+22.77$\\*
 & ARI & $\textnormal{38.39}\mathbin{\pm}\textnormal{2.25}$ & $+7.37$ & $\textnormal{42.90}\mathbin{\pm}\textnormal{3.95}$ & $+24.91$ & $\textnormal{25.31}\mathbin{\pm}\textnormal{4.84}$ & $+17.12$ & $\textnormal{40.86}\mathbin{\pm}\textnormal{3.43}$ & $+10.20$ & $\textnormal{52.72}\mathbin{\pm}\textnormal{2.01}$ & $+36.53$\\
\specialrule{0.3pt}{1pt}{1pt}
\multirow{2}{*}{CiteSeer} & NMI & $\textnormal{25.05}\mathbin{\pm}\textnormal{2.79}$ & $+2.00$ & $\textnormal{25.51}\mathbin{\pm}\textnormal{1.73}$ & $+19.68$ & $\textnormal{31.17}\mathbin{\pm}\textnormal{2.93}$ & $+20.66$ & $\textnormal{30.12}\mathbin{\pm}\textnormal{1.10}$ & $+4.86$ & $\textnormal{33.54}\mathbin{\pm}\textnormal{0.92}$ & $+19.99$\\*
 & ARI & $\textnormal{18.42}\mathbin{\pm}\textnormal{2.07}$ & $+5.75$ & $\textnormal{19.13}\mathbin{\pm}\textnormal{2.18}$ & $+16.12$ & $\textnormal{30.52}\mathbin{\pm}\textnormal{3.86}$ & $+26.51$ & $\textnormal{29.73}\mathbin{\pm}\textnormal{1.32}$ & $+8.02$ & $\textnormal{31.62}\mathbin{\pm}\textnormal{1.08}$ & $+24.30$\\
\specialrule{0.3pt}{1pt}{1pt}
\multirow{2}{*}{DBLP} & NMI & $\textnormal{34.33}\mathbin{\pm}\textnormal{2.69}$ & $+12.63$ & $\textnormal{31.77}\mathbin{\pm}\textnormal{1.76}$ & $+6.51$ & $\textnormal{31.95}\mathbin{\pm}\textnormal{3.51}$ & $+25.45$ & $\textnormal{20.86}\mathbin{\pm}\textnormal{3.59}$ & $+5.19$ & $\textnormal{36.92}\mathbin{\pm}\textnormal{5.29}$ & $+14.60$\\*
 & ARI & $\textnormal{38.77}\mathbin{\pm}\textnormal{1.38}$ & $+16.36$ & $\textnormal{32.44}\mathbin{\pm}\textnormal{2.83}$ & $+7.10$ & $\textnormal{38.26}\mathbin{\pm}\textnormal{5.47}$ & $+31.03$ & $\textnormal{17.98}\mathbin{\pm}\textnormal{3.29}$ & $+4.48$ & $\textnormal{33.64}\mathbin{\pm}\textnormal{5.55}$ & $+18.56$\\
\specialrule{0.3pt}{1pt}{1pt}
\multirow{2}{*}{PubMed} & NMI & $\textnormal{21.13}\mathbin{\pm}\textnormal{4.83}$ & $+9.57$ & $\textnormal{26.85}\mathbin{\pm}\textnormal{2.48}$ & $+15.29$ & $\textnormal{22.21}\mathbin{\pm}\textnormal{5.87}$ & $+18.39$ & $\textnormal{30.04}\mathbin{\pm}\textnormal{0.13}$ & $+2.21$ & $\textnormal{30.97}\mathbin{\pm}\textnormal{0.15}$ & $+9.58$\\*
 & ARI & $\textnormal{19.77}\mathbin{\pm}\textnormal{4.44}$ & $+7.66$ & $\textnormal{26.43}\mathbin{\pm}\textnormal{2.71}$ & $+17.37$ & $\textnormal{22.08}\mathbin{\pm}\textnormal{5.68}$ & $+18.53$ & $\textnormal{32.83}\mathbin{\pm}\textnormal{0.14}$ & $+2.88$ & $\textnormal{29.84}\mathbin{\pm}\textnormal{0.57}$ & $+11.21$\\
\specialrule{0.3pt}{1pt}{1pt}
\multirow{2}{*}{Photo} & NMI & $\textnormal{50.72}\mathbin{\pm}\textnormal{1.82}$ & $+10.34$ & $\textnormal{62.95}\mathbin{\pm}\textnormal{2.58}$ & $+12.07$ & $\textnormal{48.18}\mathbin{\pm}\textnormal{7.44}$ & $+28.18$ & $\textnormal{59.16}\mathbin{\pm}\textnormal{1.47}$ & $+1.08$ & $\textnormal{47.39}\mathbin{\pm}\textnormal{0.49}$ & $+17.63$\\*
 & ARI & $\textnormal{40.77}\mathbin{\pm}\textnormal{2.34}$ & $+12.38$ & $\textnormal{52.25}\mathbin{\pm}\textnormal{4.19}$ & $+11.56$ & $\textnormal{37.73}\mathbin{\pm}\textnormal{7.43}$ & $+25.59$ & $\textnormal{44.19}\mathbin{\pm}\textnormal{2.42}$ & $-0.21$ & $\textnormal{29.64}\mathbin{\pm}\textnormal{0.74}$ & $+14.46$\\
\specialrule{0.3pt}{1pt}{1pt}
\multirow{2}{*}{USPS} & NMI & $\textnormal{57.01}\mathbin{\pm}\textnormal{1.54}$ & $-0.17$ & $\textnormal{50.56}\mathbin{\pm}\textnormal{3.89}$ & $+13.59$ & $\textnormal{63.38}\mathbin{\pm}\textnormal{2.25}$ & $+28.95$ & $\textnormal{56.33}\mathbin{\pm}\textnormal{1.58}$ & $+18.44$ & $\textnormal{63.29}\mathbin{\pm}\textnormal{0.69}$ & $+20.23$\\*
 & ARI & $\textnormal{46.27}\mathbin{\pm}\textnormal{2.16}$ & $+0.60$ & $\textnormal{39.85}\mathbin{\pm}\textnormal{5.03}$ & $+21.09$ & $\textnormal{54.38}\mathbin{\pm}\textnormal{6.63}$ & $+48.98$ & $\textnormal{47.70}\mathbin{\pm}\textnormal{1.69}$ & $+29.49$ & $\textnormal{52.43}\mathbin{\pm}\textnormal{1.18}$ & $+34.95$\\
\specialrule{0.3pt}{1pt}{1pt}
\multirow{2}{*}{HHAR} & NMI & $\textnormal{50.36}\mathbin{\pm}\textnormal{1.58}$ & $+6.50$ & $\textnormal{43.85}\mathbin{\pm}\textnormal{7.62}$ & $+7.92$ & $\textnormal{53.40}\mathbin{\pm}\textnormal{5.32}$ & $+23.06$ & $\textnormal{65.04}\mathbin{\pm}\textnormal{6.11}$ & $+19.72$ & $\textnormal{46.46}\mathbin{\pm}\textnormal{3.39}$ & $+6.37$\\*
 & ARI & $\textnormal{35.96}\mathbin{\pm}\textnormal{1.40}$ & $+8.66$ & $\textnormal{27.14}\mathbin{\pm}\textnormal{5.94}$ & $+3.77$ & $\textnormal{37.12}\mathbin{\pm}\textnormal{3.88}$ & $+28.83$ & $\textnormal{56.85}\mathbin{\pm}\textnormal{8.68}$ & $+23.62$ & $\textnormal{28.52}\mathbin{\pm}\textnormal{3.24}$ & $+6.33$\\
\specialrule{0.3pt}{1pt}{1pt}
\multirow{2}{*}{EAT} & NMI & $\textnormal{33.59}\mathbin{\pm}\textnormal{0.78}$ & $+1.68$ & $\textnormal{17.19}\mathbin{\pm}\textnormal{3.79}$ & $+1.94$ & $\textnormal{12.55}\mathbin{\pm}\textnormal{4.67}$ & $+5.92$ & $\textnormal{23.93}\mathbin{\pm}\textnormal{0.73}$ & $-0.73$ & $\textnormal{20.95}\mathbin{\pm}\textnormal{1.87}$ & $-1.28$\\*
 & ARI & $\textnormal{26.10}\mathbin{\pm}\textnormal{0.83}$ & $+0.69$ & $\textnormal{13.15}\mathbin{\pm}\textnormal{4.49}$ & $+0.35$ & $\textnormal{10.39}\mathbin{\pm}\textnormal{5.44}$ & $+9.03$ & $\textnormal{22.05}\mathbin{\pm}\textnormal{0.82}$ & $-0.05$ & $\textnormal{16.36}\mathbin{\pm}\textnormal{3.03}$ & $-1.23$\\
\specialrule{0.3pt}{1pt}{1pt}
\multirow{2}{*}{BAT} & NMI & $\textnormal{55.80}\mathbin{\pm}\textnormal{0.63}$ & $+5.31$ & $\textnormal{22.54}\mathbin{\pm}\textnormal{4.43}$ & $+10.40$ & $\textnormal{18.11}\mathbin{\pm}\textnormal{4.50}$ & $+8.01$ & $\textnormal{25.37}\mathbin{\pm}\textnormal{3.55}$ & $+0.42$ & $\textnormal{29.85}\mathbin{\pm}\textnormal{1.95}$ & $+6.02$\\*
 & ARI & $\textnormal{54.55}\mathbin{\pm}\textnormal{0.74}$ & $+7.43$ & $\textnormal{17.31}\mathbin{\pm}\textnormal{3.33}$ & $+9.32$ & $\textnormal{12.04}\mathbin{\pm}\textnormal{3.83}$ & $+10.44$ & $\textnormal{21.23}\mathbin{\pm}\textnormal{3.21}$ & $+1.42$ & $\textnormal{21.32}\mathbin{\pm}\textnormal{2.61}$ & $+3.62$\\
\specialrule{0.3pt}{1pt}{1pt}
\multirow{2}{*}{CoraFull} & NMI & $\textnormal{51.08}\mathbin{\pm}\textnormal{0.74}$ & $+3.80$ & $\textnormal{44.68}\mathbin{\pm}\textnormal{8.91}$ & $+16.63$ & $\textnormal{41.30}\mathbin{\pm}\textnormal{0.47}$ & $+23.22$ & $\textnormal{52.85}\mathbin{\pm}\textnormal{0.25}$ & $+0.11$ & $\textnormal{47.35}\mathbin{\pm}\textnormal{1.38}$ & $+9.12$\\*
 & ARI & $\textnormal{25.37}\mathbin{\pm}\textnormal{0.87}$ & $+5.71$ & $\textnormal{17.92}\mathbin{\pm}\textnormal{6.80}$ & $+11.67$ & $\textnormal{11.57}\mathbin{\pm}\textnormal{0.42}$ & $+8.45$ & $\textnormal{24.68}\mathbin{\pm}\textnormal{1.03}$ & $-1.11$ & $\textnormal{18.18}\mathbin{\pm}\textnormal{1.16}$ & $+8.01$\\
\specialrule{0.3pt}{1pt}{1pt}
\multirow{2}{*}{Computers} & NMI & $\textnormal{42.66}\mathbin{\pm}\textnormal{1.37}$ & $+10.32$ & $\textnormal{16.38}\mathbin{\pm}\textnormal{12.82}$ & $+1.89$ & $\textnormal{33.82}\mathbin{\pm}\textnormal{8.35}$ & $+21.80$ & $\textnormal{27.61}\mathbin{\pm}\textnormal{0.38}$ & $+6.72$ & $\textnormal{37.34}\mathbin{\pm}\textnormal{1.44}$ & $+7.26$\\*
 & ARI & $\textnormal{27.18}\mathbin{\pm}\textnormal{1.47}$ & $+10.55$ & $\textnormal{14.39}\mathbin{\pm}\textnormal{13.36}$ & $+3.11$ & $\textnormal{29.15}\mathbin{\pm}\textnormal{7.61}$ & $+19.07$ & $\textnormal{11.03}\mathbin{\pm}\textnormal{0.22}$ & $+4.20$ & $\textnormal{24.74}\mathbin{\pm}\textnormal{1.37}$ & $+5.94$\\
\specialrule{0.3pt}{1pt}{1pt}
\multirow{2}{*}{CS} & NMI & $\textnormal{74.28}\mathbin{\pm}\textnormal{1.13}$ & $+2.39$ & $\textnormal{60.14}\mathbin{\pm}\textnormal{10.01}$ & $+2.46$ & $\textnormal{59.26}\mathbin{\pm}\textnormal{2.47}$ & $+14.02$ & $\textnormal{70.40}\mathbin{\pm}\textnormal{0.68}$ & $+1.65$ & $\textnormal{70.81}\mathbin{\pm}\textnormal{0.68}$ & $+9.37$\\*
 & ARI & $\textnormal{76.43}\mathbin{\pm}\textnormal{2.52}$ & $+7.39$ & $\textnormal{49.52}\mathbin{\pm}\textnormal{9.35}$ & $+3.11$ & $\textnormal{49.45}\mathbin{\pm}\textnormal{9.02}$ & $+11.68$ & $\textnormal{56.04}\mathbin{\pm}\textnormal{2.85}$ & $+0.20$ & $\textnormal{58.90}\mathbin{\pm}\textnormal{0.95}$ & $+14.05$\\
\specialrule{0.3pt}{1pt}{1pt}
\multirow{2}{*}{Physics} & NMI & $\textnormal{71.05}\mathbin{\pm}\textnormal{2.68}$ & $-4.00$ & $\textnormal{60.32}\mathbin{\pm}\textnormal{3.84}$ & $+3.76$ & $\textnormal{63.36}\mathbin{\pm}\textnormal{1.28}$ & $+23.52$ & $\textnormal{56.49}\mathbin{\pm}\textnormal{0.15}$ & $+4.21$ & $\textnormal{67.34}\mathbin{\pm}\textnormal{1.46}$ & $+5.99$\\*
 & ARI & $\textnormal{77.12}\mathbin{\pm}\textnormal{2.68}$ & $-5.09$ & $\textnormal{52.74}\mathbin{\pm}\textnormal{9.24}$ & $-3.13$ & $\textnormal{71.27}\mathbin{\pm}\textnormal{4.13}$ & $+27.05$ & $\textnormal{45.98}\mathbin{\pm}\textnormal{0.49}$ & $+3.79$ & $\textnormal{70.20}\mathbin{\pm}\textnormal{3.89}$ & $+10.49$\\
\specialrule{0.3pt}{1pt}{1pt}
\multirow{2}{*}{Wiki} & NMI & $\textnormal{41.47}\mathbin{\pm}\textnormal{1.12}$ & $+0.08$ & $\textnormal{35.85}\mathbin{\pm}\textnormal{6.40}$ & $+6.70$ & $\textnormal{30.42}\mathbin{\pm}\textnormal{3.96}$ & $+4.35$ & $\textnormal{39.02}\mathbin{\pm}\textnormal{0.88}$ & $+2.64$ & $\textnormal{40.24}\mathbin{\pm}\textnormal{2.13}$ & $+3.10$\\*
 & ARI & $\textnormal{25.03}\mathbin{\pm}\textnormal{1.52}$ & $+1.98$ & $\textnormal{17.56}\mathbin{\pm}\textnormal{5.40}$ & $+8.12$ & $\textnormal{14.31}\mathbin{\pm}\textnormal{5.23}$ & $+3.29$ & $\textnormal{24.40}\mathbin{\pm}\textnormal{1.18}$ & $+9.74$ & $\textnormal{19.53}\mathbin{\pm}\textnormal{2.57}$ & $+5.70$\\
\specialrule{0.3pt}{1pt}{1pt}
\multirow{2}{*}{UAT} & NMI & $\textnormal{26.44}\mathbin{\pm}\textnormal{0.96}$ & $+3.43$ & $\textnormal{21.64}\mathbin{\pm}\textnormal{0.84}$ & $+13.49$ & $\textnormal{12.29}\mathbin{\pm}\textnormal{2.88}$ & $+5.59$ & $\textnormal{21.46}\mathbin{\pm}\textnormal{0.27}$ & $+3.71$ & $\textnormal{20.44}\mathbin{\pm}\textnormal{1.75}$ & $+3.22$\\*
 & ARI & $\textnormal{23.54}\mathbin{\pm}\textnormal{1.68}$ & $+1.95$ & $\textnormal{19.59}\mathbin{\pm}\textnormal{1.63}$ & $+14.21$ & $\textnormal{11.33}\mathbin{\pm}\textnormal{2.48}$ & $+8.17$ & $\textnormal{18.97}\mathbin{\pm}\textnormal{0.23}$ & $+4.23$ & $\textnormal{10.90}\mathbin{\pm}\textnormal{1.10}$ & $+2.31$\\
\specialrule{0.3pt}{1pt}{1pt}
\multirow{2}{*}{ACM} & NMI & $\textnormal{19.88}\mathbin{\pm}\textnormal{2.49}$ & $+15.10$ & $\textnormal{29.66}\mathbin{\pm}\textnormal{7.86}$ & $+17.11$ & $\textnormal{29.32}\mathbin{\pm}\textnormal{3.34}$ & $+13.98$ & $\textnormal{45.90}\mathbin{\pm}\textnormal{4.48}$ & $+20.80$ & $\textnormal{48.30}\mathbin{\pm}\textnormal{1.11}$ & $+21.40$\\*
 & ARI & $\textnormal{16.24}\mathbin{\pm}\textnormal{1.92}$ & $+12.01$ & $\textnormal{27.55}\mathbin{\pm}\textnormal{7.96}$ & $+16.11$ & $\textnormal{28.71}\mathbin{\pm}\textnormal{4.13}$ & $+16.23$ & $\textnormal{48.07}\mathbin{\pm}\textnormal{5.94}$ & $+26.50$ & $\textnormal{48.09}\mathbin{\pm}\textnormal{2.07}$ & $+25.19$\\
\midrule
\multirow{2}{*}{Mean} & NMI & $43.75$ & $+5.29$ & $37.38$ & $+10.75$ & $36.37$ & $+17.68$ & $42.06$ & $+6.33$ & $43.57$ & $+10.96$\\
 & ARI & $36.87$ & $+6.34$ & $29.37$ & $+10.30$ & $30.23$ & $+19.37$ & $33.91$ & $+7.96$ & $34.16$ & $+13.78$\\
\multirow{2}{*}{Gains $>0$} & NMI & \multicolumn{2}{c}{14/16} & \multicolumn{2}{c}{16/16} & \multicolumn{2}{c}{16/16} & \multicolumn{2}{c}{15/16} & \multicolumn{2}{c}{15/16}\\
 & ARI & \multicolumn{2}{c}{15/16} & \multicolumn{2}{c}{15/16} & \multicolumn{2}{c}{16/16} & \multicolumn{2}{c}{13/16} & \multicolumn{2}{c}{15/16}\\
\bottomrule
\end{tabular}%
}
\caption{NMI and ARI gains from one-step BAR+LS.}
\label{tab:ax-transfer-nmi-ari}
\end{table}

The Raw representations show limited class structure under substantial
attribute missingness. In particular, on DBLP, Photo, and ACM, many missing
nodes share identical zero vectors and appear mixed across classes in the
projections; these projection shapes should not themselves be interpreted
as meaningful class structure. Graph clustering methods reorganize the
representation space to varying degrees, producing different class
distributions. SDCN forms locally compact regions on some datasets, but
these regions still contain nodes from different classes. THESAURUS, SSGC,
and PMAGC also exhibit class-related structure with varying degrees of
overlap. VISTA shows relatively clear class groupings, particularly on USPS,
where different classes occupy largely distinct regions. On ACM, the three
classes also exhibit discernible distribution patterns. Class-related
groupings are visible on DBLP as well, while some overlap remains on Cora
and Photo. Overall, these qualitative observations complement the preceding
clustering comparisons, suggesting that VISTA learns node representations
with useful class discrimination despite severe attribute missingness.

\section{Prototype Assignment Diagnostics}
\label{app:prototype-diagnostics}

\begin{figure}[!htb]
    \centering
    \begin{minipage}[t]{0.49\textwidth}
        \centering
        \includegraphics[width=\linewidth]{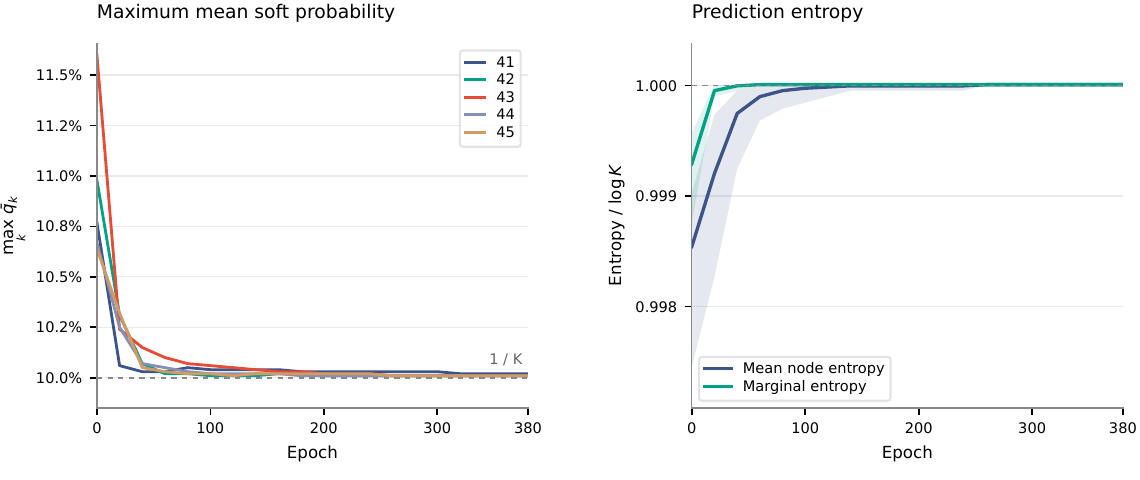}
        \par\vspace{2pt}{\scriptsize (a) USPS}
    \end{minipage}\hfill
    \begin{minipage}[t]{0.49\textwidth}
        \centering
        \includegraphics[width=\linewidth]{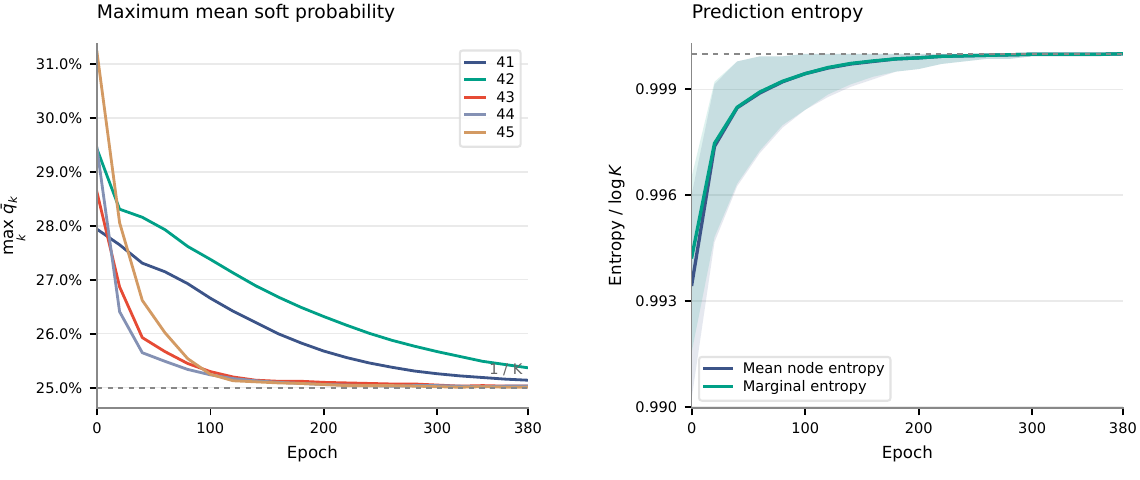}
        \par\vspace{2pt}{\scriptsize (b) UAT}
    \end{minipage}

    \vspace{5pt}
    \begin{minipage}[t]{0.49\textwidth}
        \centering
        \includegraphics[width=\linewidth]{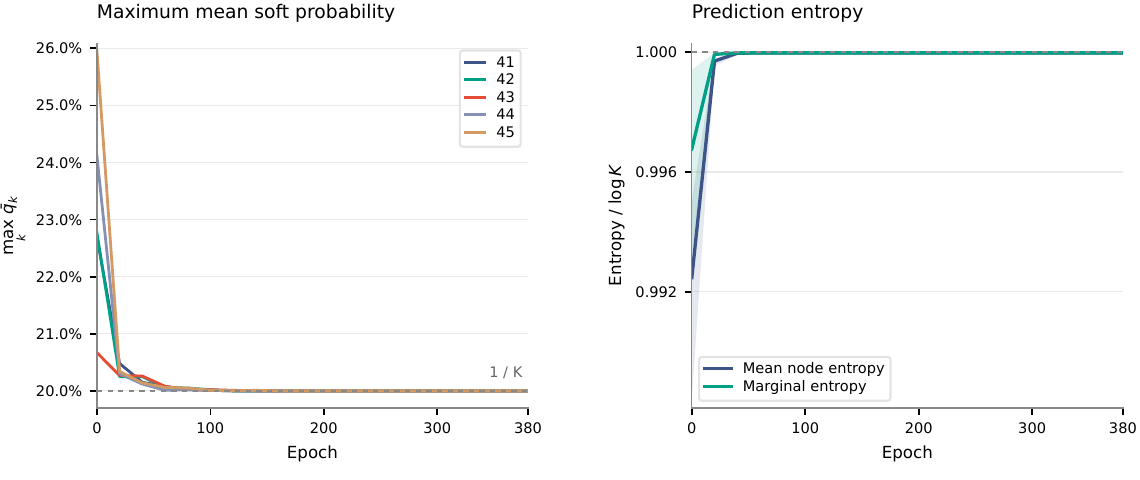}
        \par\vspace{2pt}{\scriptsize (c) Physics}
    \end{minipage}\hfill
    \begin{minipage}[t]{0.49\textwidth}
        \centering
        \includegraphics[width=\linewidth]{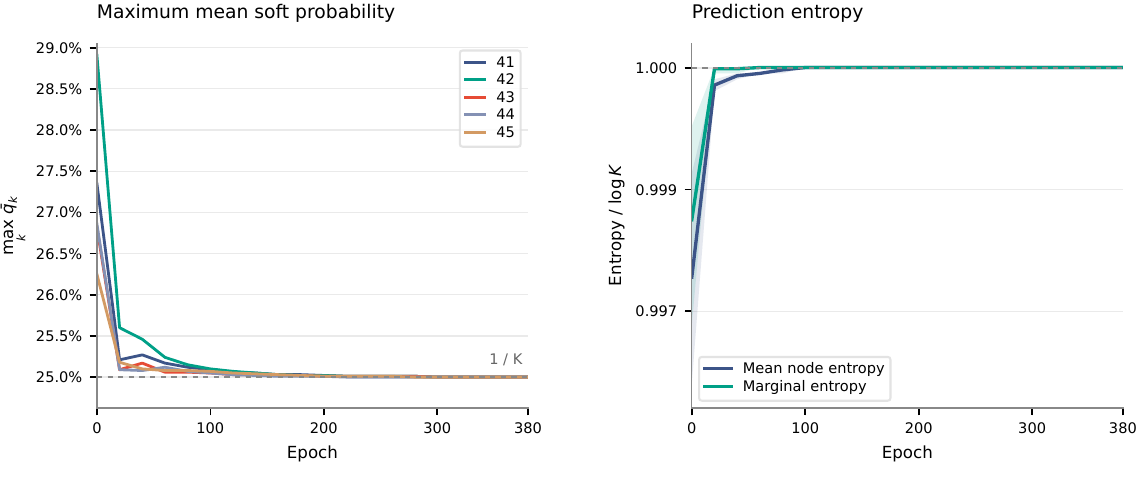}
        \par\vspace{2pt}{\scriptsize (d) DBLP}
    \end{minipage}

    \vspace{5pt}
    \begin{minipage}[t]{0.49\textwidth}
        \centering
        \includegraphics[width=\linewidth]{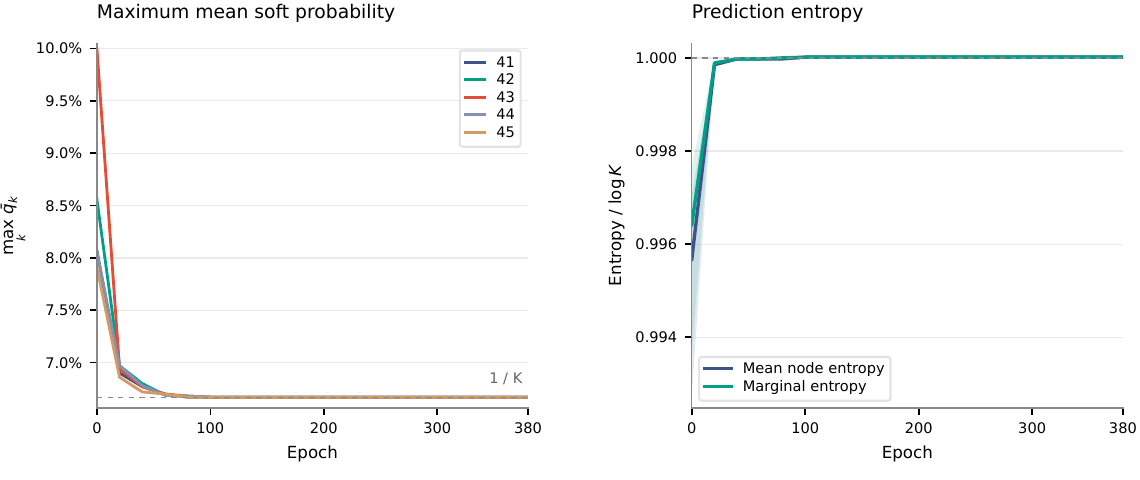}
        \par\vspace{2pt}{\scriptsize (e) CS}
    \end{minipage}\hfill
    \begin{minipage}[t]{0.49\textwidth}
        \centering
        \includegraphics[width=\linewidth]{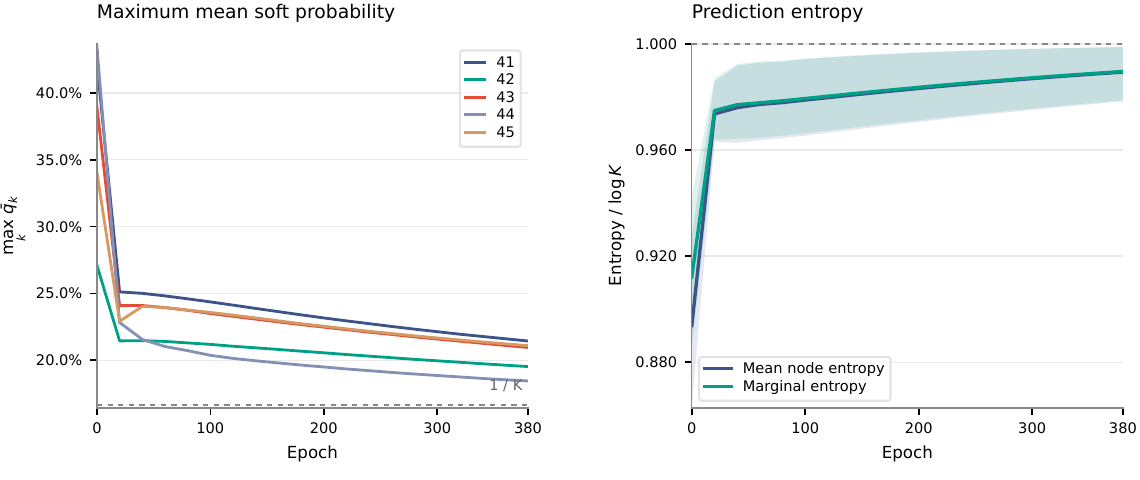}
        \par\vspace{2pt}{\scriptsize (f) CiteSeer}
    \end{minipage}

    \vspace{5pt}
    \begin{minipage}[t]{0.49\textwidth}
        \centering
        \includegraphics[width=\linewidth]{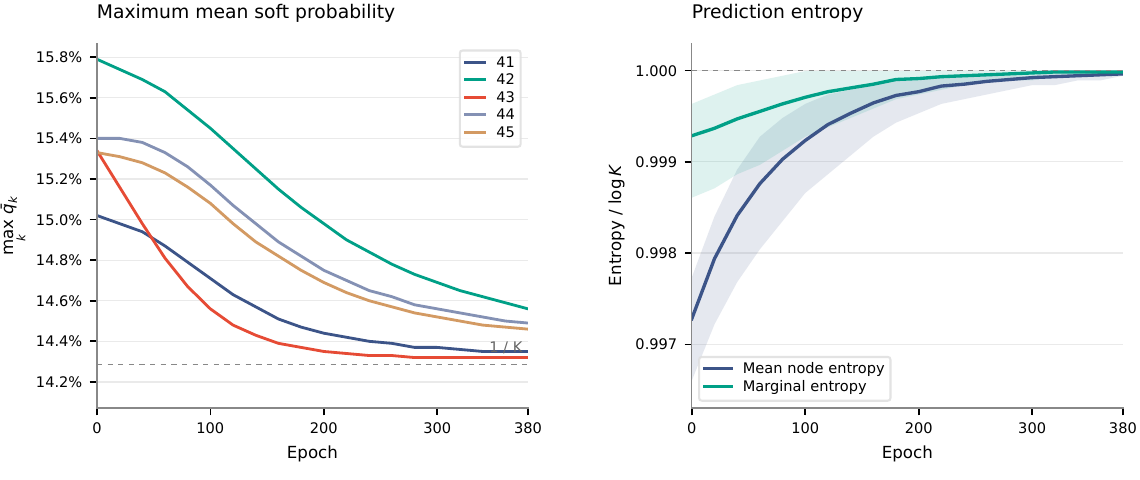}
        \par\vspace{2pt}{\scriptsize (g) Cora}
    \end{minipage}\hfill
    \begin{minipage}[t]{0.49\textwidth}
        \centering
        \includegraphics[width=\linewidth]{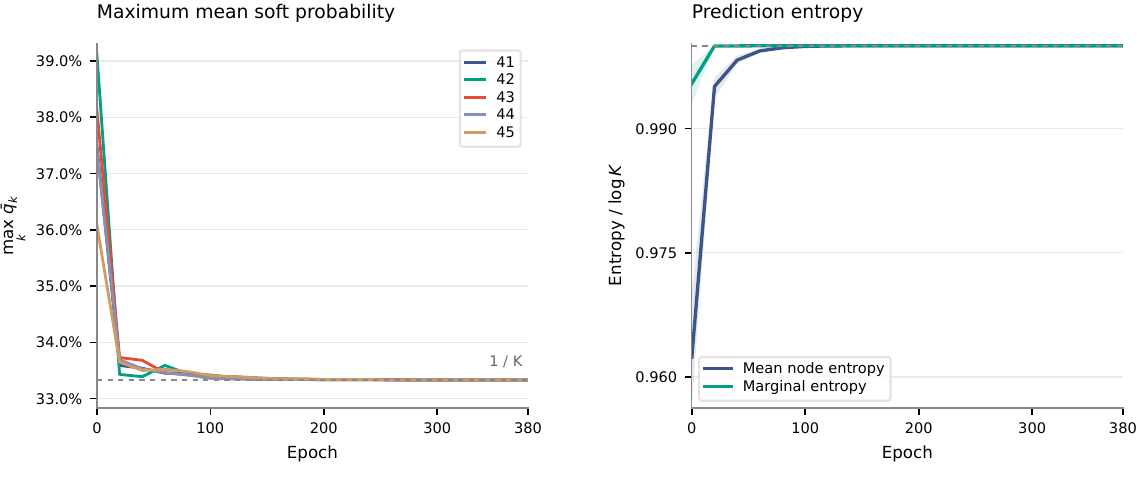}
        \par\vspace{2pt}{\scriptsize (h) ACM}
    \end{minipage}
    \caption{Prototype assignment diagnostics.}
    \vspace{4pt}
    \begin{minipage}{\textwidth}
    \small
    Across most datasets, the maximum mean soft probability remains close to
    $1/K$, while both normalized entropy measures remain close to one. This
    indicates that the prototype-prediction head does not exhibit confident
    collapse onto a single prototype, but instead tends to produce relatively
    balanced soft assignments. This behavior is consistent with the role of
    prototype prediction in VISTA: it serves as an auxiliary cross-view
    consistency constraint for shaping the representation space, rather than
    directly determining the final clustering partition. Final clustering is
    performed by applying KMeans to the fused node embeddings. Thus, even when
    prototype assignments are not highly discriminative, the embedding space
    can still preserve useful clustering structure.
    \end{minipage}
    \label{fig:prototype-diagnostics}
\end{figure}

Figure~\ref{fig:prototype-diagnostics} reports prototype-assignment
diagnostics for eight datasets under 60\% node-wise attribute missingness.
Each dataset is shown by a pair of plots over 400 training epochs and five
random seeds. The left plot shows the maximum mean soft probability
$\max_k\bar q_k$; the dashed line marks the uniform reference $1/K$.
Values close to one would indicate concentration on a single prototype,
whereas values close to $1/K$ indicate that the marginal prototype
probabilities are nearly uniform. The right plot shows the mean node entropy
and marginal entropy, each normalized by $\log K$. High mean node entropy
indicates diffuse predictions for individual nodes, whereas high marginal
entropy indicates balanced average probability across prototypes; the latter
alone does not imply uncertain node-level predictions. Lines in the right
plot show five-seed means, and shaded regions show the min--max range.
These quantities characterize the prototype-prediction head and do not
by themselves establish whether the final clustering embeddings have
collapsed.

\section{Computational Complexity Analysis}
\label{app:complexity}
\small

Let $N$ be the number of nodes, $E$ the number of stored sparse edges after
adding self-loops, $d$ the input attribute dimension, $h$ the encoder width,
$K$ the number of clusters, $S$ the maximum number of bounded recovery steps,
and $L$ the number of smoothing steps.  Let $T$ denote the number of training
epochs and $I$ the number of Lloyd iterations in KMeans.  All graph
operations use sparse--dense multiplication with
$\operatorname{nnz}(\hat{\mathbf A})=E$.

The normalized adjacency construction costs $\mathcal{O}(N+E)$ time and
memory.  Each recovery step costs $\mathcal{O}(Ed+Nd)$, giving
$\mathcal{O}\bigl(S(Ed+Nd)\bigr)$ over at most $S$ steps.  The $L$ smoothing
steps and one additional topology propagation cost
$\mathcal{O}\bigl((L+1)(Ed+Nd)\bigr)$.  Hence, the complete fixed
preprocessing stage has complexity
\[
\mathcal{O}\bigl((S+L+1)(Ed+Nd)+N+E\bigr).
\]

For each training epoch, view construction costs $\mathcal{O}(Nd)$, the
shared encoder costs $\mathcal{O}(Ndh)$, and prototype prediction costs
$\mathcal{O}(NKh)$.  Thus, one epoch costs
$\mathcal{O}(Ndh+NKh)$ and the full training stage costs
$\mathcal{O}\bigl(TN(dh+Kh)\bigr)$.  The prediction loss uses $K$ prototype
scores per node and therefore does not require an $N\times N$ node-pair
matrix.  Fusing the two views costs $\mathcal{O}(Nh)$, while KMeans with $I$
iterations costs $\mathcal{O}(INKh)$.  Ignoring optimizer-state constants,
the total working memory is
\[
\mathcal{O}(E+Nd+Nh+Kh+NK).
\]

For fixed $d$, $h$, $K$, $S$, and $L$, preprocessing is linear in the stored
sparse edges and nodes, and each training epoch is linear in $N$; thus VISTA
retains a scalable computation profile as graph size grows.

\section{Empirical Efficiency Analysis}
\label{app:efficiency}
\small

We further evaluate the practical computational efficiency of VISTA. Using a
fixed random seed of 42, we measure the wall-clock time and peak GPU memory of
different methods on 15 benchmark datasets. EAT with 399 nodes and BAT with
131 nodes are excluded from this efficiency comparison because their
extremely small graph sizes lead to generally low computational costs and
provide limited information for distinguishing how different methods scale
with graph size. Table~\ref{tab:efficiency} reports the wall-clock time and
peak GPU memory for each dataset and method combination.

\setlength{\intextsep}{0pt}
\begin{table}[!t]
\centering
\tiny
\setlength{\tabcolsep}{3pt}
\renewcommand{\arraystretch}{0.25}
\resizebox{\textwidth}{!}{%
\begin{tabular}{llrrrrrrrrr}
\toprule
\multirow{2}{*}{Dataset} & Metric & VISTA & AMGC & MVCG & AMMGC & PMAGC & CGIR & CSAGC & HyperAE & HCN-PAI\\
\midrule
\multirow{2}{*}{UAT} & Time & \textbf{8.5} & 313.7 & 21.6 & 35.1 & 26.7 & 12.8 & 16.2 & 11.6 & 9.2\\*
 & GPU & 1.38 & 1.42 & 4.16 & 1.41 & 1.54 & 1.59 & 1.42 & 2.70 & \textbf{0.86}\\
\specialrule{0.3pt}{1pt}{1pt}
\multirow{2}{*}{Wiki} & Time & 20.9 & 807.5 & 35.2 & 83.8 & 85.0 & 45.2 & 48.9 & \textbf{11.9} & 14.6\\*
 & GPU & 2.96 & 1.50 & 4.00 & 1.74 & 1.83 & 2.08 & 2.51 & 2.54 & \textbf{1.14}\\
\specialrule{0.3pt}{1pt}{1pt}
\multirow{2}{*}{Cora} & Time & 11.6 & 881.1 & 23.7 & 63.6 & 38.5 & 47.9 & 31.8 & \textbf{11.1} & 12.8\\*
 & GPU & 1.51 & 1.37 & 3.32 & 1.60 & 1.56 & 2.00 & 2.05 & 2.09 & \textbf{1.08}\\
\specialrule{0.3pt}{1pt}{1pt}
\multirow{2}{*}{ACM} & Time & \textbf{9.5} & 809.8 & 19.6 & 25.5 & 20.6 & 51.6 & 24.7 & 13.3 & 10.8\\*
 & GPU & 1.78 & 1.48 & 4.29 & 1.70 & 1.71 & 2.01 & 2.35 & 3.03 & \textbf{0.40}\\
\specialrule{0.3pt}{1pt}{1pt}
\multirow{2}{*}{CiteSeer} & Time & 14.7 & 1001.9 & 24.6 & 86.4 & 35.7 & 74.1 & 43.9 & \textbf{13.2} & 14.7\\*
 & GPU & 2.61 & 1.42 & 3.66 & 1.75 & 1.80 & 2.18 & 2.98 & 2.46 & \textbf{1.28}\\
\specialrule{0.3pt}{1pt}{1pt}
\multirow{2}{*}{BlogCatalog} & Time & \textbf{14.8} & 2122.3 & 85.5 & 140.8 & 119.3 & 125.2 & 70.1 & 75.0 & 26.2\\*
 & GPU & \textbf{1.44} & 3.90 & 23.28 & 2.79 & 4.84 & 3.22 & 6.61 & 21.94 & 2.27\\
\specialrule{0.3pt}{1pt}{1pt}
\multirow{2}{*}{Photo} & Time & \textbf{9.6} & 3089.6 & 54.5 & 111.8 & 90.9 & 297.9 & 90.8 & 50.5 & 22.0\\*
 & GPU & \textbf{1.68} & 3.37 & 21.58 & 2.64 & 3.70 & 3.81 & 6.79 & 16.55 & 2.51\\
\specialrule{0.3pt}{1pt}{1pt}
\multirow{2}{*}{USPS} & Time & \textbf{13.6} & 2981.2 & 46.8 & 134.8 & 105.2 & 463.1 & 100.3 & 20.7 & 32.2\\*
 & GPU & 1.87 & \textbf{1.54} & 5.88 & 3.42 & 1.92 & 4.73 & 7.98 & 3.84 & 3.47\\
\specialrule{0.3pt}{1pt}{1pt}
\multirow{2}{*}{HHAR} & Time & \textbf{9.5} & 3289.1 & 41.3 & 125.8 & 66.0 & 515.3 & 97.5 & 21.0 & 26.1\\*
 & GPU & 1.78 & \textbf{1.69} & 6.93 & 3.94 & 2.03 & 5.05 & 9.59 & 3.80 & 4.14\\
\specialrule{0.3pt}{1pt}{1pt}
\multirow{2}{*}{Computers} & Time & \textbf{15.9} & 4961.4 & 492.9 & 213.9 & 170.5 & 1032.7 & 178.8 & 368.1 & 41.8\\*
 & GPU & \textbf{3.04} & 4.91 & 23.24 & 5.26 & 5.48 & 8.69 & 17.42 & 23.43 & 6.10\\
\specialrule{0.3pt}{1pt}{1pt}
\multirow{2}{*}{DBLP} & Time & \textbf{14.8} & 7045.8 & 71.7 & 120.9 & 66.0 & 1552.5 & 272.8 & 42.4 & 43.6\\*
 & GPU & \textbf{2.52} & 2.67 & 15.37 & 8.20 & 3.06 & 11.43 & 23.34 & 9.16 & 8.98\\
\specialrule{0.3pt}{1pt}{1pt}
\multirow{2}{*}{CS} & Time & \textbf{22.2} & 7172.0 & 124.0 & 273.7 & 219.0 & 1780.6 & 961.3 & 60.6 & 72.9\\*
 & GPU & \textbf{1.58} & 3.43 & 22.21 & 11.82 & 6.49 & 13.52 & 23.42 & 16.83 & 12.85\\
\specialrule{0.3pt}{1pt}{1pt}
\multirow{2}{*}{PubMed} & Time & \textbf{8.5} & 2801.2 & 74.0 & 88.8 & 50.8 & 2196.9 & 535.0 & 37.8 & 49.2\\*
 & GPU & \textbf{2.03} & 2.71 & 13.60 & 10.45 & 2.67 & 13.58 & 23.35 & 9.11 & 11.95\\
\specialrule{0.3pt}{1pt}{1pt}
\multirow{2}{*}{CoraFull} & Time & \textbf{51.9} & 7883.1 & 364.2 & 1665.1 & 1268.3 & 2285.6 & 2152.1 & 119.8 & 184.3\\*
 & GPU & \textbf{2.89} & 6.46 & 23.26 & 14.45 & 7.62 & 20.04 & 23.41 & 16.25 & 15.52\\
\specialrule{0.3pt}{1pt}{1pt}
\multirow{2}{*}{Physics} & Time & \textbf{28.5} & 11067.9 & 9039.6 & 933.1 & 119.8 & 9243.4 & \multicolumn{1}{c}{\multirow{2}{*}{\textsc{OOM}}} & 5211.4 & 1571.6\\*
 & GPU & \textbf{2.70} & 9.04 & 23.36 & 23.18 & 12.65 & 23.22 &  & 23.43 & 23.38\\
\specialrule{0.3pt}{1pt}{1pt}
\bottomrule
\end{tabular}
}%
\caption{Wall-clock time and peak GPU memory on 15 benchmark datasets.}
\label{tab:efficiency}
\end{table}

\begin{figure}[!htb]
\centering
\setlength{\abovecaptionskip}{4pt}
\includegraphics[width=0.98\textwidth]{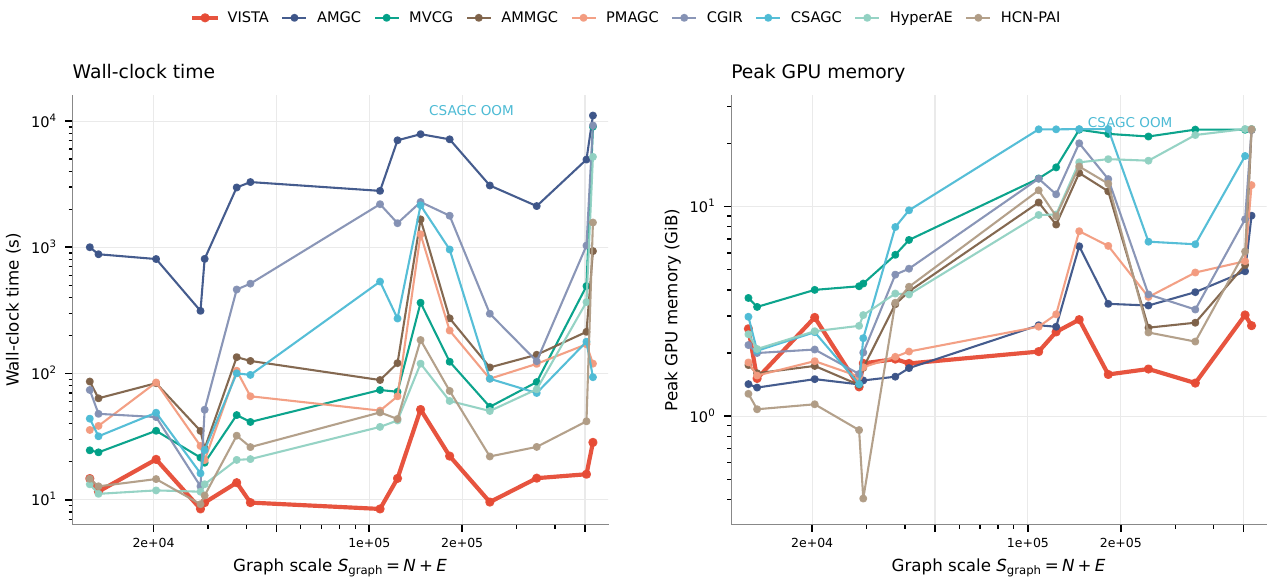}
\caption{Runtime and memory scaling with graph size.}
\label{fig:efficiency-scaling}
\end{figure}

Table~\ref{tab:efficiency} shows that VISTA maintains low computational costs
across datasets of different scales. Its running time remains relatively low,
while its peak GPU memory usage is also stable. In contrast, as the dataset
size increases, the running time of several baseline methods grows
substantially and reaches hundreds or even thousands of seconds. Some methods
also require considerably more GPU memory and even encounter OOM. These
efficiency differences become particularly evident on larger datasets such as
CoraFull and Physics. Overall, VISTA maintains low running time while avoiding
high memory overhead, demonstrating favorable practical computational
efficiency.

To further examine how the efficiency of different methods changes with graph
scale, Figure~\ref{fig:efficiency-scaling} reorganizes the above measurements
according to the joint graph scale $S_{\mathrm{graph}}=N+E$. It presents
wall-clock time and peak GPU memory on log--log axes. On smaller graphs, the
computational costs of different methods are relatively comparable. As graph
scale increases, however, the running time and memory requirements of most
baselines grow substantially, whereas VISTA exhibits a much flatter growth
trend. This observation is consistent with the preceding complexity analysis.

VISTA mainly relies on sparse graph propagation and a lightweight shared
encoder, while avoiding dense node-pair construction during representation
learning. Therefore, VISTA not only achieves low practical computational
costs but also exhibits favorable scalability.

\clearpage
{
\section{Results without Label-Based Checkpoint Selection}
\label{app:final-epoch}

In the main experiments, VISTA and the iterative baselines report the
evaluation selected with the ground-truth labels, a common practice in deep
graph clustering~\citep{tu2021dfcn,liu2022dcrn,hsan2023,liu2023dinknet,dgac2025,ragc2025,coco2026}.
To remove label information from model selection entirely,
Table~\ref{tab:final-epoch} adopts a stricter protocol on the 17 datasets and
compares VISTA with two baselines from each method family. Every iterative
method is evaluated directly at the final epoch of its training schedule (the
400th epoch for VISTA), with no checkpoint selection of any kind, not even by
training loss. Without checkpoint selection, the scores of all iterative
methods, including VISTA, are lower than those in the main tables, yet VISTA
retains its advantage, achieving the highest ACC on 14 of the 17 datasets, the
highest NMI on 16, and the highest ARI on 15.
}

\begin{table}[!htbp]
\centering
\scriptsize
\setlength{\tabcolsep}{2.2pt}
\renewcommand{\arraystretch}{0.92}
\resizebox{\textwidth}{!}{%
\begin{tabular}{llccccccccc}
\toprule
Dataset & Metric & MVCG & HCN-PAI & THESAURUS & CoCo & Dink-Net & SAGSC & PCFI & AMER & VISTA\\
\midrule
\multirow{4}{*}{Cora} & ACC & $\textnormal{57.97}\mathbin{\pm}\textnormal{6.71}$ & $\underline{\textnormal{59.66}\mathbin{\pm}\textnormal{3.02}}$ & $\textnormal{58.15}\mathbin{\pm}\textnormal{4.68}$ & $\textnormal{46.64}\mathbin{\pm}\textnormal{8.41}$ & $\textnormal{43.20}\mathbin{\pm}\textnormal{9.70}$ & $\textnormal{54.70}\mathbin{\pm}\textnormal{1.78}$ & $\textnormal{48.03}\mathbin{\pm}\textnormal{3.33}$ & $\textnormal{55.50}\mathbin{\pm}\textnormal{5.00}$ & $\textbf{60.50}\mathbin{\pm}\textbf{5.84}$\\*
 & F1 & $\textnormal{54.55}\mathbin{\pm}\textnormal{7.26}$ & $\textbf{57.97}\mathbin{\pm}\textbf{3.49}$ & $\textnormal{54.88}\mathbin{\pm}\textnormal{6.69}$ & $\textnormal{32.85}\mathbin{\pm}\textnormal{10.04}$ & $\textnormal{42.94}\mathbin{\pm}\textnormal{9.02}$ & $\textnormal{53.82}\mathbin{\pm}\textnormal{3.21}$ & $\textnormal{36.29}\mathbin{\pm}\textnormal{4.28}$ & $\textnormal{53.65}\mathbin{\pm}\textnormal{2.54}$ & $\underline{\textnormal{56.31}\mathbin{\pm}\textnormal{8.80}}$\\*
 & NMI & $\textnormal{41.94}\mathbin{\pm}\textnormal{3.46}$ & $\textnormal{42.41}\mathbin{\pm}\textnormal{2.51}$ & $\underline{\textnormal{44.63}\mathbin{\pm}\textnormal{3.34}}$ & $\textnormal{26.30}\mathbin{\pm}\textnormal{9.30}$ & $\textnormal{24.68}\mathbin{\pm}\textnormal{7.21}$ & $\textnormal{38.09}\mathbin{\pm}\textnormal{2.25}$ & $\textnormal{32.62}\mathbin{\pm}\textnormal{2.18}$ & $\textnormal{39.53}\mathbin{\pm}\textnormal{4.36}$ & $\textbf{47.39}\mathbin{\pm}\textbf{4.09}$\\
\bottomrule
\end{tabular}
}%
\caption{Clustering results without label-based checkpoint selection.}
\label{tab:final-epoch}
\end{table}

{
\section{Complete Front-End Pipelines with Downstream Clustering Methods}
\label{app:frontend-pipelines}

CMV-ND~\citep{hu2025cmvnd} and DTRGC~\citep{hu2025dtrgc} are designed as
front-ends whose output is passed to a separate clustering method. To evaluate
them as complete pipelines, we combine each front-end with four downstream
methods from different families: PMAGC, Dink-Net, GGD, and SDCN. Following the
original papers, both front-ends recover the missing attributes from the raw
features and build multi-hop neighborhood views, and each downstream method
keeps its main-experiment settings under the same missing masks and seeds. As
Table~\ref{tab:frontend-pipelines} shows, VISTA outperforms every pipeline on
all four metrics on 16 of the 17 datasets, and no single downstream method
consistently produces the strongest pipeline. The advantage of VISTA therefore
does not depend on the choice of downstream method, and pairing a dedicated
recovery front-end with a heavier learner does not close the gap.
}

\begin{table}[!htbp]
\centering
\scriptsize
\setlength{\tabcolsep}{2.2pt}
\renewcommand{\arraystretch}{0.92}
\resizebox{\textwidth}{!}{%
\begin{tabular}{llccccccccc}
\toprule
 & & \multicolumn{4}{c}{CMV-ND front-end} & \multicolumn{4}{c}{DTRGC front-end} & \\
\cmidrule(lr){3-6}\cmidrule(lr){7-10}
Dataset & Metric & PMAGC & Dink-Net & GGD & SDCN & PMAGC & Dink-Net & GGD & SDCN & VISTA\\
\midrule
\multirow{4}{*}{Cora} & ACC & $\underline{\textnormal{67.67}\mathbin{\pm}\textnormal{3.66}}$ & $\textnormal{58.60}\mathbin{\pm}\textnormal{2.15}$ & $\textnormal{35.03}\mathbin{\pm}\textnormal{5.26}$ & $\textnormal{56.50}\mathbin{\pm}\textnormal{3.84}$ & $\textnormal{67.13}\mathbin{\pm}\textnormal{2.04}$ & $\textnormal{56.84}\mathbin{\pm}\textnormal{2.68}$ & $\textnormal{34.37}\mathbin{\pm}\textnormal{2.76}$ & $\textnormal{53.83}\mathbin{\pm}\textnormal{7.04}$ & $\textbf{72.70}\mathbin{\pm}\textbf{1.65}$\\*
 & F1 & $\textnormal{66.29}\mathbin{\pm}\textnormal{2.78}$ & $\textnormal{58.90}\mathbin{\pm}\textnormal{1.06}$ & $\textnormal{19.51}\mathbin{\pm}\textnormal{4.77}$ & $\textnormal{47.37}\mathbin{\pm}\textnormal{1.78}$ & $\underline{\textnormal{66.34}\mathbin{\pm}\textnormal{1.99}}$ & $\textnormal{58.47}\mathbin{\pm}\textnormal{1.96}$ & $\textnormal{17.12}\mathbin{\pm}\textnormal{3.47}$ & $\textnormal{43.73}\mathbin{\pm}\textnormal{7.37}$ & $\textbf{70.23}\mathbin{\pm}\textbf{1.70}$\\*
 & NMI & $\textnormal{49.02}\mathbin{\pm}\textnormal{2.79}$ & $\textnormal{41.43}\mathbin{\pm}\textnormal{0.98}$ & $\textnormal{14.38}\mathbin{\pm}\textnormal{3.98}$ & $\textnormal{41.72}\mathbin{\pm}\textnormal{2.38}$ & $\underline{\textnormal{49.13}\mathbin{\pm}\textnormal{1.41}}$ & $\textnormal{41.07}\mathbin{\pm}\textnormal{1.14}$ & $\textnormal{11.24}\mathbin{\pm}\textnormal{5.68}$ & $\textnormal{35.00}\mathbin{\pm}\textnormal{6.65}$ & $\textbf{54.97}\mathbin{\pm}\textbf{1.96}$\\
\bottomrule
\end{tabular}
}%
\caption{Complete CMV-ND and DTRGC pipelines.}
\label{tab:frontend-pipelines}
\end{table}

{
\section{Pseudocode of VISTA}
\label{app:algorithm}

\begin{algorithm}[H]
\caption{VISTA}
\label{alg:vista}
\begin{algorithmic}[1]
\Require adjacency $\mathbf A$; observed attributes $\mathbf X^{\mathrm{obs}}$ on
  node set $\mathcal O$; clusters $K$; recovery/smoothing steps $S$, $L$;
  dropout rate $\rho$; topology weight $\beta$; temperature $\tau$; epochs $E$
\Ensure cluster assignments $\hat y_1,\ldots,\hat y_N$
\State $\hat{\mathbf A}\gets\mathbf D^{-1/2}(\mathbf A+\mathbf I)\mathbf D^{-1/2}$;
  compute $d_{\mathcal G}(i,\mathcal O)$ for every node by breadth-first search from $\mathcal O$
\State $\mathbf X^{(0)}\gets\mathbf X^{\mathrm{obs}}$
\For{$s=1,\ldots,S$}
  \State $\mathbf X^{(s)}\gets(\mathbf I-\mathbf M^{(s)})\mathbf X^{(s-1)}
    +\mathbf M^{(s)}\hat{\mathbf A}\mathbf X^{(s-1)}$
\EndFor
\State $\bar{\mathbf X}\gets\mathbf X^{(S)}$
\State $\mathbf H\gets\hat{\mathbf A}^{L}\bar{\mathbf X}$;\quad
  $\mathbf T\gets\hat{\mathbf A}\mathbf H$
\State initialize $\mathbf W$, $\mathbf b$, and $\mathbf P$
\For{$e=1,\ldots,E$}
  \State $\widetilde{\mathbf H}\gets(1-\beta)\,\mathcal D_{\rho}(\mathbf H)+\beta\,\mathbf T$
  \State $\mathbf z_i\gets\mathbf W\mathbf h_i+\mathbf b$,\quad
    $\widetilde{\mathbf z}_i\gets\mathbf W\widetilde{\mathbf h}_i+\mathbf b$ for every node $i$
  \State $\mathbf q_i\gets\operatorname{softmax}(\mathbf P\mathbf z_i/\tau)$,\quad
    $\widetilde{\mathbf q}_i\gets\operatorname{softmax}(\mathbf P\widetilde{\mathbf z}_i/\tau)$
  \State update $\mathbf W$, $\mathbf b$, $\mathbf P$ with one Adam step on
    $\mathcal L_{\mathrm{VISTA}}$, Eq.~(\ref{eq:vista-loss})
\EndFor
\State $\widetilde{\mathbf H}\gets(1-\beta)\,\mathbf H+\beta\,\mathbf T$
\State $\mathbf Z^{\star}\gets\tfrac12(\mathbf Z+\widetilde{\mathbf Z})$
\State $\hat y\gets\operatorname{KMeans}(\mathbf Z^{\star},K)$
\end{algorithmic}
\end{algorithm}
}

{
\section{Stage-wise Clustering Quality}
\label{app:stagewise}

To identify which stage of VISTA produces the clustering structure, we cluster
the representation after each stage with the same KMeans routine on the 17
datasets: the recovered attributes $\bar{\mathbf X}$, the smoothed
representation $\mathbf H$, and the fused embedding $\mathbf Z^{\star}$ of the
full model. Besides the four label-based metrics, we report two label-free
measures of cluster structure in the representation, the cosine silhouette
coefficient (higher is better) and the Davies--Bouldin index (DBI, lower is
better). Table~\ref{tab:stagewise} lists the results.

The cross-view prototype objective produces the largest gain. Moving from
$\mathbf H$ to $\mathbf Z^{\star}$ improves ACC and Macro-F1 on every dataset
and NMI and ARI on all but one, and it also improves the silhouette
coefficient and DBI on most datasets. Smoothing alone can produce compact
clusters that do not follow the classes: on EAT, BAT, and UAT, $\mathbf H$
attains a high silhouette coefficient but a lower ACC than the recovered
attributes, because repeated propagation contracts the nodes into a few tight
groups. Prototype learning restores the class structure on these graphs
while keeping the clusters well separated. The prototype objective therefore
shapes the embedding toward class-consistent clusters rather than toward
compactness alone.

\begin{table}[!htbp]
\centering
\scriptsize
\setlength{\tabcolsep}{4pt}
\renewcommand{\arraystretch}{0.92}
\begin{tabular}{llcccccc}
\toprule
Dataset & Stage & ACC & NMI & ARI & F1 & Silhouette$\uparrow$ & DBI$\downarrow$\\
\midrule
\multirow{3}{*}{Cora} & Recovery ($\bar{\mathbf X}$) & 37.28 & 17.05 & 11.05 & 36.98 & 0.122 & 8.574\\*
 & + Smoothing ($\mathbf H$) & 63.49 & 47.86 & 40.31 & 60.65 & 0.159 & 3.330\\*
 & VISTA ($\mathbf Z^{\star}$) & \textbf{72.70} & \textbf{54.97} & \textbf{50.98} & \textbf{70.23} & \textbf{0.179} & \textbf{3.015}\\
\midrule
\multirow{3}{*}{CiteSeer} & Recovery ($\bar{\mathbf X}$) & 53.37 & 26.35 & 24.34 & 49.27 & 0.021 & 7.284\\*
 & + Smoothing ($\mathbf H$) & 57.87 & 32.27 & 30.86 & 52.24 & 0.059 & 4.870\\*
 & VISTA ($\mathbf Z^{\star}$) & \textbf{65.37} & \textbf{37.67} & \textbf{39.69} & \textbf{60.22} & \textbf{0.108} & \textbf{3.178}\\
\midrule
\multirow{3}{*}{DBLP} & Recovery ($\bar{\mathbf X}$) & 39.93 & 7.24 & 2.42 & 34.32 & 0.106 & 5.507\\*
 & + Smoothing ($\mathbf H$) & 62.80 & 35.86 & 36.61 & 55.94 & \textbf{0.204} & \textbf{2.674}\\*
 & VISTA ($\mathbf Z^{\star}$) & \textbf{78.26} & \textbf{47.03} & \textbf{52.06} & \textbf{73.95} & 0.183 & 2.918\\
\midrule
\multirow{3}{*}{PubMed} & Recovery ($\bar{\mathbf X}$) & 54.02 & 15.83 & 13.08 & 53.76 & 0.038 & 5.130\\*
 & + Smoothing ($\mathbf H$) & 70.66 & \textbf{32.51} & \textbf{33.18} & \textbf{69.86} & \textbf{0.486} & \textbf{1.382}\\*
 & VISTA ($\mathbf Z^{\star}$) & \textbf{70.70} & 32.29 & 33.10 & \textbf{69.86} & 0.459 & 1.467\\
\midrule
\multirow{3}{*}{Photo} & Recovery ($\bar{\mathbf X}$) & 62.82 & 51.91 & 39.25 & 60.15 & 0.002 & 4.316\\*
 & + Smoothing ($\mathbf H$) & 69.36 & 63.03 & 50.59 & 60.53 & 0.227 & 1.586\\*
 & VISTA ($\mathbf Z^{\star}$) & \textbf{78.61} & \textbf{71.40} & \textbf{61.47} & \textbf{73.56} & \textbf{0.296} & \textbf{1.524}\\
\midrule
\multirow{3}{*}{BlogCatalog} & Recovery ($\bar{\mathbf X}$) & 28.86 & 13.42 & 4.91 & 28.04 & 0.202 & 4.047\\*
 & + Smoothing ($\mathbf H$) & 55.66 & 29.86 & 28.18 & 53.64 & 0.119 & 3.326\\*
 & VISTA ($\mathbf Z^{\star}$) & \textbf{62.49} & \textbf{38.02} & \textbf{33.19} & \textbf{60.10} & \textbf{0.222} & \textbf{2.381}\\
\midrule
\multirow{3}{*}{USPS} & Recovery ($\bar{\mathbf X}$) & 55.19 & 49.85 & 33.93 & 53.89 & 0.192 & 2.293\\*
 & + Smoothing ($\mathbf H$) & 78.18 & 80.66 & 74.11 & 75.38 & 0.708 & 0.750\\*
 & VISTA ($\mathbf Z^{\star}$) & \textbf{91.81} & \textbf{83.68} & \textbf{84.42} & \textbf{91.13} & \textbf{0.735} & \textbf{0.721}\\
\midrule
\multirow{3}{*}{HHAR} & Recovery ($\bar{\mathbf X}$) & 55.77 & 53.71 & 39.61 & 53.84 & 0.097 & 2.114\\*
 & + Smoothing ($\mathbf H$) & 59.24 & 66.62 & 49.82 & 53.45 & \textbf{0.576} & \textbf{0.941}\\*
 & VISTA ($\mathbf Z^{\star}$) & \textbf{79.70} & \textbf{74.91} & \textbf{66.32} & \textbf{78.91} & 0.502 & 1.252\\
\midrule
\multirow{3}{*}{EAT} & Recovery ($\bar{\mathbf X}$) & 38.90 & 8.21 & 6.45 & 36.56 & 0.073 & 4.162\\*
 & + Smoothing ($\mathbf H$) & 29.02 & 4.32 & 0.48 & 18.99 & \textbf{0.882} & \textbf{0.416}\\*
 & VISTA ($\mathbf Z^{\star}$) & \textbf{58.25} & \textbf{34.38} & \textbf{27.83} & \textbf{58.42} & 0.626 & 0.614\\
\midrule
\multirow{3}{*}{BAT} & Recovery ($\bar{\mathbf X}$) & 41.68 & 12.73 & 8.56 & 40.90 & 0.112 & 3.074\\*
 & + Smoothing ($\mathbf H$) & 39.08 & 11.52 & 7.44 & 33.05 & 0.597 & \textbf{0.599}\\*
 & VISTA ($\mathbf Z^{\star}$) & \textbf{80.61} & \textbf{56.77} & \textbf{55.76} & \textbf{80.65} & \textbf{0.674} & 0.634\\
\midrule
\multirow{3}{*}{CoraFull} & Recovery ($\bar{\mathbf X}$) & 32.64 & 44.55 & 19.24 & 27.39 & 0.080 & 4.183\\*
 & + Smoothing ($\mathbf H$) & 39.76 & 54.05 & 28.04 & 31.94 & 0.234 & 2.293\\*
 & VISTA ($\mathbf Z^{\star}$) & \textbf{42.42} & \textbf{54.48} & \textbf{29.47} & \textbf{33.62} & \textbf{0.264} & \textbf{1.957}\\
\midrule
\multirow{3}{*}{Computers} & Recovery ($\bar{\mathbf X}$) & 34.53 & 26.70 & 14.02 & 21.16 & -0.049 & 4.783\\*
 & + Smoothing ($\mathbf H$) & 54.21 & 48.61 & 35.44 & 40.62 & 0.294 & 1.759\\*
 & VISTA ($\mathbf Z^{\star}$) & \textbf{64.02} & \textbf{54.07} & \textbf{45.07} & \textbf{53.62} & \textbf{0.372} & \textbf{1.642}\\
\midrule
\multirow{3}{*}{CS} & Recovery ($\bar{\mathbf X}$) & 52.11 & 55.64 & 33.49 & 49.07 & 0.152 & 2.963\\*
 & + Smoothing ($\mathbf H$) & 62.91 & 68.74 & 53.37 & 54.52 & 0.311 & 2.084\\*
 & VISTA ($\mathbf Z^{\star}$) & \textbf{81.54} & \textbf{75.34} & \textbf{76.52} & \textbf{74.36} & \textbf{0.445} & \textbf{1.559}\\
\midrule
\multirow{3}{*}{Physics} & Recovery ($\bar{\mathbf X}$) & 48.24 & 36.19 & 21.84 & 45.61 & 0.129 & 3.798\\*
 & + Smoothing ($\mathbf H$) & 74.15 & 64.25 & 62.03 & 65.39 & 0.564 & 1.178\\*
 & VISTA ($\mathbf Z^{\star}$) & \textbf{92.31} & \textbf{76.06} & \textbf{85.32} & \textbf{89.37} & \textbf{0.713} & \textbf{0.915}\\
\midrule
\multirow{3}{*}{Wiki} & Recovery ($\bar{\mathbf X}$) & 41.40 & 37.64 & 21.07 & 34.73 & 0.115 & 3.677\\*
 & + Smoothing ($\mathbf H$) & 48.32 & 43.61 & 27.18 & 38.36 & 0.214 & 2.550\\*
 & VISTA ($\mathbf Z^{\star}$) & \textbf{52.68} & \textbf{47.22} & \textbf{31.11} & \textbf{42.97} & \textbf{0.235} & \textbf{2.527}\\
\midrule
\multirow{3}{*}{UAT} & Recovery ($\bar{\mathbf X}$) & 43.31 & 11.77 & 11.00 & 39.27 & 0.112 & 3.748\\*
 & + Smoothing ($\mathbf H$) & 38.34 & 9.37 & 6.01 & 30.76 & \textbf{0.695} & 1.077\\*
 & VISTA ($\mathbf Z^{\star}$) & \textbf{54.69} & \textbf{25.92} & \textbf{24.03} & \textbf{52.56} & 0.380 & \textbf{0.920}\\
\midrule
\multirow{3}{*}{ACM} & Recovery ($\bar{\mathbf X}$) & 78.92 & 45.34 & 46.51 & 79.15 & 0.019 & 8.352\\*
 & + Smoothing ($\mathbf H$) & 80.56 & 48.16 & 50.36 & 80.68 & 0.047 & 5.532\\*
 & VISTA ($\mathbf Z^{\star}$) & \textbf{82.84} & \textbf{50.84} & \textbf{55.32} & \textbf{82.69} & \textbf{0.094} & \textbf{5.119}\\
\midrule
\multirow{3}{*}{Average} & Recovery ($\bar{\mathbf X}$) & 47.00 & 30.24 & 20.63 & 43.77 & 0.090 & 4.589\\*
 & + Smoothing ($\mathbf H$) & 57.86 & 43.61 & 36.12 & 51.53 & 0.375 & 2.138\\*
 & VISTA ($\mathbf Z^{\star}$) & \textbf{71.12} & \textbf{53.83} & \textbf{50.10} & \textbf{67.42} & \textbf{0.382} & \textbf{1.903}\\
\bottomrule
\end{tabular}
\caption{Clustering quality after each stage of VISTA.}
\label{tab:stagewise}
\end{table}
}

\clearpage
{
\section{Results on Heterophilic Graphs}
\label{app:heterophily}

To evaluate VISTA beyond the homophily range of the benchmark, we add six
strongly heterophilic graphs (Table~\ref{tab:heterophily-stats}):
Roman-empire~\citep{platonov2023critical}, the WebKB graphs Texas, Cornell, and
Wisconsin~\citep{pei2020geomgcn}, and the Wikipedia graphs Chameleon and
Squirrel~\citep{rozemberczki2021multiscale}. On most edges of these graphs, the
two endpoints belong to different classes. As Table~\ref{tab:heterophily}
shows, VISTA remains the strongest method on these graphs and achieves the
highest average score on all four metrics. Since the smoothing depth is a
hyperparameter, VISTA can switch off neighborhood aggregation when neighbors
carry little class information, so its effectiveness does not depend on
homophily.
}

\begin{table}[!htbp]
\vspace{8pt}
\centering
\small
\begin{tabular}{lrrrrrr}
\toprule
Dataset & Nodes & Edges & Features & Classes & Majority class (\%) & $h$\\
\midrule
Roman-empire & 22,662 & 32,927 & 300 & 18 & 14.0 & 0.05\\
Texas & 183 & 279 & 1,703 & 5 & 55.2 & 0.06\\
Cornell & 183 & 277 & 1,703 & 5 & 44.8 & 0.12\\
Wisconsin & 251 & 450 & 1,703 & 5 & 47.0 & 0.18\\
Squirrel & 5,201 & 198,353 & 2,089 & 5 & 20.0 & 0.22\\
Chameleon & 2,277 & 31,371 & 2,325 & 5 & 22.9 & 0.23\\
\bottomrule
\end{tabular}
\caption{Statistics of the heterophilic datasets. $h$ is the edge homophily ratio.}
\label{tab:heterophily-stats}

\vspace{12pt}
\scriptsize
\setlength{\tabcolsep}{2.2pt}
\renewcommand{\arraystretch}{0.92}
\resizebox{\textwidth}{!}{%
\begin{tabular}{llcccccccc}
\toprule
Dataset & Metric & PMAGC & AMMGC & CoCo & S3GC & Dink-Net & PCFI & SVGA & VISTA\\
\midrule
\multirow{4}{*}{\shortstack[l]{Roman-empire\\($h$=0.05)}} & ACC & $\textnormal{13.96}\mathbin{\pm}\textnormal{0.10}$ & $\textnormal{13.26}\mathbin{\pm}\textnormal{0.65}$ & $\textnormal{18.80}\mathbin{\pm}\textnormal{0.42}$ & $\textnormal{13.17}\mathbin{\pm}\textnormal{0.20}$ & $\textnormal{15.38}\mathbin{\pm}\textnormal{0.72}$ & $\textnormal{17.69}\mathbin{\pm}\textnormal{0.33}$ & $\underline{\textnormal{20.63}\mathbin{\pm}\textnormal{0.28}}$ & $\textbf{23.29}\mathbin{\pm}\textbf{0.33}$\\*
 & F1 & $\textnormal{11.16}\mathbin{\pm}\textnormal{0.30}$ & $\textnormal{8.67}\mathbin{\pm}\textnormal{1.24}$ & $\textnormal{14.37}\mathbin{\pm}\textnormal{1.43}$ & $\textnormal{10.70}\mathbin{\pm}\textnormal{0.14}$ & $\textnormal{12.09}\mathbin{\pm}\textnormal{0.55}$ & $\textnormal{12.72}\mathbin{\pm}\textnormal{2.44}$ & $\underline{\textnormal{17.64}\mathbin{\pm}\textnormal{0.49}}$ & $\textbf{18.20}\mathbin{\pm}\textbf{1.11}$\\*
 & NMI & $\textnormal{4.95}\mathbin{\pm}\textnormal{0.39}$ & $\textnormal{2.59}\mathbin{\pm}\textnormal{0.38}$ & $\textnormal{10.01}\mathbin{\pm}\textnormal{0.76}$ & $\textnormal{4.13}\mathbin{\pm}\textnormal{0.20}$ & $\textnormal{6.99}\mathbin{\pm}\textnormal{0.18}$ & $\textnormal{8.68}\mathbin{\pm}\textnormal{1.23}$ & $\textbf{18.52}\mathbin{\pm}\textbf{0.76}$ & $\underline{\textnormal{17.49}\mathbin{\pm}\textnormal{0.52}}$\\*
 & ARI & $\textnormal{1.95}\mathbin{\pm}\textnormal{0.16}$ & $\textnormal{1.03}\mathbin{\pm}\textnormal{0.40}$ & $\textnormal{1.78}\mathbin{\pm}\textnormal{0.36}$ & $\textnormal{1.60}\mathbin{\pm}\textnormal{0.10}$ & $\textnormal{1.64}\mathbin{\pm}\textnormal{0.33}$ & $\underline{\textnormal{3.28}\mathbin{\pm}\textnormal{1.01}}$ & $\textnormal{1.77}\mathbin{\pm}\textnormal{0.93}$ & $\textbf{3.41}\mathbin{\pm}\textbf{0.18}$\\
\midrule
\multirow{4}{*}{\shortstack[l]{Texas\\($h$=0.06)}} & ACC & $\textnormal{41.75}\mathbin{\pm}\textnormal{5.50}$ & $\textnormal{40.00}\mathbin{\pm}\textnormal{7.24}$ & $\textnormal{38.47}\mathbin{\pm}\textnormal{2.07}$ & $\textnormal{38.58}\mathbin{\pm}\textnormal{1.37}$ & $\textnormal{36.72}\mathbin{\pm}\textnormal{3.15}$ & $\textnormal{41.97}\mathbin{\pm}\textnormal{7.14}$ & $\underline{\textnormal{42.08}\mathbin{\pm}\textnormal{4.35}}$ & $\textbf{46.89}\mathbin{\pm}\textbf{1.52}$\\*
 & F1 & $\textnormal{28.00}\mathbin{\pm}\textnormal{2.07}$ & $\textnormal{25.25}\mathbin{\pm}\textnormal{2.62}$ & $\textnormal{27.44}\mathbin{\pm}\textnormal{2.67}$ & $\textnormal{28.15}\mathbin{\pm}\textnormal{0.90}$ & $\textnormal{24.15}\mathbin{\pm}\textnormal{1.42}$ & $\textnormal{22.90}\mathbin{\pm}\textnormal{4.92}$ & $\underline{\textnormal{30.09}\mathbin{\pm}\textnormal{1.74}}$ & $\textbf{33.83}\mathbin{\pm}\textbf{2.29}$\\*
 & NMI & $\textnormal{7.59}\mathbin{\pm}\textnormal{1.32}$ & $\textnormal{8.40}\mathbin{\pm}\textnormal{0.95}$ & $\textnormal{10.46}\mathbin{\pm}\textnormal{0.89}$ & $\textnormal{7.81}\mathbin{\pm}\textnormal{0.45}$ & $\textnormal{6.00}\mathbin{\pm}\textnormal{2.01}$ & $\textnormal{6.58}\mathbin{\pm}\textnormal{1.48}$ & $\underline{\textnormal{17.77}\mathbin{\pm}\textnormal{3.92}}$ & $\textbf{21.31}\mathbin{\pm}\textbf{1.10}$\\*
 & ARI & $\textbf{11.02}\mathbin{\pm}\textbf{4.84}$ & $\textnormal{3.77}\mathbin{\pm}\textnormal{6.94}$ & $\textnormal{6.84}\mathbin{\pm}\textnormal{2.52}$ & $\underline{\textnormal{8.52}\mathbin{\pm}\textnormal{0.71}}$ & $\textnormal{3.07}\mathbin{\pm}\textnormal{2.13}$ & $\textnormal{3.85}\mathbin{\pm}\textnormal{5.05}$ & $\textnormal{5.50}\mathbin{\pm}\textnormal{1.10}$ & $\textnormal{8.09}\mathbin{\pm}\textnormal{3.20}$\\
\midrule
\multirow{4}{*}{\shortstack[l]{Cornell\\($h$=0.12)}} & ACC & $\textnormal{35.19}\mathbin{\pm}\textnormal{0.91}$ & $\textnormal{35.63}\mathbin{\pm}\textnormal{3.77}$ & $\underline{\textnormal{38.14}\mathbin{\pm}\textnormal{5.78}}$ & $\textnormal{32.13}\mathbin{\pm}\textnormal{0.46}$ & $\textnormal{31.15}\mathbin{\pm}\textnormal{2.44}$ & $\textnormal{37.70}\mathbin{\pm}\textnormal{5.24}$ & $\textnormal{37.70}\mathbin{\pm}\textnormal{2.08}$ & $\textbf{39.56}\mathbin{\pm}\textbf{1.99}$\\*
 & F1 & $\textnormal{28.55}\mathbin{\pm}\textnormal{1.81}$ & $\textnormal{29.60}\mathbin{\pm}\textnormal{1.68}$ & $\underline{\textnormal{32.24}\mathbin{\pm}\textnormal{3.59}}$ & $\textnormal{27.32}\mathbin{\pm}\textnormal{0.78}$ & $\textnormal{25.71}\mathbin{\pm}\textnormal{1.82}$ & $\textnormal{25.36}\mathbin{\pm}\textnormal{4.62}$ & $\textnormal{29.23}\mathbin{\pm}\textnormal{3.93}$ & $\textbf{33.90}\mathbin{\pm}\textbf{3.24}$\\*
 & NMI & $\textnormal{10.05}\mathbin{\pm}\textnormal{1.61}$ & $\textnormal{9.77}\mathbin{\pm}\textnormal{1.07}$ & $\textnormal{12.66}\mathbin{\pm}\textnormal{2.31}$ & $\textnormal{7.77}\mathbin{\pm}\textnormal{0.48}$ & $\textnormal{6.25}\mathbin{\pm}\textnormal{1.22}$ & $\textnormal{6.42}\mathbin{\pm}\textnormal{2.94}$ & $\underline{\textnormal{12.79}\mathbin{\pm}\textnormal{2.14}}$ & $\textbf{14.21}\mathbin{\pm}\textbf{0.78}$\\*
 & ARI & $\textnormal{3.92}\mathbin{\pm}\textnormal{0.79}$ & $\textnormal{3.12}\mathbin{\pm}\textnormal{1.03}$ & $\underline{\textnormal{7.11}\mathbin{\pm}\textnormal{5.20}}$ & $\textnormal{1.68}\mathbin{\pm}\textnormal{0.27}$ & $\textnormal{1.17}\mathbin{\pm}\textnormal{1.03}$ & $\textnormal{2.35}\mathbin{\pm}\textnormal{2.15}$ & $\textnormal{2.39}\mathbin{\pm}\textnormal{3.18}$ & $\textbf{8.02}\mathbin{\pm}\textbf{0.98}$\\
\midrule
\multirow{4}{*}{\shortstack[l]{Wisconsin\\($h$=0.18)}} & ACC & $\textnormal{35.93}\mathbin{\pm}\textnormal{3.74}$ & $\textnormal{34.58}\mathbin{\pm}\textnormal{5.13}$ & $\textnormal{35.86}\mathbin{\pm}\textnormal{6.37}$ & $\textnormal{31.16}\mathbin{\pm}\textnormal{0.65}$ & $\textnormal{29.80}\mathbin{\pm}\textnormal{2.36}$ & $\textnormal{37.13}\mathbin{\pm}\textnormal{4.50}$ & $\underline{\textnormal{41.59}\mathbin{\pm}\textnormal{4.90}}$ & $\textbf{45.66}\mathbin{\pm}\textbf{2.06}$\\*
 & F1 & $\textnormal{28.70}\mathbin{\pm}\textnormal{2.00}$ & $\textnormal{27.99}\mathbin{\pm}\textnormal{3.35}$ & $\textnormal{29.37}\mathbin{\pm}\textnormal{3.73}$ & $\textnormal{24.95}\mathbin{\pm}\textnormal{0.72}$ & $\textnormal{23.71}\mathbin{\pm}\textnormal{2.33}$ & $\textnormal{27.47}\mathbin{\pm}\textnormal{2.34}$ & $\underline{\textnormal{33.48}\mathbin{\pm}\textnormal{4.69}}$ & $\textbf{36.23}\mathbin{\pm}\textbf{4.36}$\\*
 & NMI & $\textnormal{10.34}\mathbin{\pm}\textnormal{0.64}$ & $\textnormal{10.46}\mathbin{\pm}\textnormal{1.70}$ & $\textnormal{11.57}\mathbin{\pm}\textnormal{1.16}$ & $\textnormal{6.33}\mathbin{\pm}\textnormal{0.41}$ & $\textnormal{4.92}\mathbin{\pm}\textnormal{1.34}$ & $\textnormal{7.10}\mathbin{\pm}\textnormal{1.50}$ & $\underline{\textnormal{19.01}\mathbin{\pm}\textnormal{4.89}}$ & $\textbf{24.12}\mathbin{\pm}\textbf{2.94}$\\*
 & ARI & $\textnormal{5.17}\mathbin{\pm}\textnormal{0.89}$ & $\textnormal{1.88}\mathbin{\pm}\textnormal{3.85}$ & $\textnormal{5.67}\mathbin{\pm}\textnormal{2.74}$ & $\textnormal{2.93}\mathbin{\pm}\textnormal{0.51}$ & $\textnormal{0.63}\mathbin{\pm}\textnormal{1.40}$ & $\textnormal{4.07}\mathbin{\pm}\textnormal{4.23}$ & $\underline{\textnormal{7.79}\mathbin{\pm}\textnormal{2.92}}$ & $\textbf{9.31}\mathbin{\pm}\textbf{1.58}$\\
\midrule
\multirow{4}{*}{\shortstack[l]{Squirrel\\($h$=0.22)}} & ACC & $\textnormal{26.55}\mathbin{\pm}\textnormal{0.52}$ & $\underline{\textnormal{29.35}\mathbin{\pm}\textnormal{0.29}}$ & $\textnormal{26.90}\mathbin{\pm}\textnormal{0.47}$ & $\textnormal{24.39}\mathbin{\pm}\textnormal{0.28}$ & $\textnormal{25.57}\mathbin{\pm}\textnormal{1.33}$ & $\textnormal{24.38}\mathbin{\pm}\textnormal{0.99}$ & $\textnormal{27.03}\mathbin{\pm}\textnormal{1.32}$ & $\textbf{33.09}\mathbin{\pm}\textbf{0.70}$\\*
 & F1 & $\textnormal{25.82}\mathbin{\pm}\textnormal{0.59}$ & $\underline{\textnormal{28.14}\mathbin{\pm}\textnormal{0.37}}$ & $\textnormal{24.48}\mathbin{\pm}\textnormal{0.70}$ & $\textnormal{22.80}\mathbin{\pm}\textnormal{0.83}$ & $\textnormal{24.85}\mathbin{\pm}\textnormal{1.23}$ & $\textnormal{16.63}\mathbin{\pm}\textnormal{2.47}$ & $\textnormal{23.91}\mathbin{\pm}\textnormal{1.05}$ & $\textbf{30.44}\mathbin{\pm}\textbf{1.67}$\\*
 & NMI & $\textnormal{2.43}\mathbin{\pm}\textnormal{0.33}$ & $\underline{\textnormal{4.35}\mathbin{\pm}\textnormal{0.29}}$ & $\textnormal{2.88}\mathbin{\pm}\textnormal{0.40}$ & $\textnormal{0.75}\mathbin{\pm}\textnormal{0.15}$ & $\textnormal{2.29}\mathbin{\pm}\textnormal{0.84}$ & $\textnormal{2.14}\mathbin{\pm}\textnormal{0.89}$ & $\textnormal{3.83}\mathbin{\pm}\textnormal{0.94}$ & $\textbf{6.92}\mathbin{\pm}\textbf{0.31}$\\*
 & ARI & $\textnormal{1.64}\mathbin{\pm}\textnormal{0.22}$ & $\underline{\textnormal{3.57}\mathbin{\pm}\textnormal{0.14}}$ & $\textnormal{2.61}\mathbin{\pm}\textnormal{0.49}$ & $\textnormal{0.47}\mathbin{\pm}\textnormal{0.14}$ & $\textnormal{1.55}\mathbin{\pm}\textnormal{0.70}$ & $\textnormal{1.01}\mathbin{\pm}\textnormal{0.53}$ & $\textnormal{2.69}\mathbin{\pm}\textnormal{1.19}$ & $\textbf{6.13}\mathbin{\pm}\textbf{0.46}$\\
\midrule
\multirow{4}{*}{\shortstack[l]{Chameleon\\($h$=0.23)}} & ACC & $\textnormal{33.17}\mathbin{\pm}\textnormal{1.09}$ & $\underline{\textnormal{36.60}\mathbin{\pm}\textnormal{1.18}}$ & $\textnormal{34.77}\mathbin{\pm}\textnormal{0.87}$ & $\textnormal{32.74}\mathbin{\pm}\textnormal{0.21}$ & $\textnormal{31.24}\mathbin{\pm}\textnormal{0.72}$ & $\textnormal{27.31}\mathbin{\pm}\textnormal{0.76}$ & $\textnormal{29.90}\mathbin{\pm}\textnormal{0.31}$ & $\textbf{37.50}\mathbin{\pm}\textbf{0.58}$\\*
 & F1 & $\textnormal{29.77}\mathbin{\pm}\textnormal{2.62}$ & $\underline{\textnormal{36.00}\mathbin{\pm}\textnormal{1.47}}$ & $\textnormal{32.10}\mathbin{\pm}\textnormal{1.93}$ & $\textnormal{30.09}\mathbin{\pm}\textnormal{0.27}$ & $\textnormal{29.87}\mathbin{\pm}\textnormal{0.74}$ & $\textnormal{24.87}\mathbin{\pm}\textnormal{1.20}$ & $\textnormal{24.84}\mathbin{\pm}\textnormal{0.46}$ & $\textbf{36.75}\mathbin{\pm}\textbf{0.37}$\\*
 & NMI & $\textnormal{8.55}\mathbin{\pm}\textnormal{2.95}$ & $\underline{\textnormal{9.77}\mathbin{\pm}\textnormal{1.00}}$ & $\textnormal{9.65}\mathbin{\pm}\textnormal{0.98}$ & $\textnormal{8.36}\mathbin{\pm}\textnormal{0.32}$ & $\textnormal{8.03}\mathbin{\pm}\textnormal{0.87}$ & $\textnormal{5.07}\mathbin{\pm}\textnormal{0.91}$ & $\textnormal{6.41}\mathbin{\pm}\textnormal{0.43}$ & $\textbf{10.26}\mathbin{\pm}\textbf{0.41}$\\*
 & ARI & $\textnormal{7.10}\mathbin{\pm}\textnormal{2.40}$ & $\underline{\textnormal{7.60}\mathbin{\pm}\textnormal{0.87}}$ & $\textnormal{7.13}\mathbin{\pm}\textnormal{1.34}$ & $\textnormal{7.39}\mathbin{\pm}\textnormal{0.33}$ & $\textnormal{6.06}\mathbin{\pm}\textnormal{0.65}$ & $\textnormal{2.05}\mathbin{\pm}\textnormal{0.40}$ & $\textnormal{5.06}\mathbin{\pm}\textnormal{0.14}$ & $\textbf{8.14}\mathbin{\pm}\textbf{0.42}$\\
\bottomrule
\end{tabular}
}%
\caption{Clustering results on heterophilic graphs.}
\label{tab:heterophily}
\end{table}

\clearpage
{
\section{Theoretical Analysis}
\label{app:theory}

We analyze bounded attribute recovery (Eq.~\ref{eq:recovered-features}) and
relate the remaining stages to existing theory. Let $\mathcal O$ be the set of
observed nodes, $d(i,\mathcal O)$ the shortest-path distance from node $i$ to
$\mathcal O$, and $\Pi(i,j)$ the set of shortest paths from $i$ to $j$. For
each node $i$ with $d(i,\mathcal O)\le S$, let
$\mathcal O_i=\{j\in\mathcal O:\operatorname{dist}(i,j)=d(i,\mathcal O)\}$ be
its nearest observed nodes. Since
$\hat{\mathbf A}=\mathbf D^{-1/2}(\mathbf A+\mathbf I)\mathbf D^{-1/2}$, every
entry $\hat A_{uv}$ on an edge is positive.

\begin{proposition}[Nearest-evidence recovery]
\label{prop:bar}
For every node $i$ with $d(i,\mathcal O)\le S$,
\begin{equation*}
    \bar{\mathbf x}_i=\sum_{j\in\mathcal O_i} c_{ij}\,\mathbf x_j,
    \qquad
    c_{ij}=\sum_{P\in\Pi(i,j)}\ \prod_{(u,v)\in P}\hat A_{uv}>0 .
\end{equation*}
Rows of nodes with $d(i,\mathcal O)>S$ remain zero.
\end{proposition}

\begin{proof}
We use induction on $s=d(i,\mathcal O)$. For $s=0$, node $i$ is observed, its
row is never overwritten, and $\mathcal O_i=\{i\}$ with $c_{ii}=1$. For
$s\ge 1$, Eq.~\ref{eq:recovered-features} writes row $i$ only at step $s$, as
$\bar{\mathbf x}_i=\sum_k \hat A_{ik}\mathbf x_k^{(s-1)}$. At step $s-1$, only
nodes with $d(k,\mathcal O)\le s-1$ can have nonzero rows, and these rows are
final. A neighbor $k$ of $i$ satisfies $d(k,\mathcal O)\ge s-1$, so only
neighbors with $d(k,\mathcal O)=s-1$ contribute, and the self-loop term
vanishes because row $i$ is still zero. By the induction hypothesis, each such
$\bar{\mathbf x}_k$ is the stated sum over shortest paths from $k$ to its
nearest observed nodes. Prepending the edge $(i,k)$ to these paths gives paths
of length $s$ from $i$ to observed nodes. Conversely, every node on a shortest
path from $i$ to some $j\in\mathcal O_i$ that is $t$ hops from $j$ satisfies
$d(\cdot,\mathcal O)=t$, so every such path is obtained in this way. Hence the
contributing observed nodes are exactly $\mathcal O_i$, with the stated
coefficients. A node with $d(i,\mathcal O)>S$ is never reached within $S$
steps.
\end{proof}

\begin{corollary}[Recovery error]
\label{cor:bar-error}
Suppose that each observed row satisfies
$\mathbf x_j=\boldsymbol\mu_{y_j}+\boldsymbol\epsilon_j$ with class mean
$\boldsymbol\mu_{y_j}$ and $\|\boldsymbol\epsilon_j\|\le\sigma$. For a node
$i$ with $d(i,\mathcal O)\le S$, let $C_i=\sum_{j\in\mathcal O_i}c_{ij}$ and
let $\pi_i=C_i^{-1}\sum_{j\in\mathcal O_i:\,y_j=y_i}c_{ij}$ be the weight
share of same-class nodes among its nearest observed nodes. Then
\begin{equation*}
    \bigl\|C_i^{-1}\bar{\mathbf x}_i-\boldsymbol\mu_{y_i}\bigr\|
    \le(1-\pi_i)\max_{c}\|\boldsymbol\mu_c-\boldsymbol\mu_{y_i}\|+\sigma .
\end{equation*}
\end{corollary}

\begin{proof}
By Proposition~\ref{prop:bar},
$C_i^{-1}\bar{\mathbf x}_i-\boldsymbol\mu_{y_i}
=\sum_{j\in\mathcal O_i}\tfrac{c_{ij}}{C_i}
(\boldsymbol\mu_{y_j}-\boldsymbol\mu_{y_i})
+\sum_{j\in\mathcal O_i}\tfrac{c_{ij}}{C_i}\boldsymbol\epsilon_j$.
The first sum has nonzero terms only for $y_j\ne y_i$, whose weights add up to
$1-\pi_i$. The weights of the second sum add up to one. The triangle inequality
gives the bound.
\end{proof}

\begin{remark}[Comparison with feature propagation]
The recovery error depends on the class purity of the nearest observed nodes
rather than on the homophily of the whole graph. Feature
propagation~\citep{rossi2022featureprop} instead iterates until convergence
with observed rows clamped. Its fixed point
$\mathbf X_{\mathcal M}=(\mathbf I-\hat{\mathbf A}_{\mathcal M\mathcal M})^{-1}
\hat{\mathbf A}_{\mathcal M\mathcal O}\mathbf X_{\mathcal O}$, where
$\mathcal M$ denotes the missing nodes, expands into walks of every length, so
observed nodes beyond the nearest ones also enter each recovered row.
\end{remark}

\begin{remark}[Smoothing and cost]
Laplacian smoothing acts as a low-pass filter on node
features~\citep{wu2019sgc,nt2019lowpass}. Under the contextual stochastic block
model, graph convolution provably enlarges the regime in which classes are
linearly separable when intra-class edges dominate~\citep{baranwal2021csbm},
which is consistent with the gain from smoothing in Table~\ref{tab:vista-ablation-summary}
and Appendix~\ref{app:stagewise}. All operators before training are applied
once, and each training epoch costs $\mathcal O(N(dh+Kh))$ without any
$N\times N$ matrix (Appendix~\ref{app:complexity}).
\end{remark}
}

{
\section{Comparison with Structure-Only Clustering}
\label{app:structure-only}

To quantify how much VISTA gains over the graph structure alone and how much
the remaining attributes add, we compare VISTA at 95\% missing with three
attribute-free variants. Spectral clustering~\citep{ng2001spectral} applies
KMeans with 10 restarts to the $K$ leading eigenvectors of
$\mathbf D^{-1/2}\mathbf A\mathbf D^{-1/2}$, normalized row-wise, while
DeepWalk~\citep{perozzi2014deepwalk} learns 128-dimensional embeddings with
window size 10, walk length 80, 200 walks per node, one negative sample, and
SparseAdam with learning rate 0.01, which are then clustered by the same
KMeans. In attribute-free VISTA, each attribute vector is replaced by i.i.d.\
standard Gaussian noise of the original dimension. All methods use the
number of classes as $K$, and results are averaged over seeds 41--45.

As Table~\ref{tab:structure-only} shows, even without attributes VISTA
outperforms spectral clustering and DeepWalk on most datasets, and VISTA at
95\% missing further improves over its attribute-free variant on most
datasets. Hence, at extreme missing rates, VISTA exploits the graph structure
better than structure-only methods, and the few remaining attributes still
bring additional gains.
}

\begin{table}[!htbp]
\vspace{8pt}
\centering
\scriptsize
\setlength{\tabcolsep}{4pt}
\renewcommand{\arraystretch}{0.95}
\begin{tabular}{llcccc}
\toprule
Dataset & Metric & Spectral & DeepWalk & VISTA (no attributes) & VISTA (95\% missing)\\
\midrule
\multirow{2}{*}{Cora} & ACC & $\textnormal{47.27}\mathbin{\pm}\textnormal{0.76}$ & $\textnormal{56.64}\mathbin{\pm}\textnormal{1.77}$ & $\textbf{65.86}\mathbin{\pm}\textbf{1.80}$ & $\underline{\textnormal{63.40}\mathbin{\pm}\textnormal{2.54}}$\\*
 & NMI & $\textnormal{35.74}\mathbin{\pm}\textnormal{0.57}$ & $\textnormal{39.30}\mathbin{\pm}\textnormal{1.32}$ & $\textbf{46.48}\mathbin{\pm}\textbf{2.28}$ & $\underline{\textnormal{44.92}\mathbin{\pm}\textnormal{1.98}}$\\
\midrule
\multirow{2}{*}{CiteSeer} & ACC & $\textnormal{38.00}\mathbin{\pm}\textnormal{0.31}$ & $\textnormal{41.59}\mathbin{\pm}\textnormal{1.95}$ & $\underline{\textnormal{44.97}\mathbin{\pm}\textnormal{0.36}}$ & $\textbf{49.59}\mathbin{\pm}\textbf{0.61}$\\*
 & NMI & $\textnormal{15.12}\mathbin{\pm}\textnormal{0.11}$ & $\textnormal{16.47}\mathbin{\pm}\textnormal{0.71}$ & $\underline{\textnormal{20.83}\mathbin{\pm}\textnormal{1.48}}$ & $\textbf{23.30}\mathbin{\pm}\textbf{0.71}$\\
\midrule
\multirow{2}{*}{DBLP} & ACC & $\textnormal{50.17}\mathbin{\pm}\textnormal{0.00}$ & $\textnormal{45.10}\mathbin{\pm}\textnormal{0.13}$ & $\underline{\textnormal{63.90}\mathbin{\pm}\textnormal{2.53}}$ & $\textbf{64.83}\mathbin{\pm}\textbf{2.43}$\\*
 & NMI & $\textnormal{11.42}\mathbin{\pm}\textnormal{0.00}$ & $\textnormal{20.85}\mathbin{\pm}\textnormal{0.07}$ & $\underline{\textnormal{27.31}\mathbin{\pm}\textnormal{1.70}}$ & $\textbf{33.82}\mathbin{\pm}\textbf{2.06}$\\
\midrule
\multirow{2}{*}{PubMed} & ACC & $\textnormal{51.00}\mathbin{\pm}\textnormal{0.22}$ & $\textnormal{45.38}\mathbin{\pm}\textnormal{0.27}$ & $\underline{\textnormal{64.31}\mathbin{\pm}\textnormal{0.23}}$ & $\textbf{70.14}\mathbin{\pm}\textbf{0.16}$\\*
 & NMI & $\textnormal{15.70}\mathbin{\pm}\textnormal{0.02}$ & $\textnormal{17.26}\mathbin{\pm}\textnormal{0.13}$ & $\underline{\textnormal{24.98}\mathbin{\pm}\textnormal{0.90}}$ & $\textbf{30.79}\mathbin{\pm}\textbf{0.48}$\\
\midrule
\multirow{2}{*}{Photo} & ACC & $\textnormal{58.94}\mathbin{\pm}\textnormal{0.00}$ & $\textnormal{61.17}\mathbin{\pm}\textnormal{3.74}$ & $\underline{\textnormal{73.21}\mathbin{\pm}\textnormal{3.87}}$ & $\textbf{75.93}\mathbin{\pm}\textbf{2.10}$\\*
 & NMI & $\textnormal{55.65}\mathbin{\pm}\textnormal{0.00}$ & $\textnormal{56.53}\mathbin{\pm}\textnormal{3.05}$ & $\underline{\textnormal{64.18}\mathbin{\pm}\textnormal{1.39}}$ & $\textbf{67.93}\mathbin{\pm}\textbf{1.60}$\\
\midrule
\multirow{2}{*}{HHAR} & ACC & $\textnormal{57.90}\mathbin{\pm}\textnormal{0.00}$ & $\textnormal{52.99}\mathbin{\pm}\textnormal{6.05}$ & $\textbf{76.99}\mathbin{\pm}\textbf{1.01}$ & $\underline{\textnormal{76.54}\mathbin{\pm}\textnormal{3.92}}$\\*
 & NMI & $\textnormal{68.21}\mathbin{\pm}\textnormal{0.02}$ & $\textnormal{56.17}\mathbin{\pm}\textnormal{1.86}$ & $\underline{\textnormal{71.05}\mathbin{\pm}\textnormal{0.47}}$ & $\textbf{72.60}\mathbin{\pm}\textbf{1.66}$\\
\midrule
\multirow{2}{*}{Computers} & ACC & $\textbf{64.24}\mathbin{\pm}\textbf{0.01}$ & $\textnormal{47.71}\mathbin{\pm}\textnormal{1.40}$ & $\textnormal{52.48}\mathbin{\pm}\textnormal{1.08}$ & $\underline{\textnormal{63.14}\mathbin{\pm}\textnormal{1.96}}$\\*
 & NMI & $\textbf{52.46}\mathbin{\pm}\textbf{0.01}$ & $\textnormal{47.17}\mathbin{\pm}\textnormal{3.03}$ & $\textnormal{47.46}\mathbin{\pm}\textnormal{2.53}$ & $\underline{\textnormal{52.12}\mathbin{\pm}\textnormal{0.87}}$\\
\midrule
\multirow{2}{*}{ACM} & ACC & $\textnormal{47.37}\mathbin{\pm}\textnormal{0.00}$ & $\textnormal{49.93}\mathbin{\pm}\textnormal{1.44}$ & $\underline{\textnormal{51.47}\mathbin{\pm}\textnormal{1.05}}$ & $\textbf{55.14}\mathbin{\pm}\textbf{3.87}$\\*
 & NMI & $\textnormal{10.40}\mathbin{\pm}\textnormal{0.00}$ & $\textbf{17.78}\mathbin{\pm}\textbf{1.17}$ & $\textnormal{10.83}\mathbin{\pm}\textnormal{2.78}$ & $\underline{\textnormal{17.72}\mathbin{\pm}\textnormal{3.84}}$\\
\midrule
\multirow{2}{*}{CS} & ACC & $\textnormal{52.78}\mathbin{\pm}\textnormal{0.84}$ & $\underline{\textnormal{54.91}\mathbin{\pm}\textnormal{2.35}}$ & $\textnormal{44.72}\mathbin{\pm}\textnormal{1.05}$ & $\textbf{72.20}\mathbin{\pm}\textbf{1.87}$\\*
 & NMI & $\textnormal{55.25}\mathbin{\pm}\textnormal{0.22}$ & $\underline{\textnormal{57.72}\mathbin{\pm}\textnormal{0.79}}$ & $\textnormal{38.98}\mathbin{\pm}\textnormal{1.12}$ & $\textbf{64.74}\mathbin{\pm}\textbf{1.24}$\\
\midrule
\multirow{2}{*}{Physics} & ACC & $\textnormal{77.53}\mathbin{\pm}\textnormal{0.09}$ & $\textnormal{53.79}\mathbin{\pm}\textnormal{3.53}$ & $\underline{\textnormal{84.86}\mathbin{\pm}\textnormal{2.59}}$ & $\textbf{91.79}\mathbin{\pm}\textbf{0.12}$\\*
 & NMI & $\textnormal{58.91}\mathbin{\pm}\textnormal{0.03}$ & $\textnormal{46.53}\mathbin{\pm}\textnormal{4.62}$ & $\underline{\textnormal{62.64}\mathbin{\pm}\textnormal{2.13}}$ & $\textbf{74.53}\mathbin{\pm}\textbf{0.28}$\\
\bottomrule
\end{tabular}
\caption{Comparison with structure-only clustering at a 95\% missing rate.}
\label{tab:structure-only}
\end{table}

\end{document}